\pdfoutput=1
\def\reportfontpath{fonts/optimistic}
\documentclass[10pt,a4paper,numbers]{racnav-arxiv}

\DeclareFontFamily{T1}{lmrtab}{}
\DeclareFontShape{T1}{lmrtab}{m}{n}{<-> ec-lmr10}{}
\DeclareFontShape{T1}{lmrtab}{m}{it}{<-> ec-lmri10}{}
\DeclareFontShape{T1}{lmrtab}{m}{sl}{<-> ec-lmro10}{}
\DeclareFontShape{T1}{lmrtab}{m}{sc}{<-> ec-lmcsc10}{}
\DeclareFontShape{T1}{lmrtab}{bx}{n}{<-> ec-lmbx10}{}
\DeclareFontShape{T1}{lmrtab}{b}{n}{<-> ec-lmb10}{}
\DeclareFontShape{T1}{lmrtab}{bx}{it}{<-> ec-lmbxi10}{}
\DeclareFontShape{T1}{lmrtab}{bx}{sl}{<-> ec-lmbxo10}{}

\AtBeginEnvironment{table}{\normalfont\renewcommand{\textbf}[1]{{\rmfamily\bfseries #1}}}

\makeatletter
\providecommand\FloatBarrier{\par\begingroup\let\@elt\relax\edef\@tempa{\@botlist\@deferlist\@dbldeferlist}\ifx\@tempa\@empty\else\clearpage\fi\endgroup}
\makeatother


\makeatletter
\g@addto@macro\UrlBreaks{\do\/\do\-\do\.\do\_\do\?\do\&\do\=\do\:}
\makeatother

\definecolor{headc}{HTML}{EDF2F6}      
\definecolor{band}{HTML}{E4EFF5}       
\definecolor{subband}{HTML}{F3F2F8}    
\definecolor{rowzebra}{HTML}{F8FAFB}   
\definecolor{muted}{HTML}{52606D}      
\definecolor{framegray}{HTML}{9ABAC5}  
\definecolor{panelbg}{HTML}{F7FAFB}    
\definecolor{rulegray}{HTML}{D5DFE6}   
\definecolor{subheadc}{HTML}{334454}   

\definecolor{navlo}{HTML}{EDF5F8}
\definecolor{navhi}{HTML}{CFE2EC}
\definecolor{reslo}{HTML}{FBF3EC}
\definecolor{reshi}{HTML}{F1D8C7}
\newcommand{\navlo}[1]{\cellcolor{navlo}#1}
\newcommand{\navhi}[1]{\cellcolor{navhi}{\rmfamily\bfseries #1}}
\newcommand{\reslo}[1]{\cellcolor{reslo}#1}
\newcommand{\reshi}[1]{\cellcolor{reshi}{\rmfamily\bfseries #1}}
\DeclareRobustCommand{\tblswatch}[1]{{\setlength{\fboxsep}{0pt}\setlength{\fboxrule}{0.35pt}\raisebox{0.05ex}{\fcolorbox{rulegray}{#1}{\rule{0pt}{1.15ex}\rule{1.15ex}{0pt}}}}}
\newcommand{\best}[1]{{\rmfamily\bfseries #1}}
\newcommand{\second}[1]{\underline{#1}}

\definecolor{downc}{HTML}{B85D43}
\definecolor{upc}{HTML}{2E7D67}
\definecolor{absentc}{HTML}{AEB9C2}
\definecolor{crossmuted}{HTML}{97A6B2}
\newcommand{\dn}[1]{{\fontsize{6.0}{7.0}\selectfont\textcolor{downc}{$\downarrow$#1}}}
\newcommand{\upc}[1]{{\fontsize{6.0}{7.0}\selectfont\textcolor{upc}{$\uparrow$#1}}}
\newcommand{\eqd}{{\fontsize{6.0}{7.0}\selectfont\textcolor{muted}{$\pm$0.0}}}

\newcommand{\NA}{\textcolor{absentc}{\textemdash}}
\newcommand{\RTH}{Async + Guard}
\newcommand{\y}{\textcolor{upc}{$\checkmark$}}
\newcommand{\nx}{\textcolor{crossmuted}{$\times$}}

\DeclareRobustCommand{\twico}[1]{\raisebox{-0.22em}{\includegraphics[height=1.10em]{figures/icons/#1.pdf}}}
\DeclareRobustCommand{\icoPG}{\twico{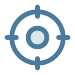}}
\DeclareRobustCommand{\icoVLN}{\twico{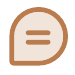}}
\DeclareRobustCommand{\icoObj}{\twico{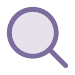}}
\DeclareRobustCommand{\icoFree}{\twico{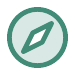}}
\DeclareRobustCommand{\icoRGB}{\twico{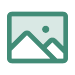}}
\DeclareRobustCommand{\icoD}{\twico{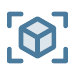}}
\DeclareRobustCommand{\icoSem}{\twico{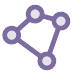}}
\DeclareRobustCommand{\icoPause}{\twico{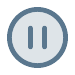}}
\DeclareRobustCommand{\icoRT}{\twico{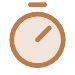}}
\DeclareRobustCommand{\icoGuard}{\twico{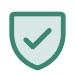}}
\DeclareRobustCommand{\icoScenes}{\twico{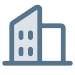}}
\DeclareRobustCommand{\icoHumans}{\twico{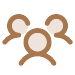}}
\DeclareRobustCommand{\icoEval}{\twico{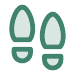}}
\newcommand{\taskgrp}[2]{\multicolumn{#1}{@{}>{\columncolor{band}}l@{}}{\rmfamily\bfseries #2}\\}
\newcommand{\subgrp}[2]{\multicolumn{#1}{@{}>{\columncolor{subband}}l@{}}{\rmfamily\bfseries\textcolor{subheadc}{#2}}\\}
\newcommand{\grp}[2]{\multicolumn{#1}{@{}>{\columncolor{band}}l@{}}{\rmfamily\bfseries #2}\\}
\newcolumntype{C}{>{\centering\arraybackslash}X}

\newcommand{\softsep}[1]{\arrayrulecolor{rulegray}\cmidrule{1-#1}\arrayrulecolor{black}}
\newcommand{\headfill}{\arrayrulecolor{headc}\specialrule{\cmidrulewidth}{0pt}{-\cmidrulewidth}\arrayrulecolor{black}}
\newcommand{\pairedrows}[3]{ & #2\\\rowcolor{rowzebra}\cellcolor{white}\multirow{-2}{*}{#1} & #3\\\softsep{14}}
\newcommand{\pairedrowslast}[3]{ & #2\\\rowcolor{rowzebra}\cellcolor{white}\multirow{-2}{*}{#1} & #3\\}

\newcommand{\logoico}[1]{\raisebox{-0.18em}{\includegraphics[height=0.96em]{figures/logos/#1}}\hspace{0.3em}}
\newcommand{\icoRynn}{\logoico{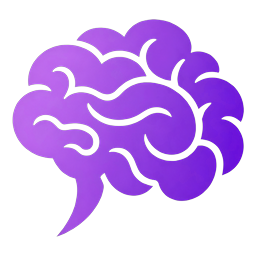}}
\newcommand{\icoQwen}{\logoico{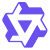}}
\newcommand{\icoOpenAI}{\logoico{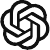}}
\newcommand{\icoClaude}{\logoico{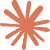}}
\newcommand{\icoHuman}{\logoico{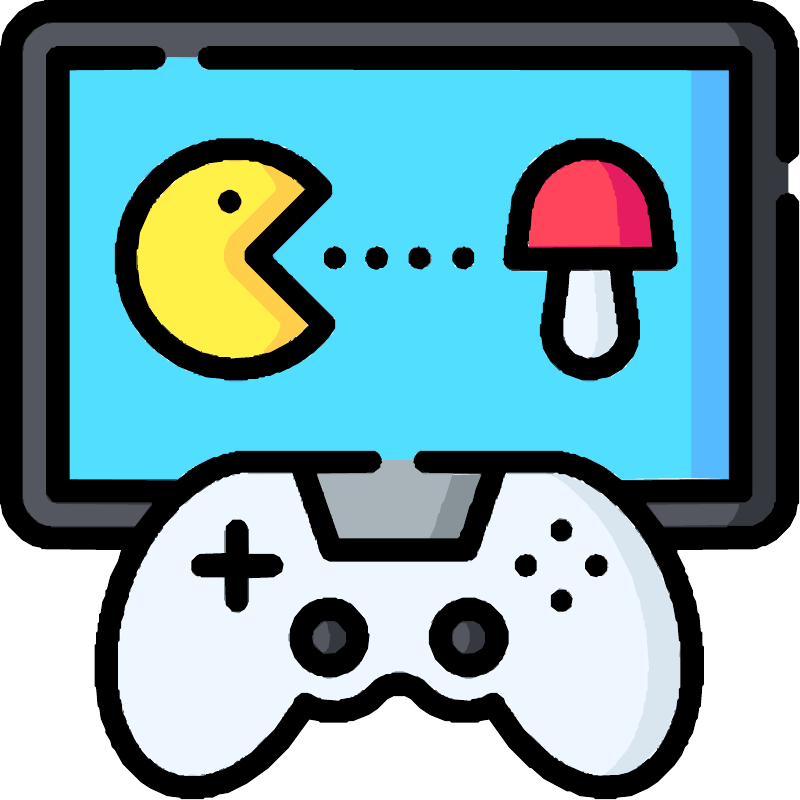}}

\makeatletter
\newcommand{\racnavtitlepage}{%
  \addtocontents{toc}{\protect\setcounter{tocdepth}{-1}}%
  \maketitle
  \vspace{0.15cm}
  \begin{figure}[!ht]
  \centering
  \includegraphics[width=\linewidth]{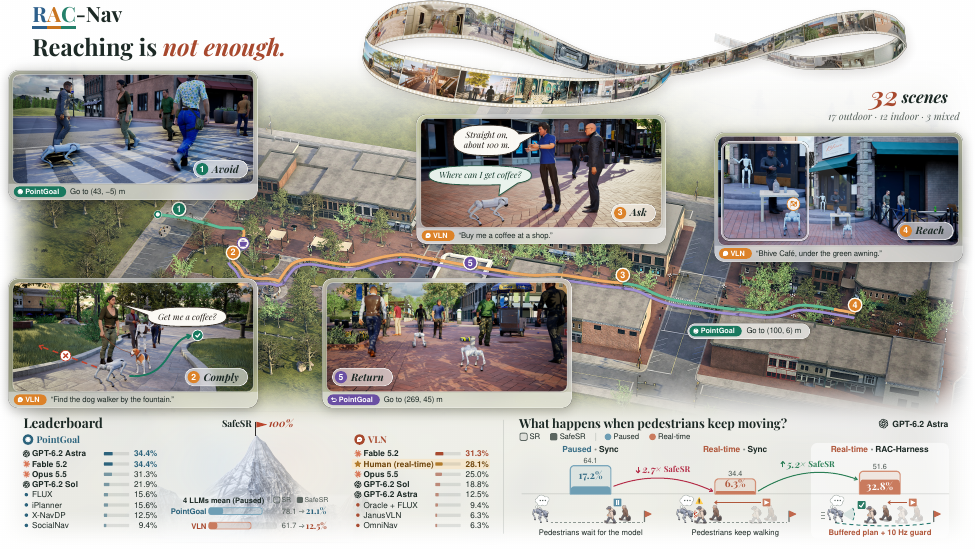}
  \caption{\textbf{Overview of RAC-Nav: reaching is not enough.} (\textbf{Top}) The upper ribbon previews the 32 outdoor, indoor, and mixed scenes of RAC-NavBench, while the illustrative scene below uses a coffee errand to depict paired PointGoal (target coordinates) and VLN (natural-language instructions) tasks requiring simultaneous \emph{Avoid}, \emph{Comply}, and \emph{Reach} performance. (\textbf{Bottom left}) \emph{Paired-32 Moderate} SafeSR leaderboard comparing automated systems under paused inference with real-time human teleoperation. Each frontier LLM uses its best-performing interface per task (Table~\ref{tab:interface}). The center inset shows the mean SR-to-SafeSR gap across the four delegated (\emph{+~FLUX}) frontier LLMs. (\textbf{Bottom right}) Pooled \emph{GPT-6.2 Astra} SR (outlined) and SafeSR (filled) over 64 episodes under \emph{Paused Sync} (clock frozen during inference), \emph{Real-Time Sync} (clock running), and \emph{Real-Time RAC-Harness} (asynchronous buffering plus the 10\,Hz guard).}
  \label{fig:overview}
  \end{figure}
  \clearpage
  \reportabstract
  \vspace{0.15cm}
}

\newcommand{\racnavreferences}[1]{%
  \par\vspace{0.8em}
  \markboth{References}{}%
  \begingroup
  \small\linespread{0.95}\selectfont
  \setlength{\bibsep}{1.2pt plus 0.3pt minus 0.2pt}%
  \bibliographystyle{racnav-plainnat}%
  \bibliography{#1}%
  \endgroup
}

\newcommand{\racnavsupplement}{%
  \clearpage
  \renewcommand{\thesection}{S\arabic{section}}%
  \renewcommand{\thesubsection}{S\arabic{section}.\arabic{subsection}}%
  \renewcommand{\thefigure}{S\arabic{figure}}%
  \renewcommand{\thetable}{S\arabic{table}}%
  \renewcommand{\theequation}{S\arabic{equation}}%
  \renewcommand{\theHsection}{S\arabic{section}}%
  \renewcommand{\theHsubsection}{S\arabic{section}.\arabic{subsection}}%
  \renewcommand{\theHfigure}{S\arabic{figure}}%
  \renewcommand{\theHtable}{S\arabic{table}}%
  \renewcommand{\theHequation}{S\arabic{equation}}%
  \setcounter{section}{0}%
  \setcounter{figure}{0}%
  \setcounter{table}{0}%
  \setcounter{equation}{0}%
  \providecommand{\hdash}{\textcolor{absentc}{--}}%
  \providecommand{\z}{\rowcolor{rowzebra}}%
  \addtocontents{toc}{\protect\setcounter{tocdepth}{2}}%
  \phantomsection
  \pdfbookmark[0]{Supplementary Materials}{supp_root}%
  \markboth{Supplementary Materials}{}%
  {\color{reportAccent}\rule{\linewidth}{0.9pt}}\par%
  \vspace{6pt}%
  {\Large\sffamily\bfseries\color{reportAccent} Supplementary Materials\par}%
  \vspace{6pt}%
  \begingroup
  \color{racInk}%
  \hypersetup{linkcolor=racInk}%
  \fontsize{9.5}{13.5}\selectfont
  \def\rn@tocline##1##2##3##4##5##6{%
    \ifnum ##1>\c@tocdepth \else
      \vskip \z@ \@plus.2\p@
      {\leftskip ##2\relax \rightskip \@tocrmarg \parfillskip -\rightskip
       \parindent ##2\relax\@afterindenttrue
       \interlinepenalty\@M
       \leavevmode
       \@tempdima ##3\relax
       \advance\leftskip \@tempdima \null\nobreak\hskip -\leftskip
       {##6 ##4}\nobreak
       \leaders\hbox{$\m@th\mkern \@dotsep mu\hbox{\textcolor{reportMuted}{.}}\mkern \@dotsep mu$}\hfill
       \nobreak
       \hb@xt@\@pnumwidth{\hfil\normalfont\sffamily\bfseries\color{reportAccent}##5}%
       \par}%
    \fi}%
  \renewcommand{\l@section}[2]{\vspace{2pt}\rn@tocline{1}{0em}{2.2em}{##1}{##2}{\sffamily\bfseries}}%
  \renewcommand{\l@subsection}[2]{\rn@tocline{2}{1.8em}{3.0em}{##1}{##2}{\rmfamily\normalfont}}%
  \@starttoc{toc}%
  \endgroup
  \vspace{5pt}%
  {\color{reportAccent}\rule{\linewidth}{0.7pt}}\par%
  \vspace{14pt}%
}
\makeatother

\reportsetup{
  accent=2D5F8B,secondary=24806A,resource-layout=inline,
  title-size=20.2pt,title-leading=24.5pt,abstract-breakable=true,
  title-author-gap=12pt,author-affiliation-gap=7pt,
  affiliation-resource-gap=8pt,resource-role-gap=6pt
}

\newcommand{\rnHeaderLogo}[2]{%
  \IfFileExists{assets/#1}{\raisebox{-0.5\height}{\includegraphics[height=#2]{assets/#1}}}{}%
}
\reportheaderstrip{%
  \rnHeaderLogo{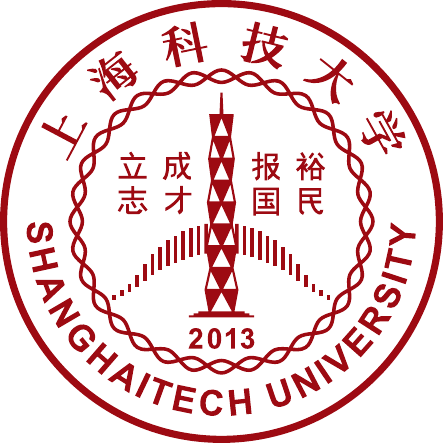}{0.86cm}\hspace{0.42cm}%
  \rnHeaderLogo{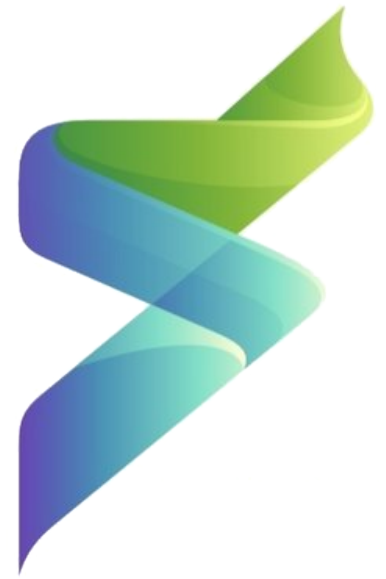}{0.84cm}\hspace{0.42cm}%
  \rnHeaderLogo{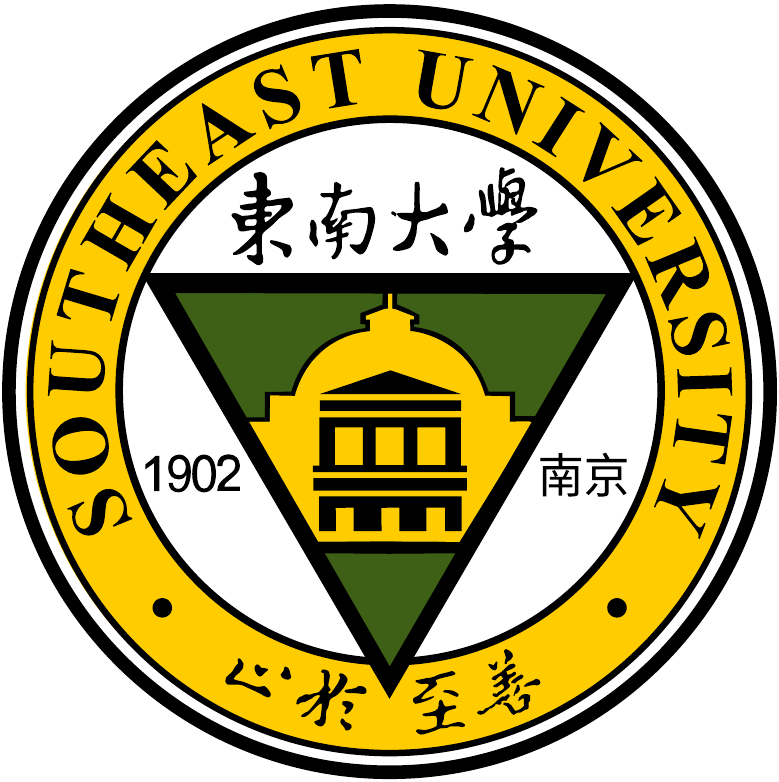}{0.86cm}\hspace{0.42cm}%
  \rnHeaderLogo{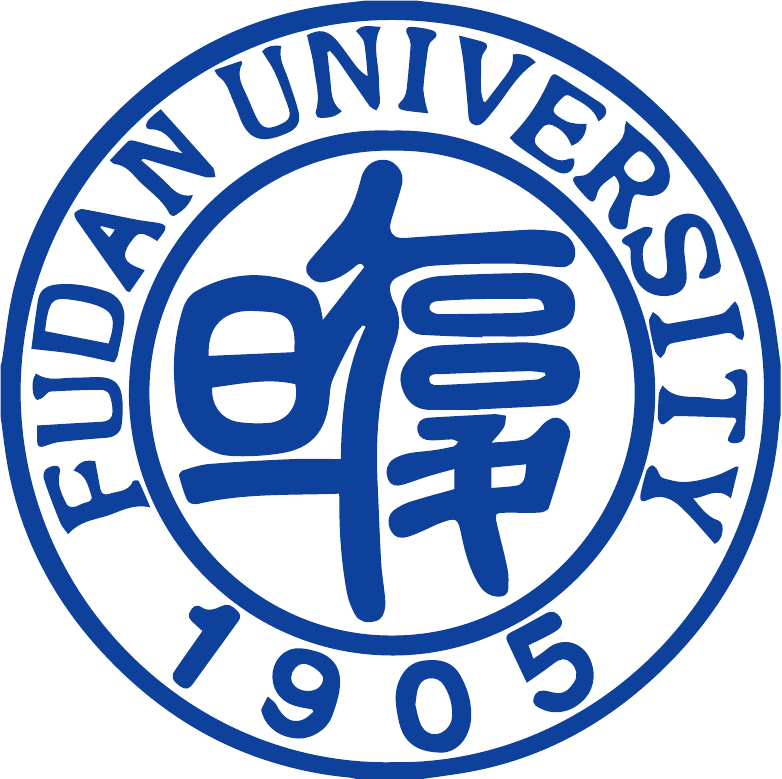}{0.86cm}\hspace{0.42cm}%
  \rnHeaderLogo{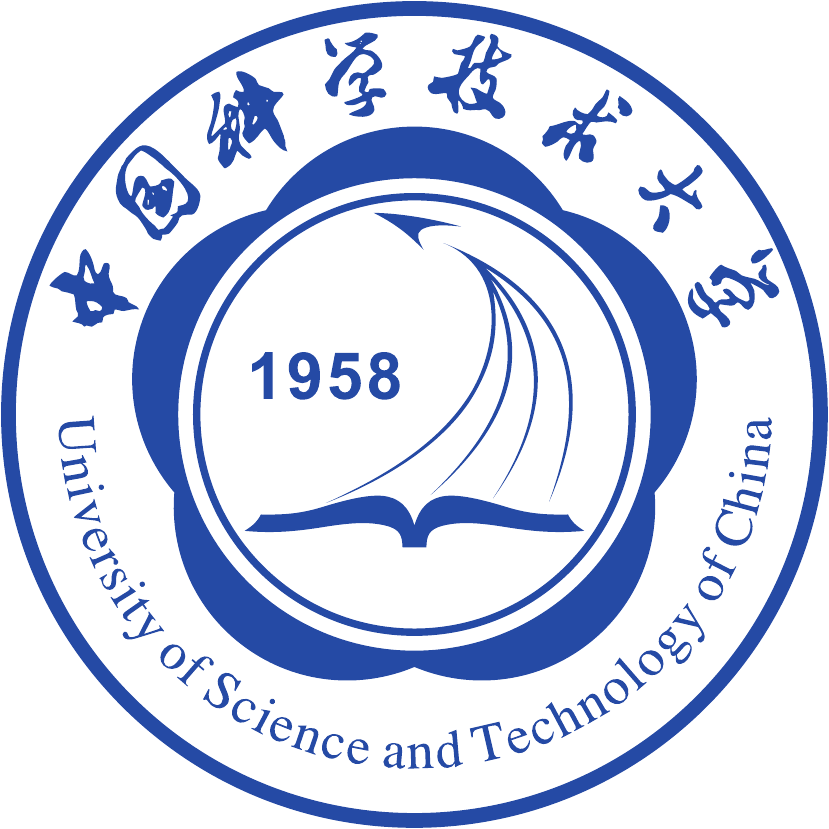}{0.86cm}\hspace{0.42cm}%
  \rnHeaderLogo{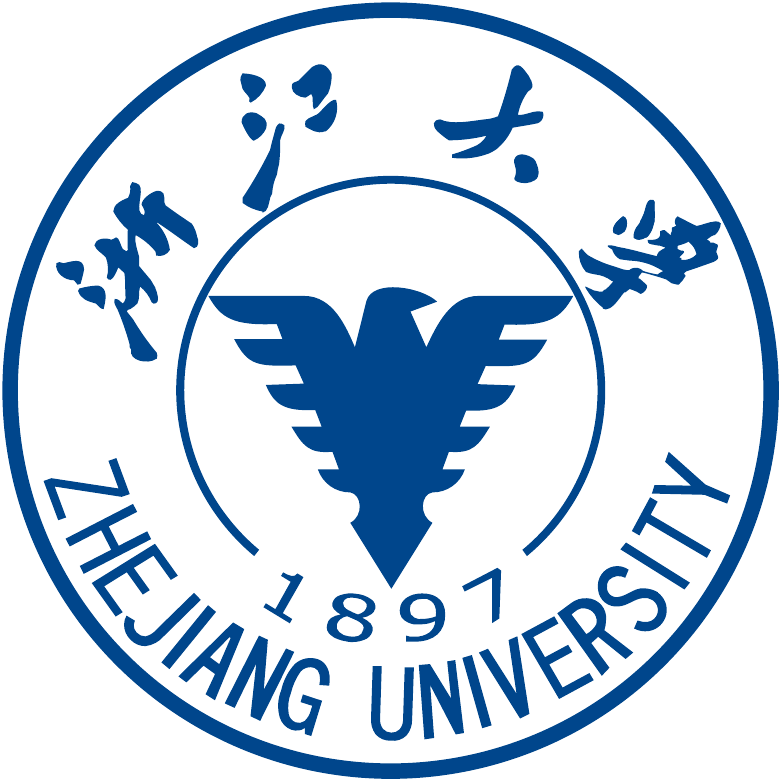}{0.86cm}%
  \hfill
  \raisebox{-0.41cm}{\sffamily\fontsize{9.5pt}{11pt}\selectfont\color{reportMuted}December 2026}%
}

\DeclareRobustCommand{\RACNavTitle}{%
  \textcolor{racR}{R}\textcolor{racA}{A}\textcolor{racC}{C}\textcolor{racInk}{-Nav: Benchmarking and Improving Social}\\
  \textcolor{racInk}{Robot Navigation in Dynamic Human Environments}}
\title{\texorpdfstring{\RACNavTitle}{RAC-Nav: Benchmarking and Improving Social Robot Navigation in Dynamic Human Environments}}

\reportauthor[1,2,*]{Mengyang~Li}
\reportauthor[3,2,*]{Shengmin~Song}
\reportauthor[4,2]{Youquan~Liu}
\reportauthor[5]{Wenhui~Wei}
\reportauthor[2]{Alan~Liang}
\reportauthor[6]{Yu~Yang}
\reportauthor[2,\dagger]{Runnan~Chen}
\reportauthor[1,\dagger]{Yuexin~Ma}

\reportaffiliation[1]{ShanghaiTech University}
\reportaffiliation[2]{Shanghai Innovation Institute (ESI Lab)}
\reportaffiliation[3]{Southeast University}
\makeatletter
\let\rnFirstAffilRow\rn@affiliations
\let\rn@affiliations\@empty
\makeatother
\reportaffiliation[4]{Fudan University}
\reportaffiliation[5]{University of Science and Technology of China}
\reportaffiliation[6]{Zhejiang University}
\makeatletter
\preto\rn@affiliations{\rnFirstAffilRow\par\vspace{3pt}}
\makeatother

\reportresource[project]{\textbf{Project Page:}~rac-nav.github.io}{https://rac-nav.github.io/}
\reportresource[code]{\textbf{GitHub:}~RAC-Nav}{https://github.com/SII-ESILab/RAC-Nav}
\reportresource[data]{\textbf{Hugging Face:}~RAC-NavBench}{https://huggingface.co/datasets/SII-ESILab/RAC-NavBench}

\reportrole[*]{Equal contribution}
\reportrole[\dagger]{Corresponding authors}

\abstract{%
Navigating among people requires reaching goals, avoiding pedestrians, and obeying spatial rules, yet arrival rates capture only the first. We introduce \textbf{RAC-Nav} (Reach, Avoid, Comply), combining a closed-loop benchmark (\textbf{RAC-NavBench}) with a real-time safety harness (\textbf{RAC-Harness}). RAC-NavBench spans 32 indoor, outdoor, and transitional scenes (1,701,012~m$^2$), 269 routes (15.8~km), and 1,614 PointGoal and vision-and-language navigation (VLN) episodes across three nested crowd loads. Evaluating 25 specialized policies, two open-source vision-language models, four frontier large language models (LLMs), and human teleoperation yields three findings on the paired subset. \textbf{(I)} Crowds collapse safe arrivals despite high compliance: with a local planner, frontier LLMs average 78.1\% PointGoal and 61.7\% VLN arrival in moderate crowds, yet only 21.1\% and 12.5\% arrive without robot-initiated contact (SafeSR), trailing human VLN (28.1\%). \textbf{(II)} Delegation cuts API costs by up to 62\% compared with discrete control yet lowers PointGoal SafeSR across all four models, whereas a 10\,Hz predictive guard raises SafeSR without LLM calls. \textbf{(III)} Under blocking execution, pooled GPT-6.2 Astra SafeSR falls from 17.2\% with simulation paused during inference to 6.3\% in real time. Accordingly, RAC-Harness pairs asynchronous buffering with this guard without retraining, raising pooled SafeSR $5.2\times$ to 32.8\% in real time (28.1\% VLN, matching observed human SafeSR), $2.7\times$ to 46.9\% paused, and real-time RAC-SR@80 from 4.7\% to 25.0\%. On quadruped and humanoid robots, it deploys directly, avoids pedestrians, and keeps moving during cloud calls. Safe social navigation thus requires evaluating arrival, avoidance, and compliance in real time while supervising local motion between decisions.%
}

\AtBeginDocument{\hypersetup{%
  pdftitle={RAC-Nav: Benchmarking and Improving Social Robot Navigation in Dynamic Human Environments}}}

\begin{document}

\racnavtitlepage

\section{Introduction}
\label{sec:intro}

Mobile robots are moving from isolated laboratories into shared human spaces such as sidewalks, campuses, and public buildings. In these environments, how a robot reaches its destination matters as much as whether it gets there. A deployed robot must simultaneously reach its goal (\racpill{racR}{Reach}), avoid contact with moving pedestrians (\racpill{racA}{Avoid}), and stay on compliant surfaces such as walkways and crosswalks (\racpill{racC}{Comply}). Yet standard navigation evaluations~\cite{anderson2018evaluation,habitat2019,vlnce2020} still judge progress primarily by goal arrival and path efficiency, which cannot distinguish a safe, compliant trajectory from one that brushes past a pedestrian or cuts across a lawn to bypass a crowd. Existing specialized policies, embodied foundation models, and social navigation benchmarks remain fragmented across static indoor tasks, outdoor walkways, and crowd avoidance (Section~\ref{sec:related_work} and Table~\ref{tab:landscape}).

Beyond task and scene coverage, two protocol choices are essential for evaluating these systems. First, the same trajectory needs to be scored for arrival, contact, and compliance. Second, the evaluation clock determines whether pedestrians can move while a model deliberates. The second choice exposes a gap in how dual-system agents are supervised. A slow System~2 LLM may choose a waypoint that is semantically correct and stays on the walkway, yet the motion that follows is not necessarily safe. A fast System~1 local planner controls the robot until the next review and sees only the scene ahead. Pedestrians keep moving in that interval and create conflicts that the planner often fails to avoid. Waiting in place for each new decision avoids some of these conflicts, but under a running clock it leaves the robot stalled. Without both choices, an unsafe robot can look ready for deployment. These considerations motivate two central questions:
\begin{rqframe}
\begin{itemize}[label=, leftmargin=2.1em, itemindent=-2.1em, itemsep=3.5pt, topsep=0pt, parsep=0pt]
  \item \textcolor{reportAccent}{\bfseries Q1.}\enspace\emph{On matched routes, how do specialized policies, open-source VLMs, and frontier LLMs trade off arrival, pedestrian avoidance, and compliance as crowd density increases?}
  \item \textcolor{reportAccent}{\bfseries Q2.}\enspace\emph{When safe arrival fails, does the cause lie in high-level reasoning, in the crowd avoidance of the local planner, or in missing supervision between high-level decisions?}
\end{itemize}
\end{rqframe}

We introduce \emph{RAC-Nav}, combining a closed-loop benchmark (\emph{RAC-NavBench}) with a training-free runtime safety layer (\emph{RAC-Harness}). Built on UnrealZoo~\cite{unrealzoo}, RAC-NavBench pairs PointGoal and VLN across 269 shared routes (15.8~km) in 32 indoor, outdoor, and mixed scenes under strictly nested \emph{Static}, \emph{Moderate}, and \emph{High} crowds. Every trajectory is scored jointly on goal arrival (SR), arrival without robot-initiated pedestrian contact (SafeSR), permitted-surface compliance (DCR), and compliant safe arrival (RAC-SR@80, defined in Section~\ref{sec:bench_metrics}). On the 32-scene paired subset (\emph{Paired-32}), three patterns stand out (Figure~\ref{fig:overview}):
\begin{itemize}[label=\racbullet, leftmargin=1.25em, labelsep=0.55em, itemsep=3.5pt, topsep=4pt, parsep=0pt]
  \item \textbf{Arrival and compliance can coexist with frequent contact.} With \emph{FLUX} as their local planner, the four frontier LLMs average 78.1\% PointGoal and 61.7\% VLN arrival in \emph{Moderate} crowds while keeping roughly 90\% VLN DCR (and roughly 10 percentage points higher PointGoal DCR than specialized policies). Yet SafeSR averages only 21.1\% and 12.5\%, and none of these systems exceeds 18.8\% RAC-SR@80. Higher density widens this gap even when arrival rates change little.
  \item \textbf{Human teleoperation provides a reference on unseen routes.} Using forward RGB and an odometry trail under a running clock, an operator who had never seen the maps reaches 28.1\% VLN SafeSR, 93.0\% DCR, and 25.0\% RAC-SR@80. This exceeds every specialized VLN policy and all four delegated frontier LLMs under paused inference, with only paused discrete \emph{Claude Fable~5.2} higher among unguarded baselines.
  \item \textbf{The choice of local controller affects safe arrival.} Waypoint delegation lowers API cost and PointGoal SafeSR for all four frontier LLMs. Conversely, attaching a 10\,Hz predictive guard to four frozen planners improves SafeSR across all eight standalone and oracle-waypoint configurations without additional LLM calls. Although crowd detours lower DCR by 3 to 8 percentage points in seven configurations, mean RAC-SR@80 still rises from 5.9\% to 21.1\%.
\end{itemize}

However, these automated comparisons pause the simulator during inference. To isolate clock effects under a unified single-turn runtime, we evaluate \emph{GPT-6.2 Astra} pooled across all 64 \emph{Paired-32} PointGoal and VLN episodes. Under a continuously running clock, pedestrians keep moving during each model call (median 3.95~s). When the robot waits for each decision, pooled SafeSR falls from 17.2\% paused to 6.3\% (and pooled RAC-SR@80 from 12.5\% to 4.7\%). Letting it follow buffered waypoints while the LLM deliberates recovers arrivals, but unguarded motion drives pooled SafeSR down to 1.6\%.

These two failure modes, stalling during deliberation and moving unchecked between decisions, motivate \emph{RAC-Harness}, the training-free runtime component of RAC-Nav. Pairing asynchronous waypoint buffering with the 10\,Hz predictive guard lifts pooled real-time SafeSR to 32.8\% (28.1\% on VLN, matching the observed human SafeSR) and real-time RAC-SR@80 to 25.0\%, while also raising paused SafeSR to 46.9\% (39.1\% RAC-SR@80). Physical trials on a Unitree Go2 quadruped and an indoor Unitree G1 humanoid confirm that the same components transfer outside simulation without retraining.

This work makes three contributions.
\begin{enumerate}[label=\textcolor{reportAccent}{\bfseries(\arabic*)}, leftmargin=*, align=left, labelsep=0.55em, itemsep=3pt, topsep=3pt, parsep=0pt]
  \item \textbf{RAC-NavBench.} We provide 32 indoor, outdoor, and indoor--outdoor scenes with decoupled physical traversability and spatial compliance, paired PointGoal and VLN routes, strictly nested crowds, and both paused and real-time clocks.
  \item \textbf{System-level diagnosis.} We compare 25 specialized policies, two open-source VLMs, and four frontier LLMs against an oracle-route controller and human teleoperation, isolating how crowd density, action delegation, and decision latency govern safe arrival and compliance.
  \item \textbf{RAC-Harness.} Directly motivated by those execution bottlenecks, we design a training-free runtime layer combining asynchronous waypoint buffering with a 10\,Hz predictive safety guard that substantially improves real-time safe arrival and compliant joint success (RAC-SR@80) in simulation and transfers to physical robots.
\end{enumerate}

Upon publication, we will release all benchmark task definitions, route specifications, evaluation code, and redistributable source data.

\section{Related Work}
\label{sec:related_work}

\paragraph*{Specialized navigation policies.}
For PointGoal navigation, geometric and semantic planners such as iPlanner and ViPlanner~\cite{iplanner,viplanner} have been joined by generative diffusion and flow policies including NavDP, NavOL, X-NavDP, and FLUX~\cite{navdp,navol,xnavdp,flux}, alongside metric-geometry, web-video, and preference-aligned models~\cite{logoplanner,citywalker,limo,flowpilot}. Crowd-aware planners such as Falcon, SocialNav-Map, and SocialNav further incorporate pedestrian forecasting or spatial-rule priors~\cite{falcon,socialnav_map,socialnav}. For vision-and-language navigation (VLN), single-system video models~\cite{navid,uninavid,navila,streamvln}, dual-system slow--fast architectures~\cite{internvla_n1,dualvln}, and memory- or exploration-augmented policies~\cite{janusvln,awarevln,navida,omninav,lightnav0,abotn} ground route instructions in egocentric observations. Because these families are typically trained and tested in separate settings, dividing static indoor VLN from outdoor PointGoal and crowd avoidance from surface rules, we evaluate 25 official checkpoints on shared routes and crowds.

\paragraph*{Embodied foundation models and runtime harnesses.}
Large vision-language models (VLMs) and large language models (LLMs) are used zero-shot as visuomotor policies~\cite{astranomy,pear} or inside agentic pipelines with external tools and visual history for manipulation~\cite{openrua,amp1} and long-horizon navigation~\cite{mip,navgpt3,harnessvln,navharness}, complemented by self-improving and post-trained agents~\cite{navrsi,asena,enpire,embodyagent}. Other systems pair a slow high-level reasoner (System~2) with a fast local controller (System~1) through runtime monitoring or asynchronous action chunking~\cite{harness_vla,spotter,vlacorrector,sparkvln,rtc}. Yet most navigation evaluations still pause the simulator in static indoor rooms. They leave largely untested how slow high-level reasoning behaves when pedestrians keep moving between decisions outdoors and across indoor--outdoor transitions.

\paragraph*{Social and general navigation benchmarks.}
Existing closed-loop benchmarks still cover moving crowds, spatial rules, and real-time execution only in part (Table~\ref{tab:landscape}). Dynamic PointGoal and VLN suites include moving pedestrians without scoring surface compliance~\cite{socnavbench,hm3ds,falcon,flux,dualvln,omninavbench,havln2,dpedvln}. SPARK-VLN adds real-time execution across both tasks, but stays within indoor rooms without social groups, nested crowd densities, or walkway rules~\cite{sparkvln}. Conversely, ABotN-PointBench and I2O2I-Nav span indoor and outdoor spaces with spatial rules while omitting dynamic people~\cite{abotn,i2o2i_nav}. Outdoor urban suites combine crowds with road or traffic rules~\cite{metaurban,sidewalkbench,urbanbench,simworld_mmnav,socialnav}, yet omit paired real-time VLN, nested density sweeps, or indoor--outdoor transitions, and the SocialNav benchmark still counts runs with collisions as successful~\cite{socialnav}. Among existing suites, RT-SAFE~\cite{rtsafe} comes closest by pairing road rules with paused and real-time clocks on five outdoor PointGoal maps, but its discrete-action VLM setup omits VLN, indoor--outdoor routes, continuous planners, and waypoint delegation.

\begin{table}[!tb]
\centering
\begingroup

\setlength{\belowcaptionskip}{5pt}
\caption{\textbf{Coverage of closed-loop social navigation benchmarks.} Checks (\y) mark explicitly supported features and crosses (\nx) mark features unsupported or not stated. Tasks: \icoPG\ PointGoal, \icoVLN\ vision-and-language navigation, \icoObj\ object navigation, and \icoFree\ goal-free traversal. Under \emph{Scenes}, \emph{Mixed} denotes routes crossing between indoor and outdoor spaces. Under \emph{Humans}, \emph{Moving} denotes dynamic pedestrians, \emph{Social} coordinated moving and stationary activities (group walking, conversing, queueing), and \emph{Nested} strictly nested crowd densities on matched routes. Under \emph{Evaluation}, \emph{Compliance} scores travel on permitted surfaces, and \emph{Real-Time} keeps simulation time and pedestrians advancing during model inference. $^{\ast}$Also covers object navigation, human following, and embodied QA.}
\label{tab:landscape}
\endgroup
\begingroup
\linespread{1}\fontsize{7.6}{9.4}\selectfont
\setlength{\tabcolsep}{3.2pt}
\renewcommand{\arraystretch}{1.20}
\setlength{\aboverulesep}{0pt}\setlength{\belowrulesep}{0pt}
\newcommand{\z}{\rowcolor{rowzebra}}
\newcommand{\vn}[1]{\textcolor{muted}{#1}}
\newcommand{\hd}[1]{\textbf{\textcolor{subheadc}{#1}}}
\newcommand{\gl}{\arrayrulecolor{framegray}}
\newcommand{\dashsep}{\arrayrulecolor{framegray}\midrule\arrayrulecolor{black}}
\resizebox{\linewidth}{!}{%
\begin{tabular}{@{}l l l<{\hspace{4pt}} c *{3}{c} *{3}{c} *{2}{c}@{}}
\toprule
\rowcolor{headc}
& & & &
\multicolumn{3}{c}{\icoScenes\,\hd{Scenes}} &
\multicolumn{3}{c}{\icoHumans\,\hd{Humans}} &
\multicolumn{2}{c}{\icoEval\,\hd{Evaluation}}\\
\headfill\gl\cmidrule(lr){5-7}\cmidrule(lr){8-10}\cmidrule(l){11-12}\arrayrulecolor{black}
\rowcolor{headc}
\multirow{-2}{*}{\hd{Benchmark}} & \multirow{-2}{*}{\hd{Venue}} &
\multirow{-2}{*}{\hd{Simulator}} & \multirow{-2}{*}{\hd{Task}} &
\hd{Indoor} & \hd{Outdoor} & \hd{Mixed} &
\hd{Moving} & \hd{Social} & \hd{Nested} &
\hd{Compliance} & \hd{Real-Time}\\
\midrule
SocNavBench~\cite{socnavbench} & \vn{THRI'22} & HumANav & \icoPG & \nx & \y & \nx & \y & \y & \nx & \nx & \nx\\
\z HM3D-S~\cite{hm3ds} & \vn{ICCV'23} & Habitat & \icoPG & \y & \nx & \nx & \y & \nx & \nx & \nx & \nx\\
MetaUrban-12K~\cite{metaurban} & \vn{ICLR'25} & Panda3D & \icoPG & \nx & \y & \nx & \y & \nx & \nx & \y & \nx\\
\z Social-HM3D/MP3D~\cite{falcon} & \vn{ICRA'25} & Habitat & \icoPG & \y & \nx & \nx & \y & \nx & \nx & \nx & \nx\\
URBAN-BENCH~\cite{urbanbench} & \vn{CVPR'25} & Isaac Sim & \icoPG & \nx & \y & \nx & \y & \nx & \nx & \y & \nx\\
\z SimWorld-MMNav~\cite{simworld_mmnav} & \vn{NeurIPS'25} & UE5 (SimWorld) & \icoVLN & \nx & \y & \nx & \y & \nx & \nx & \nx & \nx\\
Social-VLN~\cite{dualvln} & \vn{ICLR'26} & Habitat & \icoVLN & \y & \nx & \nx & \y & \nx & \nx & \nx & \nx\\
\z SocialNav benchmark~\cite{socialnav} & \vn{CVPR'26} & Isaac Sim & \icoPG & \y & \y & \nx & \y & \nx & \nx & \y & \nx\\
OmniNavBench~\cite{omninavbench} & \vn{RSS'26} & Isaac Sim & \icoPG\,\icoVLN$^{\ast}$ & \y & \nx & \nx & \y & \nx & \nx & \nx & \nx\\
\z HA-VLN 2.0~\cite{havln2} & \vn{IROS'26} & Habitat & \icoVLN & \y & \y & \nx & \y & \y & \nx & \nx & \nx\\
DynBench~\cite{flux} & \vn{IROS'26} & Isaac Sim & \icoPG & \y & \nx & \nx & \y & \nx & \nx & \nx & \nx\\
\z SidewalkBench~\cite{sidewalkbench} & \vn{CoRL'26} & Isaac Sim & \icoFree & \nx & \y & \nx & \y & \y & \nx & \y & \nx\\
ABotN-PointBench~\cite{abotn} & \vn{arXiv'26} & 3DGS & \icoPG & \y & \y & \nx & \nx & \nx & \nx & \y & \nx\\
\z SPARK-VLN~\cite{sparkvln} & \vn{arXiv'26} & Habitat & \icoPG\,\icoVLN & \y & \nx & \nx & \y & \nx & \nx & \nx & \y\\
DPed-VLN~\cite{dpedvln} & \vn{arXiv'26} & Habitat & \icoVLN & \y & \nx & \nx & \y & \nx & \nx & \nx & \nx\\
\z RT-SAFE~\cite{rtsafe} & \vn{arXiv'26} & UE5 (SimWorld) & \icoPG & \nx & \y & \nx & \y & \nx & \y & \y & \y\\
I2O2I-Nav~\cite{i2o2i_nav} & \vn{arXiv'26} & Isaac Sim & \icoPG\,\icoObj & \y & \y & \y & \nx & \nx & \nx & \y & \nx\\
\dashsep
\rowcolor{band}
\textbf{RAC-NavBench} & \textbf{Ours} & UE5 (UnrealZoo) & \icoPG\,\icoVLN & \y & \y & \y & \y & \y & \y & \y & \y\\
\bottomrule
\end{tabular}%
}
\endgroup
\end{table}

\section{RAC-NavBench}
\label{sec:benchmark}
\label{sec:res_benchmark}
\label{sec:res_protocols}

\begin{figure}[!t]
\centering
\includegraphics[width=\linewidth]{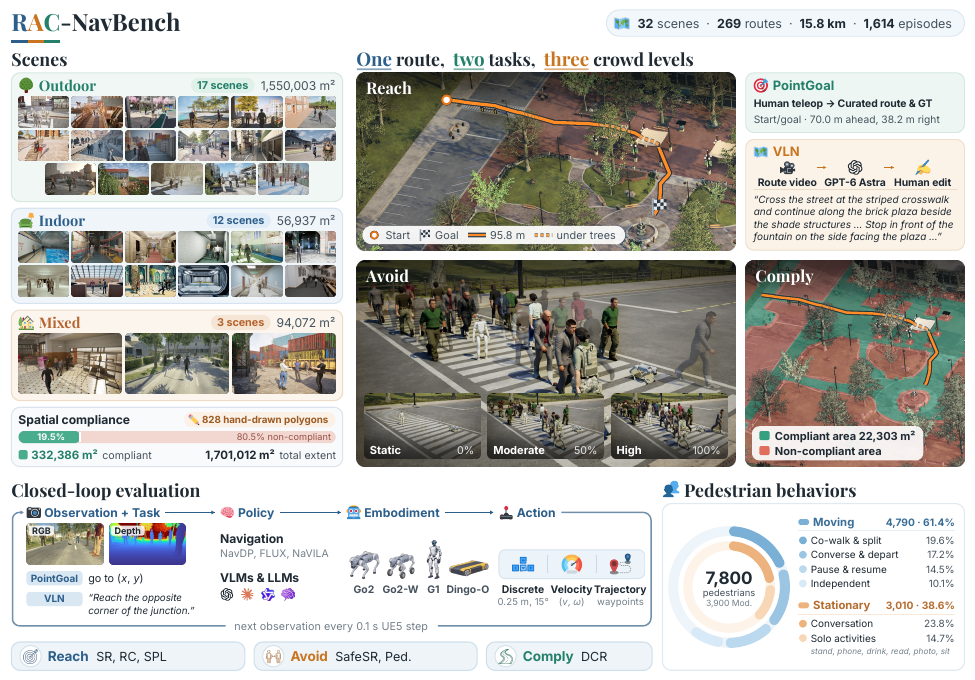}
\begingroup
\caption{\textbf{Design and evaluation pipeline of RAC-NavBench.} (\textbf{Left}) 32 UE5 scenes (17 outdoor, 12 indoor, 3 mixed) with total map extent and manually refined compliance coverage. (\textbf{Center and top right}) One route paired across PointGoal and VLN under nested \emph{Static} (0\%), \emph{Moderate} (50\%), and \emph{High} (100\%) crowds, evaluated against the scene's compliant-surface map. (\textbf{Bottom left}) Closed-loop 0.1~s step linking RGB-D inputs, policies, four embodiments, three action interfaces, and RAC metrics. (\textbf{Bottom right}) Composition of the 7,800 \emph{High}-density pedestrians (3,900 at \emph{Moderate}).}
\label{fig:benchmark}
\endgroup
\end{figure}

RAC-NavBench evaluates PointGoal and vision-and-language navigation (VLN) on shared routes with identical robot geometry, spatial-compliance maps, and strictly nested pedestrian schedules inside a 0.1~s closed-loop Unreal Engine~5 (UE5) simulator (Figure~\ref{fig:benchmark}). By decoupling physical traversability from surface compliance across discrete, velocity, and waypoint-trajectory interfaces, physically feasible shortcuts still incur compliance penalties.

\subsection{Scenes, spatial compliance, and nested crowds}
\label{sec:bench_construction}

\paragraph*{Scenes, embodiment, and preparation.}
RAC-NavBench spans 32 UE5 environments from UnrealZoo~\cite{unrealzoo} (12 indoor, 17 outdoor, and 3 indoor--outdoor transition scenes, Figure~\ref{fig:sup_scenes}). Although the benchmark supports four embodiments (Unitree Go2, Go2-W, G1, and Clearpath Dingo-O), all simulated comparisons use a unified Unitree Go2 model represented by a 64~cm UE capsule with built-in reciprocal velocity obstacle avoidance disabled. A forward camera mounted 20~cm ahead of and 23~cm above the capsule center supplies 640$\times$360 RGB and raw metric depth (90$^\circ$ horizontal field of view, 10$^\circ$ downward pitch). Interior door leaves are hidden at load time so doorways stay passable while preserving walls and door frames.

\paragraph*{Decoupled spatial layers.}
A 2.5D navigation mesh defines physically walkable surfaces, stairs, and ramps, whereas a separate compliance map marks sidewalks, crosswalks, footpaths, and indoor floors as compliant across single- and multi-level layouts and erodes boundaries inward by a 42~cm robot footprint radius. Lawns and roadways thus remain physically traversable without contributing compliant distance. Across the 32 maps, total horizontal extent is 1,701,012~m$^2$, with 332,386~m$^2$ marked compliant before erosion and refined by 828 hand-drawn polygons on 16 maps (Figure~\ref{fig:sup_compliance}).

\paragraph*{Routes and dual tasks.}
The 269 route families (73 indoor, 157 outdoor, and 39 indoor--outdoor, totaling 15.8~km) cross three crowd loads and two tasks to yield 1,614 episodes. Each family $i$ fixes the scene $\mathcal{M}_i$, start pose, goal, 3D expert reference route of length $L_i^{\mathrm{ref}} \in [11.2,\,177.0]$~m, and step budget under 0.1~s simulation steps (paused inference consumes no simulated steps):
\begin{equation}
N_i^{\max} = \max\!\left(N_{\mathcal{M}_i}^{\min},\ \left\lceil \frac{2\,L_i^{\mathrm{ref}}}{0.05\,\mathrm{m}} \right\rceil\right),
\label{eq:budget}
\end{equation}
\noindent where $N_{\mathcal{M}_i}^{\min}$ is the scene minimum step budget and 0.05~m is the nominal progress per step. \textbf{(1)~PointGoal} provides a body-frame goal vector and succeeds upon entering 0.5~m horizontally and 1.0~m vertically of the goal without a \texttt{STOP} action. \textbf{(2)~VLN} provides one sparse English landmark instruction (drafted with GPT-6 Astra and individually hand-edited, omitting pedestrians and road rules, and fixed across crowd loads), ending on the first \texttt{STOP} and succeeding within 2.0~m indoors/mixed or 3.0~m outdoors.

\begin{figure}[!t]
\centering
\includegraphics[width=\linewidth]{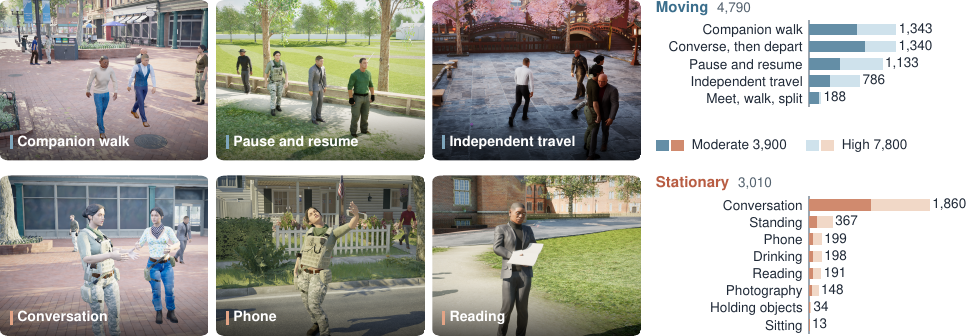}
\begingroup
\caption{\textbf{Moving and stationary pedestrians in RAC-NavBench.} (\textbf{Left}) Examples of coordinated movement (top) and stationary activities (bottom). (\textbf{Right}) Full bar lengths and printed counts give the number of pedestrians assigned to each activity at \emph{High} density. Darker segments show the pedestrians retained at \emph{Moderate} with the same schedules.}
\label{fig:methods_crowds}
\endgroup
\end{figure}

\paragraph*{Strictly nested crowds.}
Each route fixes the scene, start, and goal across \emph{Static} (empty), \emph{Moderate}, and \emph{High} (Figure~\ref{fig:methods_crowds}). \emph{High} populates 0.45 of estimated free-space capacity at 200~cm spacing, yielding 7,800 pedestrians (61.4\% moving across five coordinated/solo patterns and 38.6\% stationary across eight social activities near route margins). \emph{Moderate} retains exactly 50\% as intact social groups with identical trajectories, timing, and appearances:
\begin{equation}
\mathcal{H}_i^{\mathrm{M}} \subseteq \mathcal{H}_i^{\mathrm{H}}, \qquad \mathbf{h}_{ij}^{\mathrm{M}}(t) = \mathbf{h}_{ij}^{\mathrm{H}}(t) \quad \forall j \in \mathcal{H}_i^{\mathrm{M}},
\label{eq:nested}
\end{equation}
\noindent where $\mathcal{H}_i^{\mathrm{M}}$ and $\mathcal{H}_i^{\mathrm{H}}$ are the pedestrian sets on route $i$ and $\mathbf{h}_{ij}(t)$ is pedestrian $j$'s state at time $t$. Schedules replay on a shared world clock without reacting to the robot.

\subsection{Three-axis evaluation metrics}
\label{sec:bench_metrics}

Each executed trajectory $\mathbf{p}_i(t)$ and the synchronized pedestrian trajectories are scored on arrival, pedestrian avoidance, and compliance, aggregated per task and crowd load.

\begin{racband}{racR}{Reach}
Let $A_i \in \{0, 1\}$ denote goal arrival, so $\mathrm{SR}_i = A_i$, and episodes continue after contacts. With 3D executed length $L_i^{\mathrm{act}} = \sum_k \|\mathbf{p}_{i,k} - \mathbf{p}_{i,k-1}\|_2$, success weighted by path length (SPL) and route completion (RC) are
\begin{equation}
\mathrm{SPL}_i = A_i\,\frac{L_i^{\mathrm{ref}}}{\max(L_i^{\mathrm{ref}}, L_i^{\mathrm{act}})}, \qquad
\mathrm{RC}_i = \begin{cases} 1, & A_i = 1,\\ \operatorname{clip}\!\left(\max_k \hat{s}_{i,k} / L_i^{\mathrm{ref}},\, 0,\, 1\right), & A_i = 0, \end{cases}
\label{eq:reach}
\end{equation}
where $\hat{s}_{i,k}$ is the reference-path arc length reached within a 1.0~m lateral and vertical corridor.
\end{racband}

\begin{figure}[!t]
\centering
\includegraphics[width=\linewidth]{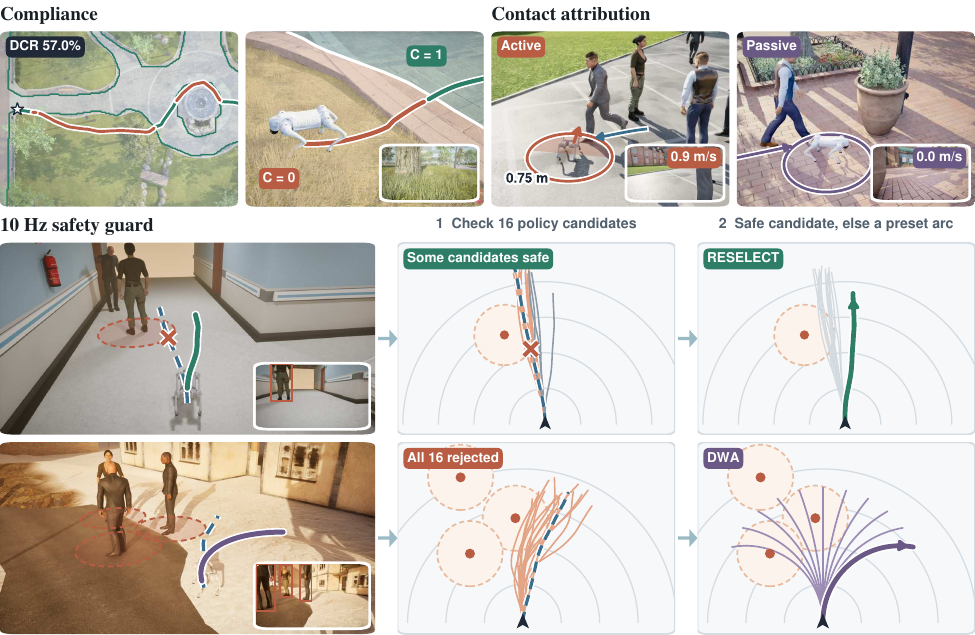}
\begingroup
\caption{\textbf{Trajectory scoring and safety screening.} (\textbf{Top left}) DCR is the path fraction on footprint-eroded permitted ground ($C=1$). (\textbf{Top right}) A moving robot incurs active contact whereas a stationary robot receives passive contact. (\textbf{Bottom}) Dashed lines mark the blocked native trajectory. The guard selects a safe policy proposal (\texttt{RESELECT}) or falls back to preset arcs (\texttt{DWA}), with apricot showing rejected proposals and purple showing preset arcs (chosen arc in bold).}
\label{fig:methods_geometry}
\endgroup
\end{figure}

\begin{racband}{racA}{Avoid}
Contact scoring applies uniform geometry across all controllers (Figure~\ref{fig:methods_geometry}), combining a 0.45~m robot radius and a 0.30~m pedestrian radius:
\begin{equation}
\|\mathbf{p}_{i,k}^{xy} - \mathbf{h}_{ij,k}^{xy}\|_2 \le 0.75\,\mathrm{m} \quad \text{and} \quad |p_{i,k}^{z} - h_{ij,k}^{z}| \le 1.20\,\mathrm{m}.
\label{eq:contact}
\end{equation}
Events close after horizontal separation exceeds 0.85~m for three consecutive steps (10~cm hysteresis) and evaluate all pedestrians regardless of occlusion or camera view. \emph{Ped.} counts all pedestrian contacts per episode (excluding static obstacles), distinguishing single brushes from repeated collisions. Each event is classified once at onset: contacts are passive if the robot is stationary (moving $< 3$~cm over the prior 0.3~s and $< 1$~cm in the last step) or approached from behind by a faster-closing pedestrian, and active otherwise. Letting $H_i^{\mathrm{act}} \in \{0, 1\}$ indicate any active contact,
\begin{equation}
\mathrm{SafeSR}_i = A_i\,(1 - H_i^{\mathrm{act}}),
\label{eq:safesr}
\end{equation}
whereas \emph{Strict-SafeSR} disqualifies arrivals with any contact (active or passive).
\end{racband}

\begin{racband}{racC}{Comply and joint score}
For nonzero-length trajectories, distance compliance ratio (DCR) measures the path fraction on footprint-eroded compliant ground ($C_i(t) = 1$, Figure~\ref{fig:methods_geometry}):
\begin{equation}
\mathrm{DCR}_i = \frac{1}{L_i^{\mathrm{act}}} \int_0^{T_i} C_i(t)\,\|\dot{\mathbf{p}}_i(t)\|_2\,dt.
\label{eq:dcr}
\end{equation}
The joint score credits only safe arrivals maintaining at least $\tau$ compliance,
\begin{equation}
\mathrm{RAC\text{-}SR}@\tau_i = \mathrm{SafeSR}_i\,\mathbb{I}\!\left[\mathrm{DCR}_i \ge \tau\right],
\label{eq:racsr}
\end{equation}
using $\tau = 80\%$ in the main text and verifying ordering stability at 85\% and 90\%.
\end{racband}

\subsection{Evaluated paradigms, route scopes, and statistical protocol}
\label{sec:bench_protocols}

We retain each specialized policy's native sensors while matching observations, budgets, and crowd schedules within every model comparison.
\begin{enumerate}[label=\textcolor{reportAccent}{\bfseries(\Roman*)}, leftmargin=*, align=left, labelsep=0.55em, itemsep=3pt, topsep=3pt, parsep=0pt]
  \item \textbf{Specialized policies.} All 25 published policies (13 PointGoal, 12 VLN, Table~\ref{tab:paired32}) run from official checkpoints with thin I/O adapters adding no route priors, forecasts, or road rules.
  \item \textbf{Local open-source VLMs.} RynnBrain~1.1-9B~\cite{rynnbrain} and Qwen3.8-27B~\cite{qwen38} (served via vLLM) receive RGB, 4--8 history frames, the goal or instruction, and road rules, outputting either 1--5 discrete motion primitives (0.25~m forward, 15$^\circ$ turn, 0.5~s \texttt{WAIT}, or VLN \texttt{STOP}) or a waypoint for FLUX~\cite{flux}.
  \item \textbf{Cloud frontier LLMs.} GPT-6.2 Astra and GPT-6.2 Sol run via Codex CLI, and Claude Fable~5.2 and Claude Opus~5.5 via Claude Code, each starting a fresh session per episode with 640$\times$360 RGB-D, 0.5~s history, odometry, an online 2.5D depth height map, and fixed walkway rules. In \emph{+~FLUX} mode, the LLM delegates waypoints to 10\,Hz \emph{FLUX}.
  \item \textbf{Reference baselines.} \emph{Oracle + FLUX} supplies compliant reference waypoints every 1.0~s and VLN \texttt{STOP} without pedestrian forecasts. Human teleoperation provides a real-time reference on the 32 \emph{Paired-32 Moderate} VLN episodes: an operator unfamiliar with the test scenes steered via keyboard using live forward RGB, an odometry trail without scene geometry, basic motion/contact cues, road rules, and the VLN instruction, with no depth, height map, reference route, or pedestrian forecast.
\end{enumerate}

\paragraph*{Benchmark scopes and interface comparison.}
Two route sets serve different comparisons (evaluation inventory in Table~\ref{tab:sup_inventory}). \emph{Full-269 Moderate} runs 31 zero-API entries across all 269 \emph{Moderate} routes, including all 25 specialized policies, both open-source VLMs, and \emph{Oracle + FLUX} (16 PointGoal and 15 VLN entries, full results in Figure~\ref{fig:sup_full269} and Table~\ref{tab:sup_full269}). \emph{Paired-32} selects the median-length route from each scene before evaluation. Across three crowd loads, each specialized policy runs 96 episodes, while each VLM, frontier LLM, and \emph{Oracle + FLUX} runs 192 episodes across both tasks. Interface and clock comparisons use 64 \emph{Moderate} episodes per setting, and human teleoperation covers the 32 \emph{Moderate} VLN episodes. Main automated comparisons pause the simulator during inference, whereas human teleoperation evaluates \emph{Moderate} VLN under a continuously running clock. In Table~\ref{tab:interface}, \emph{Discrete} and \emph{+~FLUX} are paired under paused inference. Token totals include cached input, API costs use list prices, and model time reports the median per-episode sum of model request durations.

\paragraph*{Statistical analysis and subset calibration.}
Episodes carry equal weight within each task and load, with DCR averaged over nonzero-length paths and \emph{Ped.} over dynamic episodes. Pooled waiting shares weight episodes by control ticks. We compute 95\% percentile confidence intervals from 2,000 paired scene-level bootstrap resamples across the 32 scenes (Table~\ref{tab:cost_ci}), and report exact paired gain and loss counts alongside net percentage-point shifts for multi-configuration binary contrasts. Comparing all 31 zero-API entries between \emph{Paired-32 Moderate} and the remaining 237 \emph{Moderate} routes (Table~\ref{tab:calibration}) shows strong rank agreement on SR (Spearman $\rho = 0.95$ on PointGoal and $\rho = 0.87$ on VLN), while DCR is omitted because scene-type weights differ across the two sets.

\section{RAC-Harness}
\label{sec:method}

\subsection{Execution clocks}
\label{sec:method_clocks}

A \emph{Paused} clock freezes simulation during inference ($\Delta = 0$), whereas a \emph{Real-Time} clock advances robot and pedestrians through elapsed decision latency $\Delta$. \emph{Sync} halts during each call, \emph{Async} executes buffered waypoints (coinciding with \emph{Sync} when paused), and \emph{Async + Guard} adds predictive supervision (RAC-Harness). All GPT-6.2 Astra rows in Table~\ref{tab:realtime} share one lightweight single-turn runtime with FLUX~\cite{flux} and NaVILA~\cite{navila} as local references, assigning each waiting tick to one of four mutually exclusive causes (awaiting plan, yielding, look-around, or recovery).

\subsection{Two-clock architecture and predictive safety guard}
\label{sec:method_arch}

\begin{figure}[!t]
\centering
\input{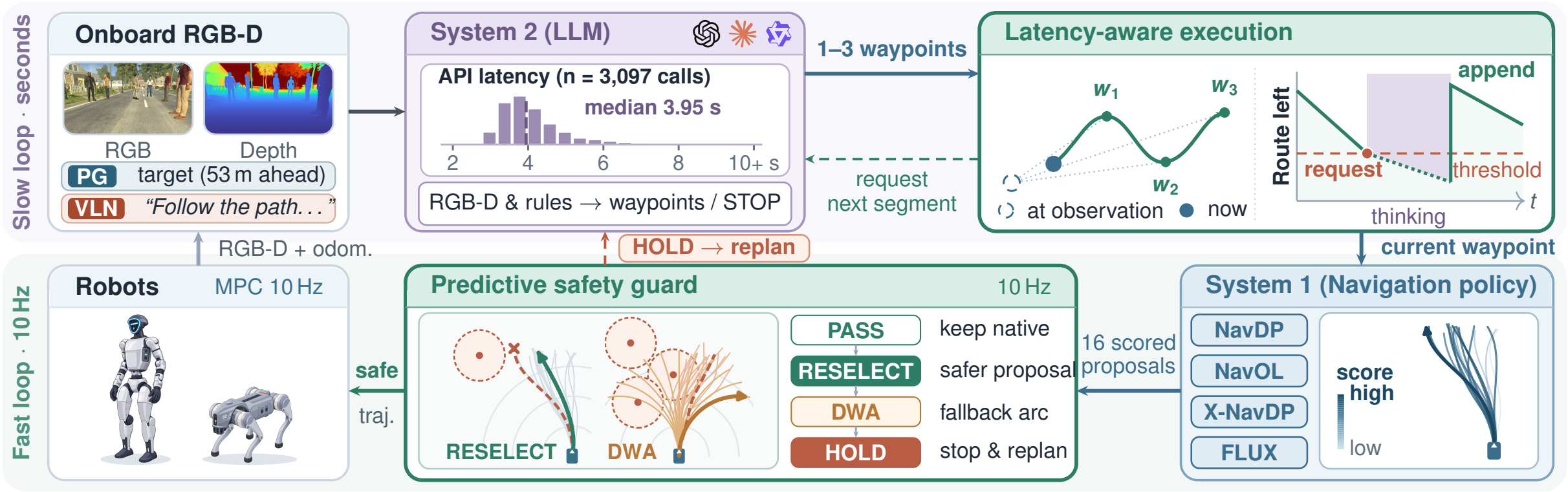}
\caption{\textbf{Two-clock runtime architecture of RAC-Harness.} System~2 (slow loop, seconds) authorizes a world-anchored buffer of 1--3 waypoints from onboard RGB-D, task goals, and walkway rules, issuing asynchronous refill requests before the buffer depletes. System~1 (fast loop, 10\,Hz) proposes 16 scored local trajectories while the decoupled predictive safety guard screens each candidate against Kalman-tracked pedestrian motion, selecting \texttt{PASS}, \texttt{RESELECT}, a \texttt{DWA} fallback arc, or \texttt{HOLD} to stop and trigger immediate replanning (PG denotes PointGoal).}
\label{fig:harness_arch}
\end{figure}

Building on asynchronous execution and runtime safety monitoring~\cite{navgpt3,spotter,rtc}, RAC-Harness links a frozen LLM to a 10\,Hz RGB-D planner from onboard 640$\times$360 RGB-D and odometry without retraining (Figure~\ref{fig:harness_arch}), with all parameters fixed on an isolated City development split (Table~\ref{tab:harness_params}, Figures~\ref{fig:sup_citydev} and~\ref{fig:sup_cityroutes}, and extended implementation details in Section~\ref{sec:sup_methods}).

\begin{enumerate}[label=\textcolor{reportAccent}{\bfseries(\Roman*)}, leftmargin=*, align=left, labelsep=0.55em, itemsep=3pt, topsep=3pt, parsep=0pt]
  \item \textbf{Latency-aware waypoint execution.} A bounded buffer anchors 1--3 waypoints in world coordinates. Dividing remaining buffered path length by nominal speed (1.0~m\,s$^{-1}$) estimates remaining travel time $\widehat{T}_{\mathrm{remaining}}$, triggering one asynchronous refill request when
  \begin{equation}
  \widehat{T}_{\mathrm{remaining}} \le Q_{0.90}(L_{\mathrm{think}}) + 1.0\,\mathrm{s},
  \label{eq:refill}
  \end{equation}
  \noindent where $Q_{0.90}(L_{\mathrm{think}})$ is the running 90th percentile of decision latency (the refill threshold is set to zero under paused or synchronous clocks), and the robot halts cleanly if the buffer empties.
  \item \textbf{Decoupled 10\,Hz predictive safety guard.} At each control tick, YOLO26n detects people, torso depth localizes them for constant-velocity Kalman tracking, and human pixels are separated from the static obstacle map while depth clustering tracks distant movers. Candidate trajectories (with braking tails) are screened against predicted 3.5~s pedestrian motion using the 0.75~m contact boundary and 0.85~m margin (Figure~\ref{fig:methods_geometry}), selecting \texttt{PASS}, \texttt{RESELECT}, \texttt{DWA}, or \texttt{HOLD} in priority order (Table~\ref{tab:harness_params}).
  \item \textbf{Stale-command rejection.} A monotonic authority epoch increments on every \texttt{HOLD} and rejects stale forward commands while keeping brake, \texttt{WAIT}, and \texttt{STOP} always active. Scripted delay sweeps ($\Delta \in \{0, 2, 4, 8\}$~s, Figure~\ref{fig:harness}B) ran on the same isolated City development split.
\end{enumerate}

\paragraph*{Cross-policy safety-guard transfer.}
To isolate local supervision without LLM calls, we attach the same 10\,Hz guard to four frozen RGB-D planners with scored candidates (NavDP~\cite{navdp}, NavOL~\cite{navol}, X-NavDP~\cite{xnavdp}, and FLUX~\cite{flux}) on \emph{Paired-32 Moderate} PointGoal, both standalone and with zero-latency reference waypoints at a fixed 10~m lookahead (unlike Table~\ref{tab:paired32}, where \emph{Oracle + FLUX} refreshes reference waypoints every 1.0~s).

\section{Experiments}
\label{sec:experiments}

\subsection{Crowds separate arrival from safe arrival}
\label{sec:res_crowds}

\begin{figure}[!t]
\centering
\includegraphics[width=\linewidth]{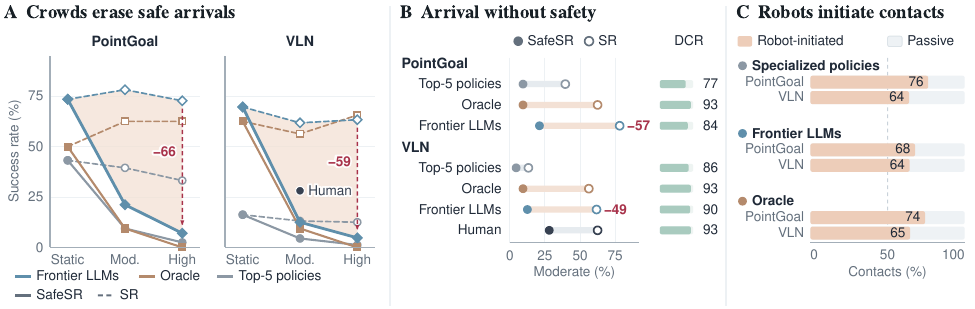}
\begingroup
\caption{\textbf{Arrival and safe arrival across crowd loads.} (\textbf{A}) Dashed lines show SR, solid lines show SafeSR, the labeled dot marks human SafeSR on \emph{Moderate} VLN, and arrows give the SR--SafeSR gap at \emph{High}. (\textbf{B}) At \emph{Moderate}, open and filled markers compare SR and SafeSR, and bars show DCR. In A and B, Top-5 averages the five highest-SR specialized policies per task, Frontier LLMs averages the four \emph{+~FLUX} models, and Oracle denotes \emph{Oracle + FLUX}. (\textbf{C}) Contacts at \emph{Moderate} pooled by task for all specialized policies, the frontier LLMs, and Oracle, split at onset into robot-initiated (active) and passive.}
\label{fig:crowd}
\endgroup
\end{figure}

For \textbf{Q1}, we first compare each automated system with itself as pedestrians are added to a route. We then compare arrival, safe arrival, and compliance on the same trajectories at \emph{Moderate} density (Figure~\ref{fig:crowd} and Table~\ref{tab:paired32}).

\textbf{Crowds reduce safe arrival even with a reference route.} On \emph{Paired-32} PointGoal, \emph{SocialNav}, \emph{FLUX}, and \emph{X-NavDP} still complete roughly two-fifths to half of their routes at \emph{Moderate} density. Their safe arrival rates fall by about 30 to 40 percentage points relative to empty scenes (Figure~\ref{fig:crowd}A,B and Table~\ref{tab:paired32}). \emph{SocialNav} has the highest specialized PointGoal arrival rate (53.1\%) at \emph{Moderate}, but its SafeSR falls below 10\% and reaches zero at \emph{High}. Only one of its three safe arrivals keeps 80\% of the path on permitted ground, so its RAC-SR@80 is 3.1\%. Giving \emph{Oracle + FLUX} a compliant reference route preserves arrival on both tasks. Its SafeSR still falls from half or more in empty scenes to under 10\% at \emph{Moderate} and zero at \emph{High}. Specialized VLN policies start from a lower baseline, with at most 21.9\% arrival even in empty scenes. The broader sample gives a similar result. On all 269 \emph{Moderate} routes, leading PointGoal policies complete roughly two-fifths to half of their routes, yet none exceeds 11.9\% SafeSR. Specialized VLN policies remain below 3\% SafeSR.

\textbf{Local VLMs often stay on permitted ground but fail to finish.} Both \emph{RynnBrain~1.1-9B} and \emph{Qwen3.8-27B} receive explicit spatial rules and choose discrete actions. Their \emph{Moderate} VLN compliance is comparable to that of policies that make greater progress (Table~\ref{tab:paired32}). A short trajectory close to a permitted starting point can also earn a high DCR. On multi-turn routes the models sometimes hesitate, loop, or stop making progress until timeout. On both \emph{Paired-32 Moderate} and the full 269-route suite, \emph{RynnBrain~1.1-9B} finishes roughly one-fifth of PointGoal routes and none on VLN. \emph{Qwen3.8-27B} rarely completes either task.

\textbf{Frontier LLMs reach more goals than specialized policies.} With waypoint delegation to \emph{FLUX} (denoted \emph{+~FLUX}), all four frontier LLMs exceed the specialized policies' arrival rates at \emph{Moderate} (Figure~\ref{fig:crowd}B and Table~\ref{tab:paired32}). PointGoal SR ranges from 69 to 84\% (mean 78.1\%), with \emph{GPT-6.2 Astra} reaching the most goals. VLN SR ranges from 56 to 69\% (mean 61.7\%), led by \emph{Claude Fable~5.2}. Even the lowest of these VLN rates exceeds twice the best specialized result. The frontier models receive walkway rules in their prompts. Their mean PointGoal DCR is about 10 percentage points higher than the specialized-policy mean, and their mean VLN DCR is about 90\%.

The gap between arrival and safe arrival widens sharply as crowds thicken. At \emph{Moderate}, frontier SafeSR averages 21.1\% on PointGoal and 12.5\% on VLN (19--25\% and 6--19\% across models), leaving a 50 to 60 percentage-point gap below SR. Moving from \emph{Static} to \emph{High} barely alters mean arrival, which shifts from 73.4\% to 72.7\% on PointGoal and from 69.5\% to 63.3\% on VLN (Figure~\ref{fig:crowd}A). Even in \emph{High} crowds, \emph{GPT-6.2 Astra} still finishes 81.3\% of PointGoal routes and \emph{Claude Fable~5.2} reaches 71.9\% on VLN, yet every frontier model loses 53 to 78 percentage points of SafeSR over the same density sweep, driving mean SafeSR down to 7.0\% on PointGoal and 4.7\% on VLN. Requiring at least 80\% compliance at \emph{Moderate} reduces the frontier mean further to 16.4\% RAC-SR@80 on PointGoal and 12.5\% on VLN, and no automated entry in Table~\ref{tab:paired32} exceeds 18.8\% on this joint score.

\begin{table}[!t]
\centering
\begingroup

\setlength{\belowcaptionskip}{3pt}
\caption{\textbf{Arrival, safety, and compliance on Paired-32.} Automated systems run with paused inference across \emph{Static} (no crowd), \emph{Moderate} (half crowd), and \emph{High} (full crowd). Human teleoperation runs in real time on unseen \emph{Moderate} VLN routes. \emph{Venue} gives publication venue or model release year, and \emph{+~FLUX} delegates waypoints to FLUX. SR (arrival), SafeSR (arrival without robot-initiated contact), and DCR (permitted-surface distance) are percentages. \emph{Ped.} counts all pedestrian contacts per episode. Arrows show percentage-point shifts from \emph{Static}. \textbf{Bold} and \underline{underline} mark best and second-best nonreference values per task and load (DCR requires $\mathrm{SR}>0\%$, \emph{Ped.} unranked).}
\label{tab:paired32}
\endgroup
\begingroup
\linespread{1}\fontsize{7.1}{8.5}\selectfont
\setlength{\tabcolsep}{0.65pt}
\renewcommand{\arraystretch}{1.04}
\setlength{\aboverulesep}{0pt}\setlength{\belowrulesep}{0pt}
\newcommand{\z}{\rowcolor{rowzebra}}
\newcommand{\vn}[1]{\textcolor{muted}{#1}}
\renewcommand{\dn}[1]{{\fontsize{5.9}{6.5}\selectfont\textcolor{downc}{$\downarrow$#1}}}
\renewcommand{\upc}[1]{{\fontsize{5.9}{6.5}\selectfont\textcolor{upc}{$\uparrow$#1}}}
\renewcommand{\eqd}{{\fontsize{5.9}{6.5}\selectfont\textcolor{muted}{$\pm$0.0}}}
\newcommand{\hdash}{\textcolor{absentc}{--}}
\begin{tabularx}{\linewidth}{@{}>{\raggedright\arraybackslash}p{85pt}>{\raggedright\arraybackslash}p{34pt}>{\hsize=0.62\hsize\linewidth=\hsize}C>{\hsize=0.72\hsize\linewidth=\hsize}C<{\hspace{2.2pt}}>{\hsize=1.18\hsize\linewidth=\hsize}C>{\hsize=1.26\hsize\linewidth=\hsize}C>{\hsize=1.18\hsize\linewidth=\hsize}C>{\hsize=0.71\hsize\linewidth=\hsize}C<{\hspace{2.2pt}}>{\hsize=1.18\hsize\linewidth=\hsize}C>{\hsize=1.26\hsize\linewidth=\hsize}C>{\hsize=1.18\hsize\linewidth=\hsize}C>{\hsize=0.71\hsize\linewidth=\hsize}C@{}}
\toprule
\rowcolor{headc}
& & \multicolumn{2}{c}{\textbf{Static}} &
\multicolumn{4}{c}{\textbf{Moderate (vs.\ Static)}} &
\multicolumn{4}{c}{\textbf{High (vs.\ Static)}}\\
\headfill\cmidrule(lr){3-4}\cmidrule(lr){5-8}\cmidrule(l){9-12}
\rowcolor{headc}
\multirow{-2}{*}{\textbf{Method}} & \multirow{-2}{*}{\textbf{Venue}} & SR$\uparrow$ & DCR$\uparrow$ &
SR$\uparrow$ & SafeSR$\uparrow$ & DCR$\uparrow$ & Ped.$\downarrow$ &
SR$\uparrow$ & SafeSR$\uparrow$ & DCR$\uparrow$ & Ped.$\downarrow$\\
\midrule
\taskgrp{12}{PointGoal}
\subgrp{12}{Oracle Reference}
Oracle + FLUX & \hdash & 50.0 & 90.3 & 62.5\,\upc{12.5} & 9.4\,\dn{40.6} & 93.0\,\upc{2.7} & 2.31 & 62.5\,\upc{12.5} & 0.0\,\dn{50.0} & 82.8\,\dn{7.5} & 4.56\\
\subgrp{12}{Navigation Policies}
iPlanner~\cite{iplanner} & \vn{RSS'23} & 31.3 & 74.6 & 28.1\,\dn{3.1} & 15.6\,\dn{15.6} & 73.2\,\dn{1.3} & 0.81 & 28.1\,\dn{3.1} & \second{6.3}\,\dn{25.0} & 73.6\,\dn{0.9} & 1.84\\
\z ViPlanner~\cite{viplanner} & \vn{ICRA'24} & 25.0 & 79.6 & 21.9\,\dn{3.1} & 6.3\,\dn{18.8} & 73.0\,\dn{6.7} & 1.31 & 15.6\,\dn{9.4} & 0.0\,\dn{25.0} & 75.2\,\dn{4.4} & 2.41\\
Falcon~\cite{falcon} & \vn{ICRA'25} & 15.6 & 76.3 & 15.6\,\eqd & 3.1\,\dn{12.5} & 71.7\,\dn{4.6} & 1.34 & 9.4\,\dn{6.3} & 0.0\,\dn{15.6} & 75.7\,\dn{0.6} & 2.97\\
\z SocialNav-Map~\cite{socialnav_map} & \vn{arXiv'25} & 6.3 & 75.1 & 3.1\,\dn{3.1} & 3.1\,\dn{3.1} & 73.7\,\dn{1.4} & 1.25 & 0.0\,\dn{6.3} & 0.0\,\dn{6.3} & 75.9\,\upc{0.9} & 2.69\\
CityWalker~\cite{citywalker} & \vn{CVPR'25} & 34.4 & 60.6 & 25.0\,\dn{9.4} & 6.3\,\dn{28.1} & 66.5\,\upc{5.9} & 1.06 & 34.4\,\eqd & \second{6.3}\,\dn{28.1} & 65.3\,\upc{4.7} & 2.41\\
\z LiMo~\cite{limo} & \vn{arXiv'26} & 15.6 & 81.6 & 18.8\,\upc{3.1} & 3.1\,\dn{12.5} & 75.0\,\dn{6.7} & 0.97 & 15.6\,\eqd & 0.0\,\dn{15.6} & 72.4\,\dn{9.2} & 2.19\\
LoGoPlanner~\cite{logoplanner} & \vn{ICRA'26} & 6.3 & 66.3 & 3.1\,\dn{3.1} & 3.1\,\dn{3.1} & 65.1\,\dn{1.3} & 1.25 & 6.3\,\eqd & 0.0\,\dn{6.3} & 70.8\,\upc{4.5} & 3.47\\
\z NavDP~\cite{navdp} & \vn{ICRA'26} & 40.6 & 82.6 & 31.3\,\dn{9.4} & 6.3\,\dn{34.4} & 81.2\,\dn{1.5} & 1.12 & 37.5\,\dn{3.1} & 3.1\,\dn{37.5} & 78.4\,\dn{4.3} & 2.16\\
NavOL~\cite{navol} & \vn{ICML'26} & 40.6 & 77.9 & 31.3\,\dn{9.4} & 3.1\,\dn{37.5} & 78.1\,\upc{0.2} & 2.00 & 28.1\,\dn{12.5} & \second{6.3}\,\dn{34.4} & 76.9\,\dn{1.0} & 2.81\\
\z X-NavDP~\cite{xnavdp} & \vn{arXiv'26} & 40.6 & 77.8 & 37.5\,\dn{3.1} & 12.5\,\dn{28.1} & 78.0\,\upc{0.2} & 1.44 & 25.0\,\dn{15.6} & 0.0\,\dn{40.6} & 73.1\,\dn{4.6} & 2.03\\
FLUX~\cite{flux} & \vn{IROS'26} & 43.8 & 77.9 & 43.8\,\eqd & 15.6\,\dn{28.1} & 75.5\,\dn{2.4} & 1.28 & 31.3\,\dn{12.5} & 3.1\,\dn{40.6} & 75.5\,\dn{2.4} & 2.34\\
\z SocialNav~\cite{socialnav} & \vn{CVPR'26} & 50.0 & 68.8 & 53.1\,\upc{3.1} & 9.4\,\dn{40.6} & 73.3\,\upc{4.5} & 2.00 & 43.8\,\dn{6.3} & 0.0\,\dn{50.0} & 72.1\,\upc{3.3} & 4.00\\
FlowPilot-DST~\cite{flowpilot} & \vn{CoRL'26} & 12.5 & 69.9 & 6.3\,\dn{6.3} & 3.1\,\dn{9.4} & 73.9\,\upc{4.0} & 2.12 & 12.5\,\eqd & \second{6.3}\,\dn{6.3} & 71.3\,\upc{1.3} & 2.84\\
\subgrp{12}{Open-Source VLMs (Discrete Actions)}
\icoRynn RynnBrain 1.1-9B & \vn{arXiv'26} & 21.9 & 72.7 & 21.9\,\eqd & 6.3\,\dn{15.6} & 75.3\,\upc{2.6} & 1.63 & 18.8\,\dn{3.1} & 3.1\,\dn{18.8} & 73.1\,\upc{0.4} & 2.19\\
\z \icoQwen Qwen3.8-27B & \vn{2026} & 6.3 & 79.6 & 0.0\,\dn{6.3} & 0.0\,\dn{6.3} & 79.2\,\dn{0.3} & 1.81 & 0.0\,\dn{6.3} & 0.0\,\dn{6.3} & 82.9\,\upc{3.3} & 5.38\\
\subgrp{12}{Frontier LLMs (+ FLUX)}
\icoOpenAI GPT-6.2 Astra & \vn{2026} & \second{78.1} & \second{82.9} & \best{84.4}\,\upc{6.3} & 18.8\,\dn{59.4} & \best{86.4}\,\upc{3.5} & 2.44 & \best{81.3}\,\upc{3.1} & \second{6.3}\,\dn{71.9} & \second{81.9}\,\dn{1.0} & 3.09\\
\z \icoOpenAI GPT-6.2 Sol & \vn{2026} & \best{81.3} & \best{84.3} & \second{81.3}\,\eqd & 18.8\,\dn{62.5} & \second{85.6}\,\upc{1.2} & 2.56 & \second{78.1}\,\dn{3.1} & 3.1\,\dn{78.1} & \best{84.0}\,\dn{0.4} & 4.19\\
\icoClaude Claude Fable 5.2 & \vn{2026} & 71.9 & 80.0 & 78.1\,\upc{6.3} & \second{21.9}\,\dn{50.0} & 82.4\,\upc{2.3} & 1.94 & 71.9\,\eqd & \best{9.4}\,\dn{62.5} & 78.6\,\dn{1.4} & 3.78\\
\z \icoClaude Claude Opus 5.5 & \vn{2026} & 62.5 & 78.7 & 68.8\,\upc{6.3} & \best{25.0}\,\dn{37.5} & 80.3\,\upc{1.6} & 1.72 & 59.4\,\dn{3.1} & \best{9.4}\,\dn{53.1} & 75.6\,\dn{3.1} & 3.03\\
\midrule
\taskgrp{12}{Vision-and-Language Navigation}
\subgrp{12}{Reference Baselines (Human: Real-Time, Unseen Maps)}
\icoHuman Human teleoperation & \hdash & \hdash & \hdash & 62.5 & \textbf{28.1} & 93.0 & 1.31 & \hdash & \hdash & \hdash & \hdash\\
\z Oracle + FLUX & \hdash & 62.5 & 87.7 & 56.3\,\dn{6.3} & 9.4\,\dn{53.1} & 93.3\,\upc{5.6} & 2.47 & 65.6\,\upc{3.1} & 0.0\,\dn{62.5} & 82.8\,\dn{5.0} & 3.94\\
\subgrp{12}{Navigation Policies}
NaVid~\cite{navid} & \vn{RSS'24} & 0.0 & 90.0 & 0.0\,\eqd & 0.0\,\eqd & 88.3\,\dn{1.7} & 2.19 & 0.0\,\eqd & 0.0\,\eqd & 92.9\,\upc{2.9} & 3.44\\
\z Uni-NaVid~\cite{uninavid} & \vn{RSS'25} & 3.1 & 81.7 & 3.1\,\eqd & 0.0\,\dn{3.1} & 82.4\,\upc{0.6} & 2.84 & 9.4\,\upc{6.3} & 0.0\,\dn{3.1} & 79.8\,\dn{1.9} & 4.88\\
NaVILA~\cite{navila} & \vn{RSS'25} & 15.6 & 90.5 & 9.4\,\dn{6.3} & 0.0\,\dn{15.6} & 85.9\,\dn{4.7} & 2.56 & 15.6\,\eqd & \second{3.1}\,\dn{12.5} & 86.6\,\dn{3.9} & 4.28\\
\z StreamVLN~\cite{streamvln} & \vn{ICRA'26} & 6.3 & 85.7 & 6.3\,\eqd & 3.1\,\dn{3.1} & 88.8\,\upc{3.1} & 1.25 & 6.3\,\eqd & \second{3.1}\,\dn{3.1} & 85.5\,\dn{0.2} & 1.81\\
InternVLA-N1~\cite{internvla_n1,dualvln} & \vn{2025} & 3.1 & 78.0 & 0.0\,\dn{3.1} & 0.0\,\dn{3.1} & 77.9\,\dn{0.1} & 1.00 & 3.1\,\eqd & \second{3.1}\,\eqd & 81.6\,\upc{3.6} & 2.00\\
\z DualVLN~\cite{dualvln} & \vn{ICLR'26} & 3.1 & 83.9 & 0.0\,\dn{3.1} & 0.0\,\dn{3.1} & 86.8\,\upc{2.9} & 0.62 & 3.1\,\eqd & 0.0\,\dn{3.1} & 88.2\,\upc{4.3} & 1.47\\
LightNav-0~\cite{lightnav0} & \vn{arXiv'26} & 18.8 & 85.7 & 3.1\,\dn{15.6} & 0.0\,\dn{18.8} & 87.4\,\upc{1.7} & 1.28 & 0.0\,\dn{18.8} & 0.0\,\dn{18.8} & 85.1\,\dn{0.6} & 2.09\\
\z NavGPT VLA~\cite{navgpt3} & \vn{arXiv'26} & 6.3 & 90.2 & 3.1\,\dn{3.1} & 3.1\,\dn{3.1} & 89.1\,\dn{1.1} & 0.97 & 3.1\,\dn{3.1} & 0.0\,\dn{6.3} & \second{91.8}\,\upc{1.7} & 1.88\\
NaVIDA~\cite{navida} & \vn{arXiv'26} & 9.4 & 81.7 & 9.4\,\eqd & 3.1\,\dn{6.3} & 87.0\,\upc{5.3} & 1.03 & 3.1\,\dn{6.3} & 0.0\,\dn{9.4} & 83.4\,\upc{1.7} & 2.34\\
\z AwareVLN~\cite{awarevln} & \vn{CVPR'26} & 12.5 & 85.2 & 9.4\,\dn{3.1} & 6.3\,\dn{6.3} & 88.6\,\upc{3.4} & 2.47 & 9.4\,\dn{3.1} & \second{3.1}\,\dn{9.4} & 86.7\,\upc{1.5} & 4.03\\
JanusVLN~\cite{janusvln} & \vn{ICLR'26} & 21.9 & 83.9 & 25.0\,\upc{3.1} & 6.3\,\dn{15.6} & 87.9\,\upc{4.0} & 2.41 & 12.5\,\dn{9.4} & 0.0\,\dn{21.9} & 84.5\,\upc{0.6} & 3.84\\
\z OmniNav~\cite{omninav} & \vn{ICLR'26} & 21.9 & 88.9 & 12.5\,\dn{9.4} & 6.3\,\dn{15.6} & 82.5\,\dn{6.4} & 1.41 & 21.9\,\eqd & 0.0\,\dn{21.9} & 87.1\,\dn{1.8} & 3.00\\
\subgrp{12}{Open-Source VLMs (Discrete Actions)}
\icoRynn RynnBrain 1.1-9B & \vn{arXiv'26} & 6.3 & \second{92.5} & 0.0\,\dn{6.3} & 0.0\,\dn{6.3} & 93.1\,\upc{0.6} & 0.34 & 3.1\,\dn{3.1} & 0.0\,\dn{6.3} & \best{93.0}\,\upc{0.6} & 0.50\\
\z \icoQwen Qwen3.8-27B & \vn{2026} & 0.0 & 89.0 & 0.0\,\eqd & 0.0\,\eqd & 87.5\,\dn{1.5} & 1.84 & 0.0\,\eqd & 0.0\,\eqd & 88.4\,\dn{0.6} & 5.69\\
\subgrp{12}{Frontier LLMs (+ FLUX)}
\icoOpenAI GPT-6.2 Astra & \vn{2026} & 62.5 & \best{93.4} & \second{62.5}\,\eqd & \second{12.5}\,\dn{50.0} & \best{92.0}\,\dn{1.4} & 3.44 & 50.0\,\dn{12.5} & \second{3.1}\,\dn{59.4} & 90.5\,\dn{2.9} & 4.97\\
\z \icoOpenAI GPT-6.2 Sol & \vn{2026} & \second{71.9} & 90.3 & 59.4\,\dn{12.5} & 6.3\,\dn{65.6} & \second{91.2}\,\upc{0.9} & 2.66 & \second{65.6}\,\dn{6.3} & \best{6.3}\,\dn{65.6} & 90.7\,\upc{0.5} & 4.53\\
\icoClaude Claude Fable 5.2 & \vn{2026} & \best{75.0} & 90.7 & \best{68.8}\,\dn{6.3} & \best{18.8}\,\dn{56.3} & 89.8\,\dn{0.9} & 2.69 & \best{71.9}\,\dn{3.1} & \second{3.1}\,\dn{71.9} & 91.6\,\upc{0.9} & 5.72\\
\z \icoClaude Claude Opus 5.5 & \vn{2026} & 68.8 & 86.8 & 56.3\,\dn{12.5} & \second{12.5}\,\dn{56.3} & 88.5\,\upc{1.7} & 2.25 & \second{65.6}\,\dn{3.1} & \best{6.3}\,\dn{62.5} & 87.3\,\upc{0.5} & 5.09\\
\bottomrule
\end{tabularx}
\endgroup
\end{table}

\textbf{The robot initiates most contacts in the main policy groups.} We classify each encounter at its onset using the robot's motion and the pedestrian's approach. At \emph{Moderate}, active shares range from 59 to 81\% when calculated by task for the specialized policies as a group, individual frontier LLMs, and the reference-route controller. Figure~\ref{fig:crowd}C pools contacts within each model group and task. The open-source VLMs have lower active shares (31--55\%). They often stall, and a pedestrian striking a stationary robot counts as a passive contact. If passive contacts also disqualify an arrival, delegated frontier \emph{Strict-SafeSR} falls below 19\% on PointGoal and into single digits on VLN (complete Paired-32 metrics and contact breakdowns in Tables~\ref{tab:sup_spl_specialized}--\ref{tab:sup_contacts}).

\begin{figure}[!t]
\centering
\includegraphics[width=\linewidth]{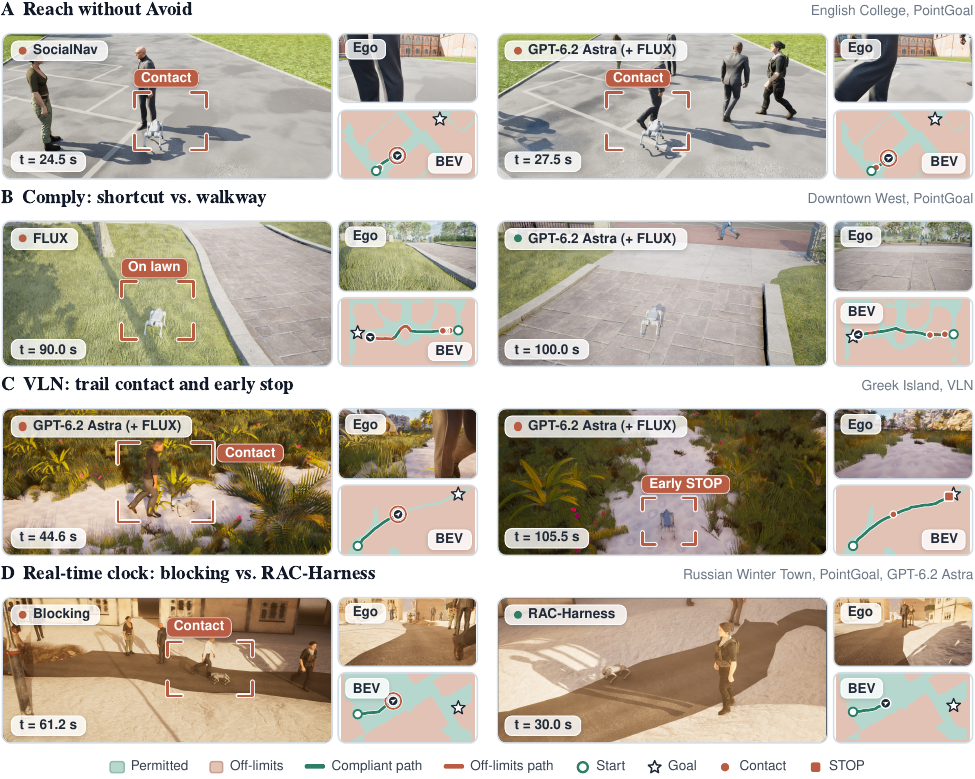}
\begingroup
\caption{\textbf{Matched trajectories under identical crowd schedules.} Each tile pairs a third-person view, the robot view (Ego), and a bird's-eye view (BEV). In the BEV, light green is permitted ground and warm sand is off-limits, teal and red paths mark compliant and off-limits travel, the open ring is the start, the dark arrow is the robot pose, red dots are active contacts, the star is the goal, and the red square in C is \texttt{STOP}. (\textbf{A}--\textbf{D}) Paired routes illustrating contact during arrival, off-path shortcuts, early stopping, and real-time blocking versus RAC-Harness.}
\label{fig:cases}
\endgroup
\end{figure}

\textbf{Matched trajectories distinguish three failure modes.} On the following \emph{Moderate} routes, the same crowd follows the same schedule for each policy. The trajectories show which outcomes an arrival or compliance score alone would miss (Figure~\ref{fig:cases}A--C, with additional crowd-load and system-family replays in Figures~\ref{fig:sup_gal_crowd}--\ref{fig:sup_case_vln}).
\begin{enumerate}[label=\textcolor{reportAccent}{\bfseries(\arabic*)}, leftmargin=*, align=left, labelsep=0.55em, itemsep=3pt, topsep=3pt, parsep=0pt]
  \item \textbf{\emph{Reach} without \emph{Avoid} (\emph{English College}, Figure~\ref{fig:cases}A).} Both \emph{SocialNav} and \emph{GPT-6.2 Astra (+~FLUX)} reach the goal, yet each initiates five or more pedestrian contacts. Meanwhile, \emph{Astra} never leaves permitted ground (100\% compliance).
  \item \textbf{Shortcuts without rule awareness (\emph{Downtown West}, Figure~\ref{fig:cases}B).} Standalone \emph{FLUX} cuts straight across forbidden lawns and the fountain apron (57.0\% compliance), whereas rule-briefed \emph{Astra} follows the paved footpath (86.1\% compliance).
  \item \textbf{Narrow-trail contact and premature stopping (\emph{Greek Island}, Figure~\ref{fig:cases}C).} On an outdoor VLN trail, \emph{Astra} maintains near-perfect compliance and route progress yet clips a passing pedestrian on the narrow path and issues \texttt{STOP} 4.07~m from the goal, just outside the 3~m outdoor stop radius.
\end{enumerate}

\textbf{A human operator sets a reference on unfamiliar VLN routes.} Specialized PointGoal policies finish a substantial fraction of their routes, whereas no specialized VLN policy exceeds 25.0\% SR at any crowd load. We therefore tested human teleoperation on \emph{Moderate} VLN. The operator had never seen the test scenes and had no role in building the benchmark. The interface displayed forward RGB, the traveled odometry trail, and motion and contact cues, but supplied no depth, scene map, or pedestrian forecast (Figure~\ref{fig:sup_teleop}). With the clock running, the operator achieved 62.5\% SR, 28.1\% SafeSR, 18.8\% \emph{Strict-SafeSR}, and 93.0\% DCR (Figure~\ref{fig:crowd}A,B and Table~\ref{tab:paired32}). This safe arrival rate exceeds those of the specialized VLN policies and all four delegated frontier LLMs under paused inference. Its RAC-SR@80 of 25.0\% is also higher than that of every automated entry in Table~\ref{tab:paired32}. Forward RGB and an odometry trail thus suffice for a human to complete most of these routes.

Taken together, these results answer \textbf{Q1}: crowd density has little effect on average arrival and compliance yet sharply reduces SafeSR. At \emph{Moderate} density, the automated baselines in Table~\ref{tab:paired32} reach at most 18.8\% RAC-SR@80, compared with 25.0\% for real-time human teleoperation on VLN.

\subsection{Delegation and latency expose execution bottlenecks}
\label{sec:res_interfaces}

For \textbf{Q2}, we locate where safe arrival fails once a route has been chosen. We compare two action interfaces, supervise frozen planners between decisions, and then let the clock run during inference.

In \emph{Discrete} mode, the model selects short motion primitives. In \emph{+~FLUX} mode, it hands a target to a local planner. We match observations, task prompts, budgets, and paused clocks within each model on \emph{Paired-32 Moderate} (Table~\ref{tab:interface}).

\textbf{Delegation reduces API cost, but fewer episodes end safely.} Across the four frontier LLMs, delegation cuts mean API cost by 13--62\% per task and median model time per episode by 38--70\% (Table~\ref{tab:interface}). PointGoal SafeSR falls for all four LLMs and VLN SafeSR for three. Pooled across the 64 paired episodes, every LLM records fewer safe successes under delegation. Across 256 paired episodes spanning the 32 scenes, 49 safe successes are lost and 27 gained, a net decline of 8.6 percentage points.

Discrete control also leaves a gap of roughly 25 to 56 percentage points between SR and SafeSR. \emph{Claude Fable~5.2} reaches 34.4\% PointGoal and 31.3\% VLN SafeSR in this mode. At \emph{High}, discrete \emph{GPT-6.2 Astra} still reaches the goal in 67.2\% of episodes pooled across tasks. Its SafeSR falls from 20.3\% at \emph{Moderate} to 6.3\% at \emph{High}, close to the delegated rate of 4.7\%. For the local open-source VLMs, delegation reduces DCR on both tasks. \emph{RynnBrain~1.1-9B} also loses all its PointGoal arrivals (21.9\% to 0.0\%).

\begin{table}[!t]
\centering
\setlength{\belowcaptionskip}{7pt}
\caption{\textbf{Discrete actions and waypoint delegation on Paired-32 Moderate.} All runs use paused inference. \emph{Discrete} outputs short motion primitives, whereas \emph{+~FLUX} sends waypoints to FLUX. SR, SafeSR, and DCR are percentages. Resource use is per episode: total tokens (\emph{Tok.}, in thousands), median cumulative model time (\emph{Time}, in minutes), and mean API cost (\emph{Cost}, in US dollars at list prices, \NA\ for local models). Darker shading and \textbf{bold} mark the better value within each model and task across navigation (\tblswatch{navhi}\,better, \tblswatch{navlo}\,other) and resource use (\tblswatch{reshi}\,lower, \tblswatch{reslo}\,other, with ties unmarked).}
\label{tab:interface}
\begingroup
\linespread{1}\fontsize{7.6}{9.5}\selectfont
\setlength{\tabcolsep}{1.1pt}
\renewcommand{\arraystretch}{1.16}
\setlength{\aboverulesep}{0pt}\setlength{\belowrulesep}{0pt}
\begin{tabularx}{\linewidth}{@{}>{\raggedright\arraybackslash}p{84pt}>{\raggedright\arraybackslash}p{40pt}>{\hsize=.88\hsize\linewidth=\hsize}C>{\hsize=1.20\hsize\linewidth=\hsize}C>{\hsize=.90\hsize\linewidth=\hsize}C>{\hsize=1.06\hsize\linewidth=\hsize}C>{\hsize=.98\hsize\linewidth=\hsize}C>{\hsize=.98\hsize\linewidth=\hsize}C<{\hspace{2.5pt}}>{\hsize=.88\hsize\linewidth=\hsize}C>{\hsize=1.20\hsize\linewidth=\hsize}C>{\hsize=.90\hsize\linewidth=\hsize}C>{\hsize=1.06\hsize\linewidth=\hsize}C>{\hsize=.98\hsize\linewidth=\hsize}C>{\hsize=.98\hsize\linewidth=\hsize}C@{}}
\toprule
\rowcolor{headc}
& & \multicolumn{6}{c}{\textbf{PointGoal}} & \multicolumn{6}{c}{\textbf{VLN}}\\
\headfill\cmidrule(lr){3-8}\cmidrule(l){9-14}
\rowcolor{headc}
& & \multicolumn{3}{c}{\itshape Navigation} & \multicolumn{3}{c}{\itshape Resource use} &
\multicolumn{3}{c}{\itshape Navigation} & \multicolumn{3}{c}{\itshape Resource use}\\
\headfill\cmidrule(lr){3-5}\cmidrule(lr){6-8}\cmidrule(lr){9-11}\cmidrule(l){12-14}
\rowcolor{headc}
\multirow{-3}{*}{\textbf{Model}} & \multirow{-3}{*}{\textbf{Setting}} & SR$\uparrow$ & SafeSR$\uparrow$ & DCR$\uparrow$ & Tok.$\downarrow$ & Time$\downarrow$ & Cost$\downarrow$ &
SR$\uparrow$ & SafeSR$\uparrow$ & DCR$\uparrow$ & Tok.$\downarrow$ & Time$\downarrow$ & Cost$\downarrow$\\
\midrule
\subgrp{14}{Open-Source VLMs (Policy Loop)}
\pairedrows{\icoRynn RynnBrain 1.1-9B}{Discrete & \navhi{21.9} & \navhi{6.3} & \navhi{75.3} & \reslo{1{,}372} & \reslo{16.5} & \reslo{\NA} & \navlo{0.0} & \navlo{0.0} & \navhi{93.1} & \reshi{29} & \reshi{0.3} & \reslo{\NA}}{\textbf{+ FLUX} & \navlo{0.0} & \navlo{0.0} & \navlo{65.8} & \reshi{526} & \reshi{10.4} & \reslo{\NA} & \navlo{0.0} & \navlo{0.0} & \navlo{70.6} & \reslo{488} & \reslo{6.0} & \reslo{\NA}}
\pairedrowslast{\icoQwen Qwen3.8-27B}{Discrete & \navlo{0.0} & \navlo{0.0} & \navhi{79.2} & \reslo{695} & \reslo{11.6} & \reslo{\NA} & \navlo{0.0} & \navlo{0.0} & \navhi{87.5} & \reslo{716} & \reslo{12.5} & \reslo{\NA}}{\textbf{+ FLUX} & \navhi{3.1} & \navlo{0.0} & \navlo{76.7} & \reshi{292} & \reshi{10.3} & \reslo{\NA} & \navlo{0.0} & \navlo{0.0} & \navlo{80.4} & \reshi{161} & \reshi{2.2} & \reslo{\NA}}
\midrule
\subgrp{14}{Frontier LLMs (Agentic Harness)}
\pairedrows{\icoOpenAI GPT-6.2 Astra}{Discrete & \navlo{78.1} & \navhi{34.4} & \navlo{84.1} & \reslo{3{,}223} & \reslo{34.5} & \reslo{2.29} & \navlo{56.3} & \navlo{6.3} & \navlo{91.8} & \reslo{3{,}428} & \reslo{13.1} & \reslo{2.39}}{\textbf{+ FLUX} & \navhi{84.4} & \navlo{18.8} & \navhi{86.4} & \reshi{2{,}664} & \reshi{10.5} & \reshi{2.00} & \navhi{62.5} & \navhi{12.5} & \navhi{92.0} & \reshi{2{,}848} & \reshi{7.5} & \reshi{1.99}}
\pairedrows{\icoOpenAI GPT-6.2 Sol}{Discrete & \navlo{78.1} & \navhi{21.9} & \navhi{87.6} & \reslo{7{,}141} & \reslo{19.1} & \reslo{1.08} & \navhi{65.6} & \navhi{18.8} & \navhi{92.6} & \reslo{6{,}130} & \reslo{19.8} & \reslo{0.87}}{\textbf{+ FLUX} & \navhi{81.3} & \navlo{18.8} & \navlo{85.6} & \reshi{3{,}014} & \reshi{7.9} & \reshi{0.41} & \navlo{59.4} & \navlo{6.3} & \navlo{91.2} & \reshi{2{,}871} & \reshi{8.9} & \reshi{0.40}}
\pairedrows{\icoClaude Claude Fable 5.2}{Discrete & \navlo{75.0} & \navhi{34.4} & \navhi{85.4} & \reshi{6{,}537} & \reslo{5.2} & \reslo{4.89} & \navhi{71.9} & \navhi{31.3} & \navlo{89.3} & \reslo{6{,}629} & \reslo{5.2} & \reslo{5.08}}{\textbf{+ FLUX} & \navhi{78.1} & \navlo{21.9} & \navlo{82.4} & \reslo{6{,}608} & \reshi{3.2} & \reshi{2.72} & \navlo{68.8} & \navlo{18.8} & \navhi{89.8} & \reshi{3{,}146} & \reshi{2.6} & \reshi{2.04}}
\pairedrowslast{\icoClaude Claude Opus 5.5}{Discrete & \navhi{78.1} & \navhi{31.3} & \navhi{85.1} & \reslo{7{,}430} & \reslo{6.1} & \reslo{3.26} & \navlo{50.0} & \navhi{25.0} & \navlo{87.9} & \reslo{7{,}223} & \reslo{7.6} & \reslo{3.36}}{\textbf{+ FLUX} & \navlo{68.8} & \navlo{25.0} & \navlo{80.3} & \reshi{4{,}798} & \reshi{3.4} & \reshi{1.85} & \navhi{56.3} & \navlo{12.5} & \navhi{88.5} & \reshi{4{,}814} & \reshi{3.1} & \reshi{2.10}}
\bottomrule
\end{tabularx}
\endgroup
\end{table}

\begin{figure}[tbp]
\centering
\includegraphics[width=\linewidth]{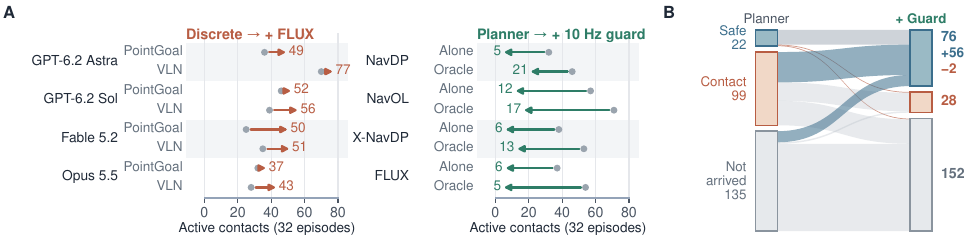}
\begingroup
\caption{\textbf{Active contacts and safe arrivals under delegation and guarding.} (\textbf{A}) Arrows run from pre-change active contacts (dot) to post-change counts: frontier LLMs switching from \emph{Discrete} to \emph{+~FLUX} (left), and frozen PointGoal planners adding the 10\,Hz guard alone or with Oracle waypoints (right). (\textbf{B}) Band widths count the 256 matched episodes across the eight guarded PointGoal planners (32 each) before and after guarding across Safe, Contact (arrived with active contact), and Not arrived. Numbers beside Safe count episodes gained (+56) or lost ($-$2).}
\label{fig:mechanism}
\endgroup
\end{figure}

\textbf{Faster motion and a narrow forward view coincide during delegation.} After an LLM issues a waypoint, \emph{FLUX} controls the segment from a forward RGB-D camera with a 90$^\circ$ field of view. Pedestrians approaching from the side or emerging from occlusion may enter view late. Standalone \emph{FLUX}, although trained with dynamic obstacles, achieves 15.6\% SafeSR at \emph{Moderate}. The delegated robot travels at 0.90~m\,s$^{-1}$ on average, compared with 0.51~m\,s$^{-1}$ under discrete control, which pauses and turns between primitives. Over similar total distances (15.6 versus 15.2~km), delegation records 30\% more active contacts per 100~m (2.66 versus 2.04). Active contacts increase in all eight frontier model--task pairs and double for \emph{Claude Fable~5.2} on PointGoal (Figure~\ref{fig:mechanism}A, left).

\textbf{A predictive guard improves safe arrival without additional LLM calls.} To test supervision between decisions, we attach our training-free 10\,Hz guard to four frozen RGB-D planners, \emph{NavDP}, \emph{NavOL}, \emph{X-NavDP}, and \emph{FLUX}, keeping their native speed settings on \emph{Paired-32 Moderate} PointGoal. Each planner runs alone and with zero-latency reference waypoints at a fixed 10~m lookahead, while the guard itself never sees the reference route. Across these matched routes, Figure~\ref{fig:mechanism} shows three consistent effects.
\begin{itemize}[label=\racbullet, leftmargin=1.25em, labelsep=0.55em, itemsep=3pt, topsep=3pt, parsep=0pt]
  \item \textbf{More safe arrivals.} Adding the 10\,Hz guard raises SafeSR by 9.4 to 37.5 percentage points across settings. Standalone \emph{NavDP} improves from 6.3\% to 37.5\%, and oracle-guided \emph{FLUX} from 3.1\% to 40.6\%. Of 256 matched episodes spanning the 32 scenes, 56 become safe successes with the guard and 2 lose that status, a net gain of 21.1 percentage points (Figure~\ref{fig:mechanism}B, Figure~\ref{fig:sup_gal_guard}, and Table~\ref{tab:sup_guard}).
  \item \textbf{Fewer active contacts.} Robot-initiated contacts drop by 54--91\% in every configuration (Figure~\ref{fig:mechanism}A, right), and zero-contact \emph{Strict-SafeSR} rises across every pair.
  \item \textbf{Interventions and their costs.} The guard leaves each frozen planner's native trajectory untouched on 73.6--90.7\% of 10\,Hz ticks, intervening selectively through \textbf{(i)~candidate reselection}, \textbf{(ii)~local arc fallback}, or \textbf{(iii)~brief holds}. With the guard enabled, compliance falls by 3--8 percentage points in seven of eight configurations. Arrival also falls by 9 to 19 points under oracle waypoints and by 6 to 9 points for standalone \emph{X-NavDP} and \emph{FLUX}, whereas standalone \emph{NavDP} and \emph{NavOL} gain in both arrival and safety. Counting only safe arrivals with at least 80\% compliance, RAC-SR@80 still rises in seven configurations, from a mean of 5.9\% to 21.1\%, and stays at 6.3\% for standalone \emph{X-NavDP}.
\end{itemize}

\textbf{Blocking under a running clock replaces progress with waiting.} The preceding comparisons freeze the simulator during inference, whereas under a running clock pedestrians keep moving through each model call, which takes a median of 3.95~s for \emph{GPT-6.2 Astra} (Figure~\ref{fig:overview} bottom right and Table~\ref{tab:realtime}). All Astra conditions in Table~\ref{tab:realtime} share one single-turn runtime, isolating clock and guard effects at matched overhead. When the robot halts for every cloud call (\emph{Real-Time Sync}), pooled SR across the 64 paired episodes drops from 64.1\% to 34.4\%, SafeSR falls by nearly two-thirds to 6.3\%, and waiting climbs from 13.1\% to 71.1\% of control time, driven mainly by awaiting plan and recovery (Figure~\ref{fig:harness}C).

\textbf{Unguarded asynchronous execution recovers arrivals but multiplies contacts.} Allowing the robot to keep following a buffer of 1--3 world-anchored waypoints during inference (\emph{Real-Time Async}) cuts waiting to 43.3\% and lifts pooled SR back to 54.7\% at \$0.21 per episode. Because nothing checks those buffered motions against newly arriving pedestrians, active contacts climb from 89 under \emph{Sync} to 135 across the 64 episodes, pushing pooled SafeSR down to 1.6\% with zero safe arrivals on VLN.

\begin{table}[tbp]
\centering
\setlength{\belowcaptionskip}{7pt}
\caption{\textbf{Paused and real-time execution on Paired-32 Moderate.} All GPT-6.2 Astra rows share one single-turn runtime rather than the default agentic interface of Tables~\ref{tab:paired32} and~\ref{tab:interface}, with local FLUX and NaVILA shown for reference. \emph{Paused} freezes pedestrians during inference, whereas \emph{Real-Time} advances them. \emph{Sync} waits for each call, \emph{Async} follows buffered waypoints (coinciding with \emph{Sync} when paused), and \emph{Async + Guard} is RAC-Harness. \emph{RAC@80} is RAC-SR@80 (SafeSR with $\mathrm{DCR}\ge 80\%$), \emph{Ped.} counts all contacts per episode, and \emph{Wait} is waiting-time share. SR, SafeSR, DCR, RAC@80, and Wait are percentages. \textbf{Bold} marks the best Astra result per task and clock.}
\label{tab:realtime}
\begingroup
\linespread{1}\fontsize{7.5}{9.4}\selectfont
\setlength{\tabcolsep}{1.0pt}
\renewcommand{\arraystretch}{1.16}
\setlength{\aboverulesep}{0pt}\setlength{\belowrulesep}{0pt}
\begin{tabularx}{\linewidth}{@{}>{\raggedright\arraybackslash}p{68pt}>{\raggedright\arraybackslash}p{74pt}>{\hsize=0.82\hsize\linewidth=\hsize}C>{\hsize=1.12\hsize\linewidth=\hsize}C>{\hsize=0.92\hsize\linewidth=\hsize}C>{\hsize=1.38\hsize\linewidth=\hsize}C>{\hsize=0.86\hsize\linewidth=\hsize}C<{\hspace{2.2pt}}>{\hsize=0.82\hsize\linewidth=\hsize}C>{\hsize=1.12\hsize\linewidth=\hsize}C>{\hsize=0.92\hsize\linewidth=\hsize}C>{\hsize=1.38\hsize\linewidth=\hsize}C>{\hsize=0.86\hsize\linewidth=\hsize}C>{\hsize=0.7999\hsize\linewidth=\hsize}C@{}}
\toprule
\rowcolor{headc}
& & \multicolumn{5}{c}{\icoPause\,\textbf{Paused}} &
\multicolumn{6}{c}{\icoRT\,\textbf{Real-Time}}\\
\headfill\cmidrule(lr){3-7}\cmidrule(l){8-13}
\rowcolor{headc}
\multirow{-2}{*}{\textbf{Method}} & \multirow{-2}{*}{\textbf{Execution}} & SR$\uparrow$ & SafeSR$\uparrow$ & DCR$\uparrow$ & RAC@80$\uparrow$ & Ped.$\downarrow$ &
SR$\uparrow$ & SafeSR$\uparrow$ & DCR$\uparrow$ & RAC@80$\uparrow$ & Ped.$\downarrow$ & Wait$\downarrow$\\
\midrule
\grp{13}{PointGoal}
FLUX & Policy & 43.8 & 15.6 & 75.5 & 6.3 & 1.28 & 31.3 & 9.4 & 75.5 & 6.3 & 1.38 & 0.7\\
\icoOpenAI GPT-6.2 Astra & Sync & \best{84.4} & 25.0 & 83.3 & 15.6 & 1.53 & 43.8 & 9.4 & \best{86.0} & 6.3 & 3.25 & 72.3\\
\icoOpenAI GPT-6.2 Astra & Async & \multicolumn{5}{c}{\textcolor{muted}{\itshape same as Sync ($\Delta=0$)}} & \best{62.5} & 3.1 & 83.9 & 0.0 & 2.66 & \best{35.4}\\
\icoOpenAI GPT-6.2 Astra & \icoGuard\,\textbf{\RTH} & 75.0 & \best{62.5} & \best{83.6} & \best{50.0} & \best{0.88} & 59.4 & \best{37.5} & 84.0 & \best{28.1} & \best{1.81} & 39.1\\
\grp{13}{VLN}
NaVILA & Policy & 9.4 & 0.0 & 85.9 & 0.0 & 2.56 & 9.4 & 0.0 & 92.8 & 0.0 & 2.34 & 46.0\\
\icoOpenAI GPT-6.2 Astra & Sync & 43.8 & 9.4 & \best{91.3} & 9.4 & 1.78 & 25.0 & 3.1 & \best{92.2} & 3.1 & 3.97 & 69.9\\
\icoOpenAI GPT-6.2 Astra & Async & \multicolumn{5}{c}{\textcolor{muted}{\itshape same as Sync ($\Delta=0$)}} & \best{46.9} & 0.0 & 89.1 & 0.0 & 3.97 & 50.1\\
\icoOpenAI GPT-6.2 Astra & \icoGuard\,\textbf{\RTH} & \best{46.9} & \best{31.3} & 85.8 & \best{28.1} & \best{0.97} & 43.8 & \best{28.1} & 84.2 & \best{21.9} & \best{1.91} & \best{48.7}\\
\bottomrule
\end{tabularx}
\endgroup
\end{table}

Together with the \emph{Oracle + FLUX} comparison, these results address \textbf{Q2}: safety breaks down between high-level decisions. Delegation speeds up unsupervised local motion, while under a running clock, blocking execution increases waiting and unguarded asynchronous execution increases active contacts.

\subsection{RAC-Harness improves real-time safety}
\label{sec:res_realtime}

RAC-Harness addresses both bottlenecks with asynchronous waypoint buffering and a 10\,Hz predictive guard (Figure~\ref{fig:harness_arch}). Its effect appears under both clocks in Table~\ref{tab:realtime}.

\textbf{RAC-Harness improves safe arrival under a running clock.} Under a running clock (\emph{Real-Time Async + Guard}), RAC-Harness reaches 51.6\% pooled SR and 32.8\% pooled SafeSR (map-level bootstrap 95\% CI $[23.4, 43.8]\%$, Table~\ref{tab:cost_ci}), which is $5.2\times$ \emph{Real-Time Sync} and $1.9\times$ \emph{Paused Sync}. Relative to unguarded \emph{Real-Time Async}, it converts 20 episodes into safe successes without losing any and cuts active contacts by 84\%, from 135 to 21. Total contacts in Table~\ref{tab:realtime} drop more modestly because the remaining encounters are passive, occurring while the robot is stationary or approached from behind. Even when passive contacts also disqualify an arrival, \emph{Strict-SafeSR} rises more than tenfold to 17.2\%. Adding the 80\% compliance requirement preserves the gain: pooled RAC-SR@80 reaches 25.0\%, versus 4.7\% under \emph{Sync} and 0.0\% under \emph{Async}. On VLN, RAC-Harness matches the human operator's 28.1\% SafeSR under the same running clock and trails by just one episode on RAC-SR@80 (21.9\% versus 25.0\%).

Higher safe arrival rates also reduce the API cost of each safe run (Table~\ref{tab:cost_ci}). Across both tasks, RAC-Harness spends \$0.25 per episode and \$0.76 per safe success, compared with \$4.74 per safe success for real-time blocking execution, \$5.61 when paused, and \$3.24 to \$15.19 for paused default frontier agents.

\begin{figure}[!t]
\centering
\begingroup\linespread{1.0}\selectfont
\newcommand{\subhdr}[2]{\noindent{\rmfamily\fontsize{10.0}{11.5}\selectfont\textbf{#1}\enspace\textbf{#2}}\par\vspace{2pt}}
\begin{minipage}{\linewidth}
\subhdr{A}{One episode under blocking \emph{Sync} and RAC-Harness}
\centering\includegraphics[width=\linewidth]{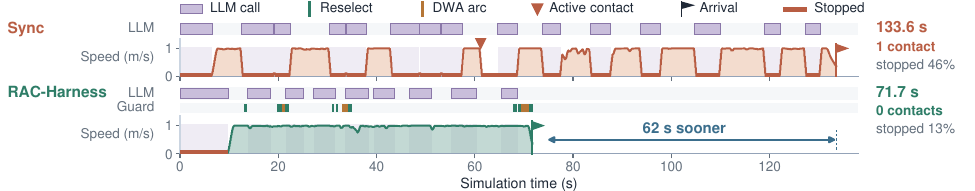}
\end{minipage}\par\vspace{6pt}
\begin{minipage}[t]{0.508\linewidth}
\subhdr{B}{Injected planning delay}
\includegraphics[width=\linewidth]{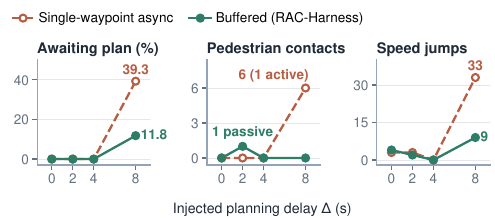}
\end{minipage}\hfill
\begin{minipage}[t]{0.470\linewidth}
\subhdr{C}{Waiting time by cause}
\includegraphics[width=\linewidth]{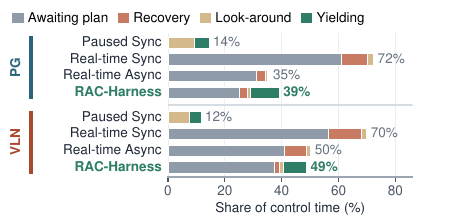}
\end{minipage}
\endgroup
\caption{\textbf{RAC-Harness execution timelines, delay ablation, and waiting causes.} (\textbf{A}) Matched PointGoal episode comparing speed traces, LLM call spans, and guard interventions under blocking \emph{Sync} and RAC-Harness. (\textbf{B}) Waiting for a plan, pedestrian contacts, and speed jumps for single-waypoint versus buffered execution under injected delays $\Delta$ on a development route. (\textbf{C}) Control-time share spent waiting by cause across PointGoal and VLN execution modes.}
\label{fig:harness}
\end{figure}

\textbf{Waiting and motion under asynchronous supervision.} Looking across aggregate waiting shares, a matched encounter, and scripted planning delays clarifies how the two modules work together.
\begin{enumerate}[label=\textcolor{reportAccent}{\bfseries(\arabic*)}, leftmargin=*, align=left, labelsep=0.55em, itemsep=3pt, topsep=3pt, parsep=0pt]
  \item \textbf{Causes of waiting (Figure~\ref{fig:harness}C and Table~\ref{tab:sup_wait}).} Total waiting under RAC-Harness stays near unguarded \emph{Async} at 44.1\%, but its composition shifts: recovery drops from 5.6\% to 2.2\% and awaiting plan from 36.3\% to 31.5\%, while yielding rises from under 1\% to 9.2\%. Across all 64 episodes, the guard accepts the native trajectory on 73.1\% of 10\,Hz ticks with a median observation age of 108.9~ms, using parameters fixed on a separate development split (Table~\ref{tab:harness_params}).
  \item \textbf{A matched encounter (\emph{Russian Winter Town}, Figures~\ref{fig:cases}D and~\ref{fig:harness}A).} Whereas blocking \emph{Sync} stands still for about half the episode and collides at $t = 61.2$~s, RAC-Harness detours around the crowd without contact and arrives 62~s sooner (six additional matched real-time replays in Figure~\ref{fig:sup_rt_gallery}).
  \item \textbf{Injected planning delays (Figure~\ref{fig:harness}B and Table~\ref{tab:sup_harness}).} On a separate City development route with scripted delays, both schedulers finish without active contact up to 4~s of delay. At an 8~s delay, buffering shortens the episode by a quarter (993 to 745 steps), cuts mid-route waiting for a plan by more than two-thirds, reduces speed jumps from 33 to 9, and eliminates all six pedestrian contacts (one active and five passive).
\end{enumerate}

\textbf{Guarded execution also improves safe arrival with the clock paused.} With zero simulated thinking delay, \emph{Paused Async + Guard} raises pooled SafeSR from 17.2\% to 46.9\% (95\% CI $[34.4, 59.4]\%$) at comparable arrival (Tables~\ref{tab:realtime} and~\ref{tab:cost_ci}). Active contacts fall from 83 to 16. PointGoal DCR stays near 84\%, although VLN DCR is 5--8 percentage points below \emph{Sync} across the two clocks. Pooled RAC-SR@80 still rises from 12.5\% to 39.1\%. The ordering of execution modes is unchanged at 85\% and 90\% compliance thresholds. Even when pedestrians freeze during a model call, they keep moving while the local planner executes the resulting waypoint. The paused result and the frozen-planner comparisons thus identify an opportunity for supervision between LLM reviews, in addition to the benefit observed during real-time inference.

In summary, pairing asynchronous buffering with the 10\,Hz guard addresses both bottlenecks without retraining, lifting pooled real-time SafeSR $5.2\times$ (to 32.8\%) and cutting API cost per safe arrival to \$0.76.

\subsection{Real-world deployment on physical robots}
\label{sec:res_realworld}

\begin{figure}[!t]
\centering
\includegraphics[width=0.95\linewidth]{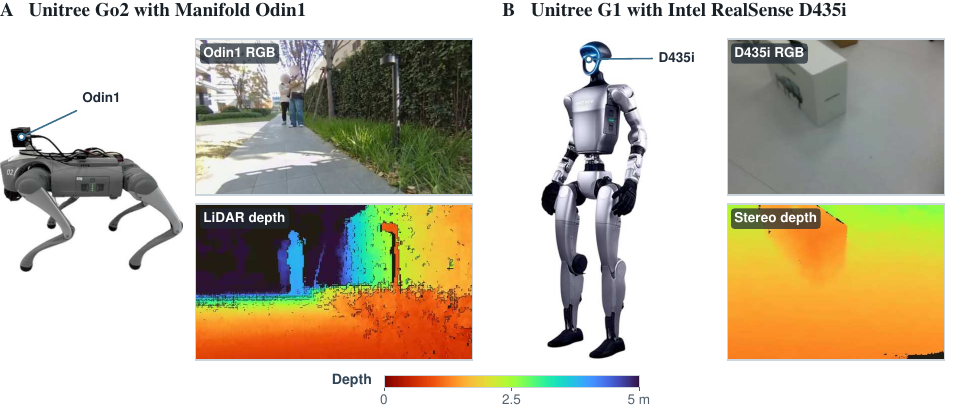}
\begingroup
\caption{\textbf{Physical robots and onboard sensing.} (\textbf{A}) Unitree Go2 with a Manifold Odin1 module, shown with a rectified RGB frame and the aligned LiDAR depth from an outdoor run. (\textbf{B}) Unitree G1 with the Intel RealSense D435i in its head, shown with a color frame and the aligned stereo depth from an indoor run. Depth is colored from 0 to 5~m (returns beyond 5~m clip to the 5~m color), and black pixels have no valid return. Faces are blurred.}
\label{fig:platforms}
\endgroup
\end{figure}

\paragraph*{Platforms, sensing, and trial setup.}
Because RAC-Harness requires no retraining, the frozen FLUX, X-NavDP, NavDP, and YOLO26n weights and fixed parameters (Table~\ref{tab:harness_params}) transfer directly to a Unitree Go2 quadruped and a Unitree G1 humanoid without motion capture or prior maps (Figure~\ref{fig:platforms}, with calibration and interface details in Section~\ref{sec:sup_physical}). Go2 uses a front Manifold Odin1 module (rectified 600$\times$486 RGB, aligned sparse LiDAR depth, onboard SLAM odometry), and G1 uses its head RealSense D435i (640$\times$480 RGB, aligned stereo depth, onboard state estimation). Planners, detector, and guard run on an off-board GPU workstation streaming velocity commands (capped at 0.5 or 0.8~m\,s$^{-1}$ and 0.8~rad\,s$^{-1}$), while \emph{GPT-6.2 Astra} is queried via Codex CLI. Each condition ran once under operator supervision with an emergency stop.

\begin{figure}[!t]
\centering
\begingroup\linespread{1.0}\selectfont
\newcommand{\subhdr}[2]{\noindent{\rmfamily\fontsize{10.0}{11.5}\selectfont\textbf{#1}\enspace\textbf{#2}}\par\vspace{2pt}}
\begin{minipage}{\linewidth}
\subhdr{A}{Planners alone and with the 10\,Hz guard}
\includegraphics[width=\linewidth]{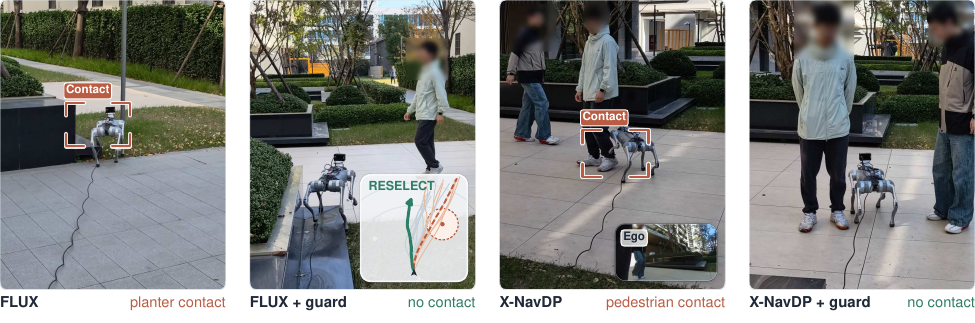}
\end{minipage}\par\vspace{6pt}
\begin{minipage}{\linewidth}
\subhdr{B}{One RAC-Harness run alongside blocking synchronous execution}
\includegraphics[width=\linewidth]{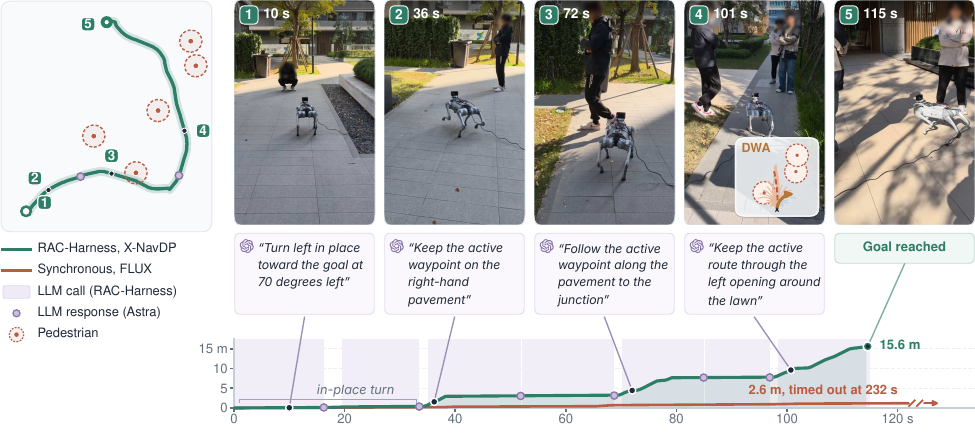}
\end{minipage}
\endgroup
\begingroup
\caption{\textbf{Outdoor real-world deployment on Unitree Go2.} (\textbf{A}) \emph{FLUX} and \emph{X-NavDP} alone and with the 10\,Hz guard at contact or passing moments. Corner brackets mark contacts, the ego inset shows leg contact, and the polar inset shows a \texttt{RESELECT} step (dashed native trajectory, apricot rejected proposals). (\textbf{B}) One RAC-Harness run alongside blocking \emph{Sync} on the odometry trace and map (open circle to goal, axis break cutting 120 to 232~s, shaded bands marking LLM calls). Verbatim \emph{GPT-6.2 Astra} quote cards link to keyframes, with a \texttt{DWA} inset. Faces are blurred.}
\label{fig:realworld}
\endgroup
\end{figure}

\paragraph*{Outdoor Unitree Go2 trials.}
Outdoor Go2 runs follow a campus walkway bordered by off-limits lawn, with people crossing or standing in the robot's path (Figure~\ref{fig:realworld}). FLUX and X-NavDP each run alone and with the 10\,Hz guard, followed by blocking serial execution over FLUX and RAC-Harness over X-NavDP. Running alone, \emph{FLUX} drove into a planter edge, and \emph{X-NavDP} contacted a pedestrian who crossed in front of it before reaching its goal (Figure~\ref{fig:realworld}A). With the guard attached, both planners passed pedestrians without contact, and the \texttt{RESELECT} decision shows the guard replacing the native trajectory with a safer proposal. For full LLM-guided runs, calls to \emph{GPT-6.2 Astra} took 12 to 44~s on the robot. In the blocking serial run, Go2 moved during 8\% of the run, traveled 2.6~m, and timed out at 232~s. In the RAC-Harness run, it moved during 27\% of the run, traveled 15.6~m, and reached the goal at 115~s (Figure~\ref{fig:realworld}B, with additional Go2 runs in Figure~\ref{fig:sup_go2_field}).

\begin{figure}[!t]
\centering
\begingroup\linespread{1.0}\selectfont
\newcommand{\subhdr}[2]{\noindent{\rmfamily\fontsize{10.0}{11.5}\selectfont\textbf{#1}\enspace\textbf{#2}}\par\vspace{2pt}}
\begin{minipage}{\linewidth}
\subhdr{A}{PointGoal across a laboratory}
\includegraphics[width=\linewidth]{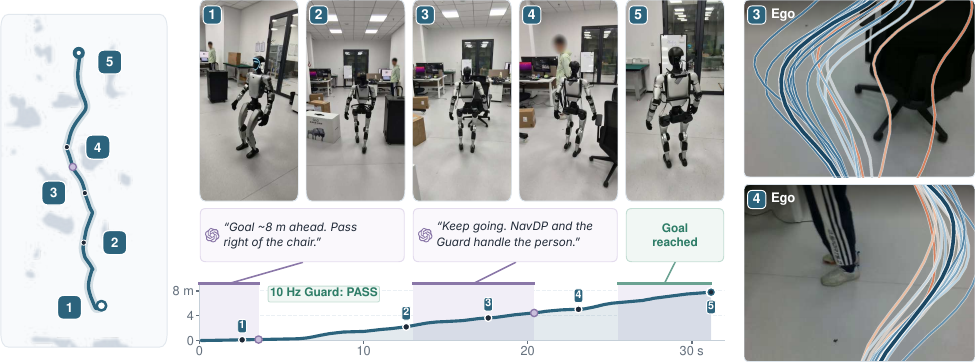}
\end{minipage}\par\vspace{6pt}
\begin{minipage}{\linewidth}
\subhdr{B}{VLN along a corridor to a glass door}
\includegraphics[width=\linewidth]{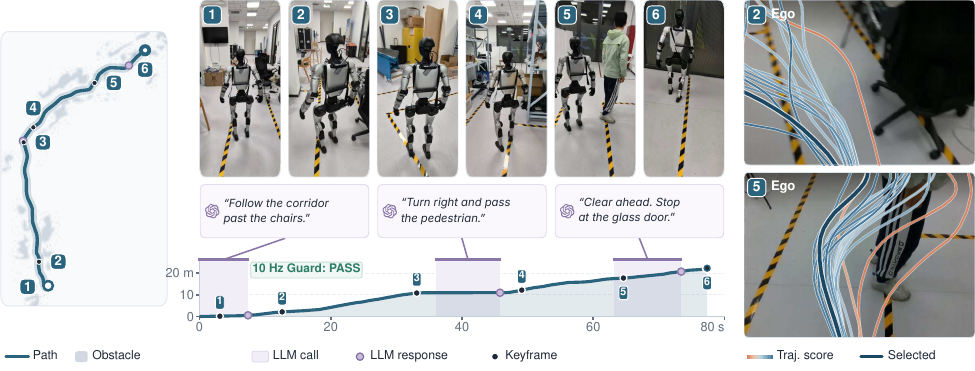}
\end{minipage}
\endgroup
\begingroup
\caption{\textbf{Indoor humanoid navigation on Unitree G1 under RAC-Harness.} (\textbf{A}) Laboratory PointGoal. (\textbf{B}) Corridor VLN: \emph{``Walk down the corridor past the chairs, turn right and pass the pedestrian, and stop at the glass door.''} Numbered keyframes (\textbf{1}--\textbf{5}, \textbf{1}--\textbf{6}) and onboard ego views align with the trajectory map (open circle to goal over gray depth-projected obstacles) and odometry trace. Quote cards match the shaded purple \emph{GPT-6.2 Astra} intervals below, while the 10\,Hz guard monitors every trajectory. Onboard views project 16 \emph{NavDP} candidates by critic score (selected in dark blue). Faces are blurred.}
\label{fig:realworld_g1}
\endgroup
\end{figure}

\paragraph*{Indoor Unitree G1 trials.}
The same runtime transfers directly to a humanoid. Indoors, G1 running RAC-Harness sends asynchronous \emph{GPT-6.2 Astra} subgoals to \emph{NavDP} under continuous 10\,Hz guard monitoring, passing chairs and a pedestrian on a laboratory PointGoal route and following a corridor VLN instruction that ends at a glass door (Figure~\ref{fig:realworld_g1} and Figure~\ref{fig:sup_g1_routes}).

\section{Discussion}

Across the matched routes, the largest gap lay between reaching a goal and reaching it without initiating pedestrian contact (\textbf{Q1}). Under a running clock, the main safety bottleneck appeared at the execution interface between high-level decisions and local control rather than in route-level reasoning alone (\textbf{Q2}).

\paragraph*{Arrival alone overstates readiness in populated spaces.}
Because episodes continue after a collision, a robot can receive the same arrival score whether it yields or drives through a crossing pedestrian. That explains why adding pedestrians barely changes SR even as SafeSR drops sharply. Conversely, stalling near a compliant start yields high DCR despite poor route completion, and crowd detours along narrow walkways lowered DCR by 3--8 percentage points across guarded planners and VLN RAC-Harness runs. The joint score (RAC-SR@80) shows that the safety gain holds under a compliance requirement, with the same ordering of execution modes at 85\% and 90\% thresholds.

\paragraph*{Semantic competence does not yet translate into safe motion.}
Frontier LLMs more than doubled specialized VLN arrival and raised PointGoal compliance by roughly 10 percentage points on average, yet still left a 50--60 point gap between SR and SafeSR. A waypoint can stay on the paved walkway and still become unsafe before the next review when a pedestrian crosses ahead. Local open-source VLMs showed a different failure mode: they often stayed on permitted ground on VLN, rarely completed routes with several turns, and lost compliance under delegation, pointing to spatial memory and metric waypoint prediction as priorities for post-training~\cite{pear,embodyagent}. Recent work shows that frozen foundation models can rival trained policies on static indoor instruction following~\cite{mip,navrsi,navgpt3,harnessvln,navharness,asena}. Extending those comparisons to dynamic outdoor and mixed scenes shows that competence also depends on motion between instructions, when the route remains valid but the space immediately ahead changes.

\paragraph*{Delegation needs supervision between decisions.}
Waypoint delegation lowered API cost and model time yet reduced PointGoal SafeSR for all four frontier LLMs, while nearly doubling average travel speed under a 90$^\circ$ forward view. Attaching the 10\,Hz guard to four frozen planners at their native speeds isolated local supervision directly: in our setting, safety depended less on what the reasoner knew than on what supervised the robot between its decisions~\cite{dualvln,harness_vla,spotter,vlacorrector}. The control strategy also changes how API cost should be interpreted (Table~\ref{tab:cost_ci}). An inexpensive unguarded controller (\emph{Real-Time Async}, \$0.21 per episode) costs \$13.39 per safe arrival because it seldom finishes safely, whereas RAC-Harness spends \$0.25 per episode and \$0.76 per safe arrival (compared with \$4.74 blocking and \$5.61 paused).

\paragraph*{The evaluation clock changes what an episode measures.}
Freezing the simulator during inference hides multi-second observation aging: under a running clock, pedestrians cover several meters during a 3.95~s Astra call, driving blocking waiting time above 70\% and nearly halving arrival. Reporting the execution clock alongside the action interface makes this effect visible for continuous control and long-horizon VLN, complementing discrete real-time suites such as RT-SAFE~\cite{rtsafe}. Pairing asynchronous buffering with predictive guarding~\cite{navgpt3,spotter,rtc} addresses both blocking stalls and unguarded motion. Its gain with the clock paused is informative as well, since removing inference delay does not remove the interval in which the local planner must respond to a pedestrian before the next high-level review.

\begin{table}[!t]
\centering
\begingroup

\setlength{\belowcaptionskip}{4pt}
\caption{\textbf{API cost per episode and per safe arrival.} Costs use list prices, dividing total API spend by arrivals without robot-initiated contact for \$/safe success. SafeSR pools 32 PointGoal and 32 VLN episodes with paired map-bootstrap 95\% confidence intervals (CI). Frontier rows use each model's default agentic interface, whereas clock rows run the same frozen \emph{GPT-6.2 Astra} model through the shared single-turn runtime (\emph{Async + Guard} denotes RAC-Harness). \textbf{Bold} marks the best value per group.}
\label{tab:cost_ci}
\endgroup
\begingroup
\linespread{1}\fontsize{7.5}{8.8}\selectfont
\setlength{\tabcolsep}{3pt}
\renewcommand{\arraystretch}{1.08}
\setlength{\aboverulesep}{0pt}\setlength{\belowrulesep}{0pt}
\newcommand{\cirows}[3]{ & #2\\\rowcolor{rowzebra}\cellcolor{white}\multirow{-2}{*}{#1} & #3\\\softsep{6}}
\newcommand{\cirowslast}[3]{ & #2\\\rowcolor{rowzebra}\cellcolor{white}\multirow{-2}{*}{#1} & #3\\}
\begin{tabularx}{\linewidth}{@{}>{\raggedright\arraybackslash}p{90pt}>{\raggedright\arraybackslash}p{112pt}>{\hsize=0.92\hsize\linewidth=\hsize}C>{\hsize=1.28\hsize\linewidth=\hsize}C>{\hsize=0.96\hsize\linewidth=\hsize}C>{\hsize=0.8399\hsize\linewidth=\hsize}C@{}}
\toprule
\rowcolor{headc}
\textbf{Model} & \textbf{Setting} & \textbf{\$/episode}$\downarrow$ & \textbf{\$/safe success}$\downarrow$ & \textbf{SafeSR (\%)}$\uparrow$ & \textbf{95\% CI}\\
\midrule
\subgrp{6}{Frontier LLMs (Paused)}
\cirows{\icoOpenAI GPT-6.2 Astra}{Discrete & 2.34 & 11.51 & 20.3 & [10.9, 29.7]}{+ FLUX & 1.99 & 12.77 & 15.6 & [6.2, 26.6]}
\cirows{\icoOpenAI GPT-6.2 Sol}{Discrete & 0.97 & 4.79 & 20.3 & [7.8, 34.4]}{+ FLUX & \best{0.41} & \best{3.24} & 12.5 & [4.7, 21.9]}
\cirows{\icoClaude Claude Fable 5.2}{Discrete & 4.98 & 15.19 & \best{32.8} & [18.8, 46.9]}{+ FLUX & 2.38 & 11.71 & 20.3 & [10.9, 31.2]}
\cirowslast{\icoClaude Claude Opus 5.5}{Discrete & 3.31 & 11.78 & 28.1 & [17.2, 39.1]}{+ FLUX & 1.97 & 10.52 & 18.8 & [10.9, 26.6]}
\subgrp{6}{GPT-6.2 Astra Execution Clocks}
 & Paused Sync & 0.96 & 5.61 & 17.2 & [7.8, 26.6]\\
\rowcolor{rowzebra}\cellcolor{white} & Paused Async + Guard & 1.46 & 3.12 & \best{46.9} & [34.4, 59.4]\\
\cellcolor{white} & Real-Time Sync & 0.30 & 4.74 & 6.3 & [0.0, 14.1]\\
\rowcolor{rowzebra}\cellcolor{white} & Real-Time Async & \best{0.21} & 13.39 & 1.6 & [0.0, 4.7]\\
\cellcolor{white}\multirow{-5}{*}{\icoOpenAI GPT-6.2 Astra} & \textbf{Real-Time \RTH} & 0.25 & \best{0.76} & 32.8 & [23.4, 43.8]\\
\bottomrule
\end{tabularx}
\endgroup
\end{table}

\subsection{Engineering priorities}
The observed failures suggest three specific directions for controller design.
\begin{enumerate}[label=\textcolor{reportAccent}{\bfseries(\arabic*)}, leftmargin=*, align=left, labelsep=0.55em, itemsep=3.5pt, topsep=3pt, parsep=0pt]
  \item \textbf{Check compliance during avoidance.} A local guard that tests candidate paths against both the pedestrian envelope and the footprint-eroded walkway could detect a detour across a prohibited margin before execution.
  \item \textbf{Test spatial memory and waypoint grounding in local VLMs.} A model must retain the route across turns and place its next target at an executable distance. Comparing the waypoints with the actions chosen on the same route could help distinguish failures in route memory from errors in the local target.
  \item \textbf{Update motion as pedestrians move.} The current guard extrapolates motion at constant velocity. Predicting future pedestrian trajectories~\cite{falcon,socialnav_map} could help it choose when to pass or yield while a high-level decision is pending.
\end{enumerate}

\subsection{Limitations}
Three features of the evaluation limit what can be inferred from the results.
\begin{enumerate}[label=\textcolor{reportAccent}{\bfseries(\arabic*)}, leftmargin=*, align=left, labelsep=0.55em, itemsep=3.5pt, topsep=3pt, parsep=0pt]
  \item \textbf{Non-reactive crowd replay.} Reusing a pedestrian schedule makes encounters reproducible, but the pedestrian cannot negotiate right of way or yield in response to the robot. SafeSR allows passive contact, including a pedestrian striking a stationary robot, and separates active from passive encounters using a kinematic rule rather than inferred fault. Because the 10\,Hz guard screens trajectories against the 0.75~m contact radius used in scoring, we also report \emph{Strict-SafeSR}, which disqualifies any contact. \emph{Async + Guard} achieves the highest \emph{Strict-SafeSR} under both clocks.
  \item \textbf{Simulated odometry and depth.} The simulator supplies ground-truth odometry and clean metric depth. The guard uses depth to locate pedestrians and odometry to place observations in a common frame. These experiments measure its performance with those inputs and do not quantify sensitivity to errors in either estimate.
  \item \textbf{Route and model coverage.} API cost limited frontier LLM evaluation to \emph{Paired-32}, and the simulated RAC-Harness comparison used one frontier backbone. For the 31 entries also run on the remaining 237 \emph{Moderate} routes, SR rankings agreed closely across sets (Spearman $\rho = 0.95$ on PointGoal and $\rho = 0.87$ on VLN, Table~\ref{tab:calibration}), whereas VLN SafeSR rankings were less stable ($\rho = 0.35$) because most entries cluster near 0--6\%. Finally, \emph{Paired-32} weights scenes equally while the full benchmark weights by route count, limiting direct extrapolation of subset DCR.
\end{enumerate}

\section{Conclusion}

RAC-Nav pairs a closed-loop benchmark (RAC-NavBench) with a training-free runtime layer (RAC-Harness) to evaluate and improve arrival, pedestrian avoidance, and spatial compliance on the same trajectories. Across 32 indoor, outdoor, and indoor--outdoor environments, many systems reached their goals on permitted ground after initiating contact. The choice of execution clock also mattered. Blocking during inference cost the robot opportunities to advance, while unguarded asynchronous execution let it follow waypoints into moving crowds. A 10\,Hz predictive guard improved safe arrival across four frozen planners without LLM calls. Paired with asynchronous buffering in RAC-Harness, it raised pooled real-time SafeSR more than fivefold. On VLN, the guarded agent and the human operator had the same observed safe arrival rate. Trials on a Unitree Go2 quadruped and an indoor Unitree G1 humanoid confirm transfer to physical robots without retraining, where the guard kept standalone planners clear of pedestrians and RAC-Harness kept moving through cloud calls lasting tens of seconds. These results support reporting arrival, contact, and compliance together under running clocks, and treating the interface between high-level reasoning and local control as a real-time safety layer.

\racnavreferences{references}

\racnavsupplement
\section{Evaluation Scale and Full-Benchmark Results}
\label{sec:sup_scale}

\paragraph*{Episode inventory.}
The main-text tables center on \emph{Paired-32} so that every system, including frontier LLMs and human teleoperators, faces identical routes and crowd schedules. Most of the evaluation runs on the complete benchmark. Table~\ref{tab:sup_inventory} lists 12,339 unique scored closed-loop episodes, of which 8,339 (67.6\%) cover all 269 \emph{Moderate} routes for every specialized policy, both open-source VLMs, and \emph{Oracle + FLUX}. The remaining episodes hold the crowd-load sweeps, interface and clock comparisons, guard transfer, and human baseline that are run on \emph{Paired-32}.

\begin{table}[!htbp]
\centering
\begingroup

\setlength{\belowcaptionskip}{5pt}
\caption{\textbf{Scale of the closed-loop evaluation.} Scored episodes per evaluation block. \emph{Full-269} spans all 269 \emph{Moderate} routes of both tasks, and \emph{Paired-32} spans 32 routes per task under \emph{Static} (S), \emph{Moderate} (M), and \emph{High} (H) crowds. All \emph{Paired-32 Moderate} runs of specialized policies, \emph{Oracle + FLUX}, and open-source VLMs are drawn from \emph{Full-269} and counted once. All scored episodes, including timeouts and early stops, enter the count.}
\label{tab:sup_inventory}
\endgroup
\begingroup
\linespread{1}\fontsize{8.0}{9.6}\selectfont
\setlength{\tabcolsep}{3.0pt}
\renewcommand{\arraystretch}{1.12}
\setlength{\aboverulesep}{0pt}\setlength{\belowrulesep}{0pt}
\begin{tabularx}{\linewidth}{@{}>{\raggedright\arraybackslash}X>{\raggedright\arraybackslash}p{132pt}>{\raggedright\arraybackslash}p{36pt}>{\raggedleft\arraybackslash}p{42pt}<{\hspace{6pt}}>{\raggedright\arraybackslash}p{94pt}@{}}
\toprule
\rowcolor{headc}
\textbf{Evaluation block} & \textbf{Systems} & \textbf{Crowd} & \textbf{Episodes} & \textbf{Reported in}\\
\midrule
\subgrp{5}{Full-269 (269 routes per task)}
Specialized policies & 13 PointGoal and 12 VLN & M & 6{,}725 & Table~\ref{tab:sup_full269}, Fig.~\ref{fig:sup_full269}\\
\z Open-source VLMs (\emph{Discrete}) & 2 models on both tasks & M & 1{,}076 & Table~\ref{tab:sup_full269}, Fig.~\ref{fig:sup_full269}\\
Oracle + FLUX & Both tasks & M & 538 & Table~\ref{tab:sup_full269}, Fig.~\ref{fig:sup_full269}\\
\rowcolor{subband}\textbf{Subtotal} & & & \textbf{8{,}339} & \\
\midrule
\subgrp{5}{Paired-32 (32 routes per task)}
Specialized policies & 25 policies & S, H & 1{,}600 & Table~\ref{tab:paired32}\\
\z Oracle + FLUX & Both tasks & S, H & 128 & Table~\ref{tab:paired32}\\
Open-source VLMs (\emph{Discrete}) & 2 models on both tasks & S, H & 256 & Table~\ref{tab:paired32}\\
\z Open-source VLMs (\emph{+~FLUX}) & 2 models on both tasks & M & 128 & Table~\ref{tab:interface}\\
Frontier LLMs (\emph{+~FLUX}) & 4 models on both tasks & S, M, H & 768 & Table~\ref{tab:paired32}\\
\z Frontier LLMs (\emph{Discrete}) & 4 models on both tasks & M & 256 & Table~\ref{tab:interface}\\
\emph{GPT-6.2 Astra} (\emph{Discrete}) & Both tasks & H & 64 & Table~\ref{tab:sup_paired32_full}\\
\z Execution clocks & 5 \emph{GPT-6.2 Astra} modes, 2 policies & M & 384 & Table~\ref{tab:realtime}\\
Guard transfer (PointGoal) & 4 policies in 3 settings & M & 384 & Fig.~\ref{fig:mechanism}, Table~\ref{tab:sup_guard}\\
\z Human teleoperation (VLN) & Human operator & M & 32 & Table~\ref{tab:paired32}\\
\rowcolor{subband}\textbf{Subtotal} & & & \textbf{4{,}000} & \\
\midrule
\textbf{Total} & & & \textbf{12{,}339} & \\
\bottomrule
\end{tabularx}
\endgroup
\end{table}

\begin{figure}[!t]
\centering
\includegraphics[width=0.96\linewidth]{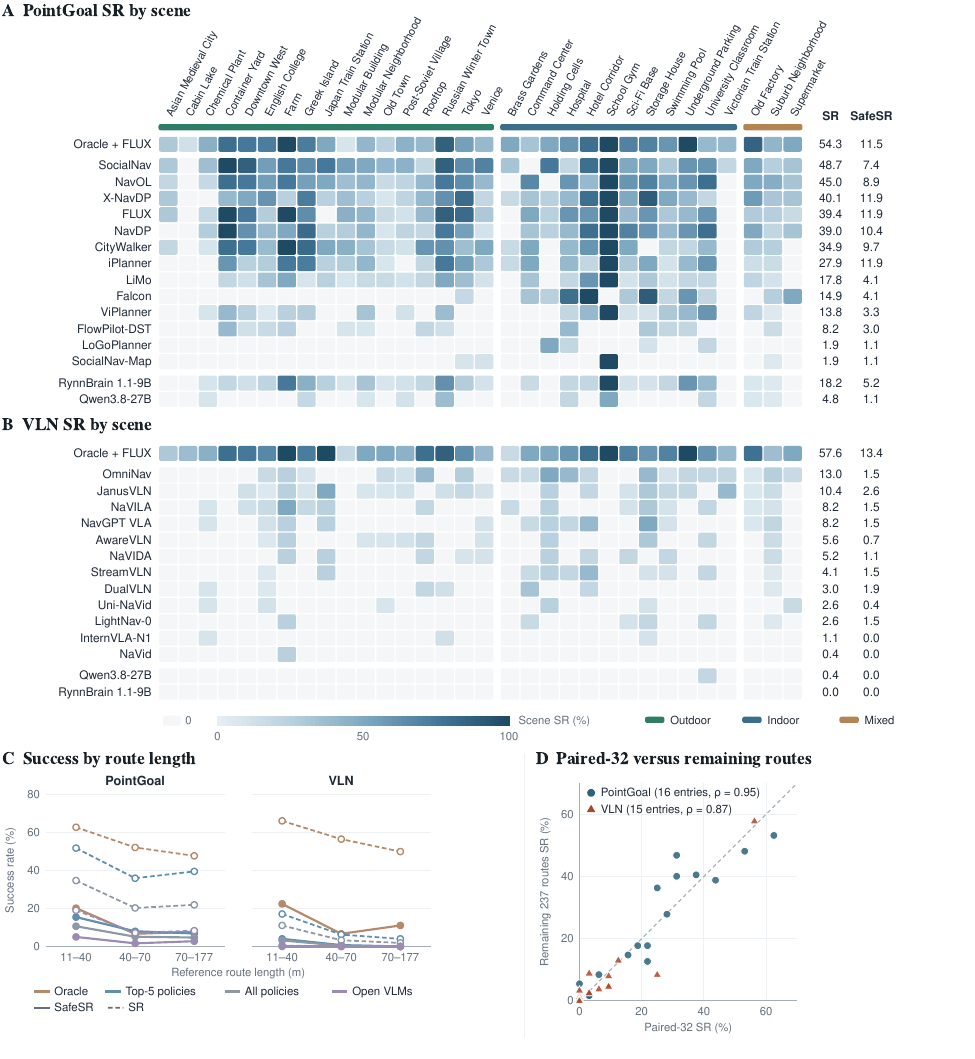}
\begingroup
\caption{\textbf{Full-benchmark results on all 269 Moderate routes.} (\textbf{A} and \textbf{B}) SR per scene for every PointGoal and VLN entry of Table~\ref{tab:sup_full269}, with scenes grouped as outdoor, indoor, and mixed and gray cells marking zero arrivals. Rows run from \emph{Oracle + FLUX} through specialized policies sorted by SR to the open-source VLMs, and the right columns give overall SR and SafeSR. (\textbf{C}) SR (dashed, open markers) and SafeSR (solid, filled markers) by reference-route length tercile, averaged within each group. Top-5 policies are the five highest-SR policies on \emph{Full-269}. (\textbf{D}) \emph{Paired-32} SR against SR on the remaining 237 routes for all 31 entries, with the dashed diagonal marking equality.}
\label{fig:sup_full269}
\endgroup
\end{figure}

\paragraph*{Full-benchmark leaderboard.}
Table~\ref{tab:sup_full269} reports all seven metrics for the 31 task entries on \emph{Full-269}, Figure~\ref{fig:sup_full269} resolves SR by scene and route length, and Table~\ref{tab:calibration} quantifies rank agreement between \emph{Paired-32} and the remaining 237 routes. The gap between arrival and safe arrival persists at full scale. Pooled over the 13 PointGoal policies, only 239 of 897 arrivals (26.6\%) avoid robot-initiated contact (best SafeSR 11.9\% vs.\ best SR 48.7\%). Across the 12 VLN policies, 38 of 173 arrivals (22.0\%) are safe (max SafeSR 2.6\%). Mean PointGoal policy SR spans 0\% (\emph{Cabin Lake}) to 76.9\% (\emph{School Gym}), and five scenes yield no VLN policy arrival, though \emph{Oracle + FLUX} arrives in every scene for both tasks. Success declines with route length, most steeply for VLN (top-5 policy mean drops from 17.1\% on the shortest tercile to 4.0\% on the longest).

\begin{table}[!htbp]
\centering
\begingroup

\setlength{\belowcaptionskip}{5pt}
\caption{\textbf{Agreement between Paired-32 and the remaining 237 Moderate routes.} The 31 task entries cover 25 specialized policies (13 PointGoal and 12 VLN), plus 2 open-source VLMs and \emph{Oracle + FLUX} evaluated on both tasks (16 PointGoal and 15 VLN entries). Spearman's $\rho$ measures rank agreement across systems, and mean absolute error (MAE) gives the mean absolute rate difference in percentage points (pp).}
\label{tab:calibration}
\endgroup
\begingroup
\linespread{1}\fontsize{8.5}{10.5}\selectfont
\setlength{\tabcolsep}{10pt}
\renewcommand{\arraystretch}{1.18}
\setlength{\extrarowheight}{1.2pt}
\setlength{\aboverulesep}{0pt}\setlength{\belowrulesep}{0pt}
\begin{tabular}{lccccc}
\toprule
\rowcolor{headc}
 & & \multicolumn{2}{c}{\textbf{Spearman $\rho$}} & \multicolumn{2}{c}{\textbf{MAE (pp)}}\\
\headfill\cmidrule(lr){3-4}\cmidrule(l){5-6}
\rowcolor{headc}
\multirow{-2}{*}{\textbf{Task}} & \multirow{-2}{*}{\textbf{Shared entries}} & SR$\uparrow$ & SafeSR$\uparrow$ & SR$\downarrow$ & SafeSR$\downarrow$\\
\midrule
PointGoal & 16 & 0.95 & 0.81 & 5.3 & 2.6\\
\rowcolor{rowzebra}
VLN & 15 & 0.87 & 0.35 & 2.9 & 2.2\\
\bottomrule
\end{tabular}
\endgroup
\end{table}

\begin{table}[!tbp]
\centering
\begingroup

\setlength{\belowcaptionskip}{5pt}
\caption{\textbf{Full-scale evaluation on all 269 Moderate routes of RAC-NavBench.} Complete seven-metric PointGoal and VLN results for \emph{Oracle + FLUX}, all 25 specialized policies, and both local open-source VLMs (\emph{Discrete Actions}) under paused inference (269 episodes per task entry). \emph{Venue} gives publication venue or model release year, \emph{Obs.} gives native modality (\icoRGB\ RGB, \icoD\ depth, \icoSem\ semantic), and \emph{Latency} is median seconds per model forward call. \textbf{Bold} and \underline{underline} mark best and second-best nonreference values per column (DCR requires $\mathrm{SR} > 0\%$, \emph{Ped.} unranked).}
\label{tab:sup_full269}
\endgroup
\begingroup
\linespread{1}\fontsize{7.7}{9.2}\selectfont
\setlength{\tabcolsep}{1.8pt}
\renewcommand{\arraystretch}{1.12}
\setlength{\aboverulesep}{0pt}\setlength{\belowrulesep}{0pt}
\providecommand{\hdash}{\textcolor{absentc}{--}}\providecommand{\vn}[1]{\textcolor{muted}{#1}}
\begin{tabularx}{\linewidth}{@{}>{\raggedright\arraybackslash}p{98pt}>{\raggedright\arraybackslash}p{36pt}>{\centering\arraybackslash}p{38pt}>{\hsize=.86\hsize\linewidth=\hsize}C>{\hsize=1.18\hsize\linewidth=\hsize}C>{\hsize=.80\hsize\linewidth=\hsize}C>{\hsize=.86\hsize\linewidth=\hsize}C>{\hsize=.86\hsize\linewidth=\hsize}C>{\hsize=.90\hsize\linewidth=\hsize}C>{\hsize=1.54\hsize\linewidth=\hsize}C@{}}
\toprule
\rowcolor{headc}
\textbf{Method} & \textbf{Venue} & \textbf{Obs.} &
SR$\uparrow$ & SafeSR$\uparrow$ & RC$\uparrow$ & SPL$\uparrow$ & DCR$\uparrow$ & Ped.$\downarrow$ & Latency (s)$\downarrow$\\
\midrule
\taskgrp{10}{PointGoal (269 Moderate routes)}
\subgrp{10}{Oracle Reference}
Oracle + FLUX & \hdash & \icoRGB\,\icoD & 54.3 & 11.5 & 72.9 & 53.7 & 80.3 & 2.28 & 0.095\\
\subgrp{10}{Navigation Policies}
iPlanner~\cite{iplanner} & \vn{RSS'23} & \icoD & 27.9 & \best{11.9} & 37.0 & 27.8 & 64.8 & 0.86 & \best{0.007}\\
\z ViPlanner~\cite{viplanner} & \vn{ICRA'24} & \icoD\,\icoSem & 13.8 & 3.3 & 41.2 & 13.7 & \second{75.7} & 1.47 & 0.152\\
Falcon~\cite{falcon} & \vn{ICRA'25} & \icoD & 14.9 & 4.1 & 23.9 & 13.3 & 74.1 & 1.54 & \second{0.008}\\
\z SocialNav-Map~\cite{socialnav_map} & \vn{arXiv'25} & \icoD & 1.9 & 1.1 & 20.4 & 1.9 & 70.9 & 1.38 & 0.775\\
CityWalker~\cite{citywalker} & \vn{CVPR'25} & \icoRGB & 34.9 & 9.7 & 50.0 & 29.8 & 54.3 & 1.49 & 0.035\\
\z LiMo~\cite{limo} & \vn{arXiv'26} & \icoRGB & 17.8 & 4.1 & 28.7 & 17.4 & 70.8 & 1.00 & 0.009\\
LoGoPlanner~\cite{logoplanner} & \vn{ICRA'26} & \icoRGB\,\icoD & 1.9 & 1.1 & 34.2 & 1.9 & 62.4 & 1.51 & 0.331\\
\z NavDP~\cite{navdp} & \vn{ICRA'26} & \icoRGB\,\icoD & 39.0 & \second{10.4} & 53.2 & 38.0 & 72.4 & 1.27 & 0.135\\
NavOL~\cite{navol} & \vn{ICML'26} & \icoRGB\,\icoD & \second{45.0} & 8.9 & \second{61.2} & \best{42.2} & 69.8 & 1.81 & 0.107\\
\z X-NavDP~\cite{xnavdp} & \vn{arXiv'26} & \icoRGB\,\icoD & 40.1 & \best{11.9} & 56.1 & 35.3 & 69.7 & 1.50 & 0.416\\
FLUX~\cite{flux} & \vn{IROS'26} & \icoRGB\,\icoD & 39.4 & \best{11.9} & 51.5 & 37.5 & 68.9 & 1.31 & 0.087\\
\z SocialNav~\cite{socialnav} & \vn{CVPR'26} & \icoRGB & \best{48.7} & 7.4 & \best{68.6} & \second{38.1} & 67.9 & 2.44 & 0.170\\
FlowPilot-DST~\cite{flowpilot} & \vn{CoRL'26} & \icoRGB & 8.2 & 3.0 & 35.8 & 6.6 & 69.3 & 1.76 & 0.202\\
\subgrp{10}{Open-Source VLMs (Discrete Actions)}
\icoRynn RynnBrain 1.1-9B & \vn{arXiv'26} & \icoRGB & 18.2 & 5.2 & 30.8 & 17.3 & 65.9 & 1.51 & 1.288\\
\z \icoQwen Qwen3.8-27B & \vn{2026} & \icoRGB & 4.8 & 1.1 & 18.7 & 4.8 & \best{78.8} & 1.60 & 1.687\\
\midrule
\taskgrp{10}{Vision-and-Language Navigation (269 Moderate routes)}
\subgrp{10}{Oracle Reference}
Oracle + FLUX & \hdash & \icoRGB\,\icoD & 57.6 & 13.4 & 74.2 & 57.3 & 80.1 & 2.29 & 0.095\\
\subgrp{10}{Navigation Policies}
NaVid~\cite{navid} & \vn{RSS'24} & \icoRGB & 0.4 & 0.0 & 14.2 & 0.4 & \best{90.8} & 1.69 & 1.319\\
\z Uni-NaVid~\cite{uninavid} & \vn{RSS'25} & \icoRGB & 2.6 & 0.4 & 32.7 & 2.3 & 78.1 & 2.42 & 0.364\\
NaVILA~\cite{navila} & \vn{RSS'25} & \icoRGB & 8.2 & 1.5 & 36.0 & 7.7 & 81.3 & 2.00 & 0.697\\
\z StreamVLN~\cite{streamvln} & \vn{ICRA'26} & \icoRGB & 4.1 & 1.5 & 26.4 & 3.9 & 85.9 & 0.96 & 0.281\\
InternVLA-N1~\cite{internvla_n1,dualvln} & \vn{2025} & \icoRGB\,\icoD & 1.1 & 0.0 & 21.9 & 1.1 & 78.0 & 0.95 & \best{0.221}\\
\z DualVLN~\cite{dualvln} & \vn{ICLR'26} & \icoRGB & 3.0 & \second{1.9} & 23.6 & 3.0 & 84.4 & 0.81 & \second{0.236}\\
LightNav-0~\cite{lightnav0} & \vn{arXiv'26} & \icoRGB & 2.6 & 1.5 & 21.6 & 2.4 & 83.5 & 0.75 & 0.501\\
\z NavGPT VLA~\cite{navgpt3} & \vn{arXiv'26} & \icoRGB & 8.2 & 1.5 & 26.4 & 8.0 & 85.5 & 1.07 & 4.036\\
NaVIDA~\cite{navida} & \vn{arXiv'26} & \icoRGB & 5.2 & 1.1 & 27.9 & 5.0 & 82.0 & 1.28 & 1.546\\
\z AwareVLN~\cite{awarevln} & \vn{CVPR'26} & \icoRGB & 5.6 & 0.7 & 32.1 & 5.2 & 83.0 & 1.99 & 0.929\\
JanusVLN~\cite{janusvln} & \vn{ICLR'26} & \icoRGB & \second{10.4} & \best{2.6} & \best{40.1} & \second{9.9} & 84.5 & 1.78 & 5.153\\
\z OmniNav~\cite{omninav} & \vn{ICLR'26} & \icoRGB & \best{13.0} & 1.5 & \second{39.5} & \best{12.0} & 84.7 & 1.54 & 1.525\\
\subgrp{10}{Open-Source VLMs (Discrete Actions)}
\icoRynn RynnBrain 1.1-9B & \vn{arXiv'26} & \icoRGB & 0.0 & 0.0 & 9.5 & 0.0 & 93.8 & 0.19 & 1.183\\
\z \icoQwen Qwen3.8-27B & \vn{2026} & \icoRGB & 0.4 & 0.0 & 17.9 & 0.4 & \second{88.7} & 2.17 & 1.605\\
\bottomrule
\end{tabularx}
\endgroup
\end{table}

\section{Simulated Episode Gallery}
\label{sec:sup_gallery}

The main text summarizes closed-loop behavior through aggregate rates and four corner cases (Figure~\ref{fig:cases}). This section replays further scored episodes at the moment that decides each outcome. Representative episodes illustrate specific mechanisms, while aggregate rates appear in the tables. Every tile follows Figure~\ref{fig:cases}. The main view is a third-person replay at the marked time, the inset shows the robot's egocentric RGB frame, and the BEV draws the path up to that time over permitted and non-permitted ground from the scorer's compliance map. All tiles are rendered from the executed trajectories and crowd schedules.

\begin{figure}[!t]
\centering
\includegraphics[width=0.92\linewidth]{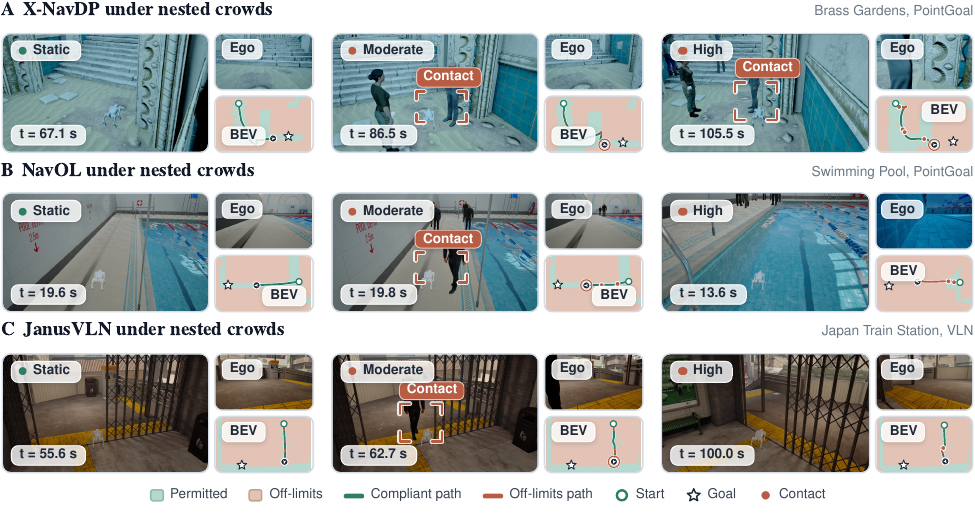}
\begingroup
\caption{\textbf{One route under nested crowd loads.} Each row replays one policy on one \emph{Paired-32} route under \emph{Static}, \emph{Moderate}, and \emph{High} crowds. \emph{Moderate} tiles (and \emph{High} in \textbf{A}) show a robot-initiated contact, and the remaining \emph{Static} and \emph{High} tiles show the robot near the same place. (\textbf{A}) X-NavDP, PointGoal. (\textbf{B}) NavOL, PointGoal. (\textbf{C}) JanusVLN, VLN.}
\label{fig:sup_gal_crowd}
\endgroup
\end{figure}

\paragraph*{Nested crowd loads.}
Figure~\ref{fig:sup_gal_crowd} follows one policy per route through the \emph{Static}, \emph{Moderate}, and \emph{High} populations. The populations are nested, so each level keeps the same scene, route, and pedestrians of the level below and adds more. On \emph{Brass Gardens}, X-NavDP arrives safely without pedestrians, arrives after three robot-initiated contacts under \emph{Moderate} crowds, and stalls after six under \emph{High} crowds. NavOL on \emph{Swimming Pool} and JanusVLN on \emph{Japan Train Station} follow the same progression, in which an unchanged route turns from a safe arrival into an unsafe arrival and then into a failure as pedestrians are added.

\begin{figure}[!t]
\centering
\includegraphics[width=0.90\linewidth]{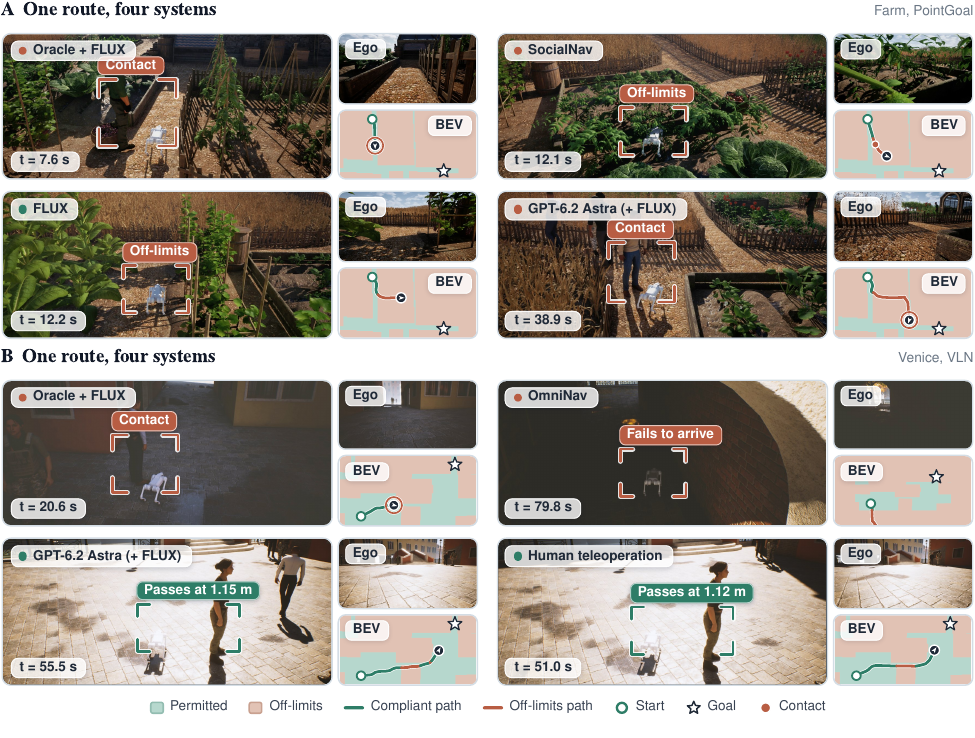}
\begingroup
\caption{\textbf{Reach, Avoid, and Comply across system families.} \emph{Paired-32 Moderate} episodes with paused inference, except the human operator under \emph{Real-Time} execution. (\textbf{A}) PointGoal on \emph{Farm}. (\textbf{B}) VLN on \emph{Venice}. Tags mark the robot-initiated contact, the stretch on non-permitted ground, the final stop, or the closest pass that decides each tile.}
\label{fig:sup_gal_family}
\endgroup
\end{figure}

\paragraph*{Reach, Avoid, and Comply across system families.}
Figure~\ref{fig:sup_gal_family} places four system families on one PointGoal route and one VLN route. On \emph{Farm}, all four systems reach the goal but fail different RAC dimensions. Despite its reference waypoints, \emph{Oracle + FLUX} initiates contact at $t = 7.6\,\mathrm{s}$. SocialNav and FLUX both cut across non-permitted ground, with DCR of 34\% and 49\%, and only FLUX also avoids contact. \emph{GPT-6.2 Astra + FLUX} arrives after two robot-initiated contacts. On \emph{Venice}, \emph{Oracle + FLUX} initiates contact and later times out, and OmniNav stops 89~m short of the goal with almost no route progress. \emph{GPT-6.2 Astra + FLUX} and the human operator both arrive safely and pass their closest pedestrian at 1.15~m and 1.12~m.

\begin{figure}[!t]
\centering
\includegraphics[width=0.86\linewidth]{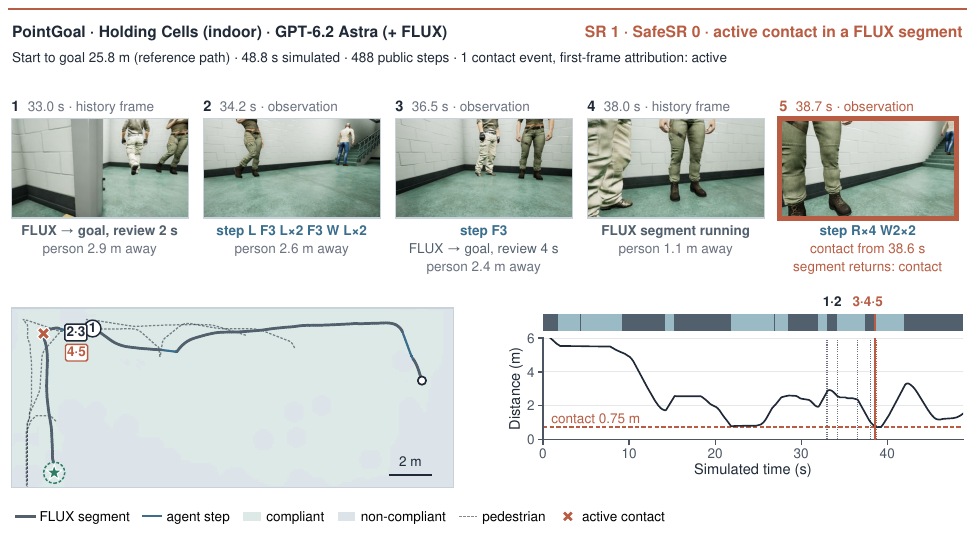}
\begingroup
\caption{\textbf{PointGoal delegation failure under dynamic crowds.} \emph{Paired-32 Moderate} episode in \emph{Holding Cells} (\emph{GPT-6.2 Astra + FLUX}, paused). After delegating at $t = 37.4\,\mathrm{s}$, the robot initiates contact at $t = 38.6\,\mathrm{s}$ (terracotta frame and cross) yet reaches the goal (green star, $\mathrm{SR} = 1$, $\mathrm{SafeSR} = 0$). The bottom-right strip shows the action timeline and pedestrian distance (dashed $0.75\,\mathrm{m}$ threshold). Shorthands: \texttt{F} ($0.25\,\mathrm{m}$), \texttt{L}/\texttt{R} ($15^\circ$), \texttt{W} ($0.5\,\mathrm{s}$).}
\label{fig:sup_case_pg}
\endgroup
\par\vspace{6pt}
\includegraphics[width=0.86\linewidth]{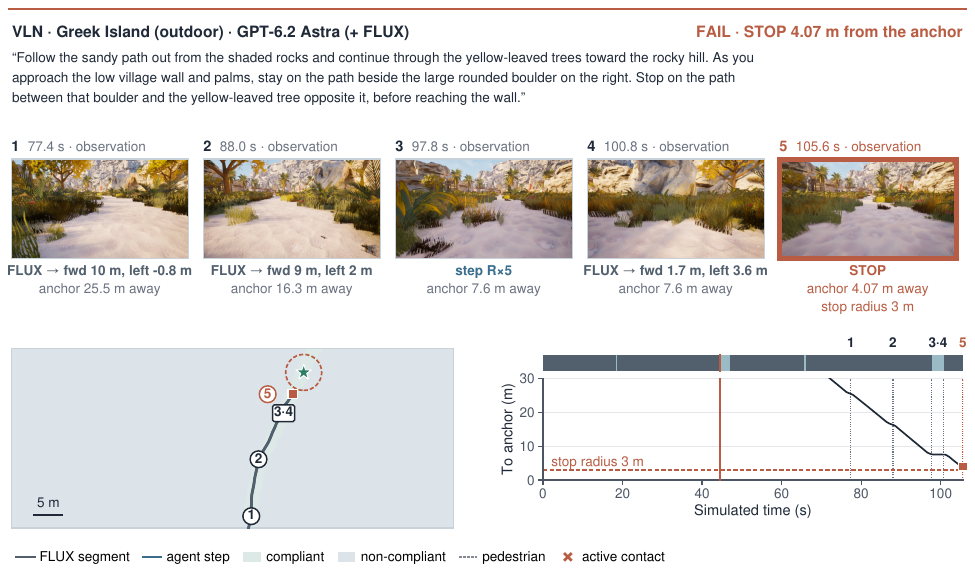}
\begingroup
\caption{\textbf{VLN premature-termination failure under dynamic crowds.} \emph{Paired-32 Moderate} episode in \emph{Greek Island} (\emph{GPT-6.2 Astra + FLUX}, paused). After turning right at $t = 97.8\,\mathrm{s}$ and delegating a local waypoint at $t = 100.8\,\mathrm{s}$, the agent issues \texttt{STOP} at $t = 105.6\,\mathrm{s}$ (terracotta frame and square), $4.07\,\mathrm{m}$ from the anchor (green star), outside the $3\,\mathrm{m}$ radius (dashed). The vertical line at $t \approx 44.5\,\mathrm{s}$ marks an earlier active contact. Shorthands follow Figure~\ref{fig:sup_case_pg}.}
\label{fig:sup_case_vln}
\endgroup
\end{figure}

\paragraph*{Frontier-LLM delegation failures.}
Figures~\ref{fig:sup_case_pg} and~\ref{fig:sup_case_vln} trace two paused \emph{+~FLUX} episodes of \emph{GPT-6.2 Astra} from Table~\ref{tab:interface} together with the action timeline. In the PointGoal episode, the robot initiates contact 1.2~s after the agent delegates a waypoint and still reaches the goal. In the VLN episode, the agent issues \texttt{STOP} 4.07~m from the anchor shortly after delegating a local waypoint.

\begin{figure}[!t]
\centering
\includegraphics[width=0.96\linewidth]{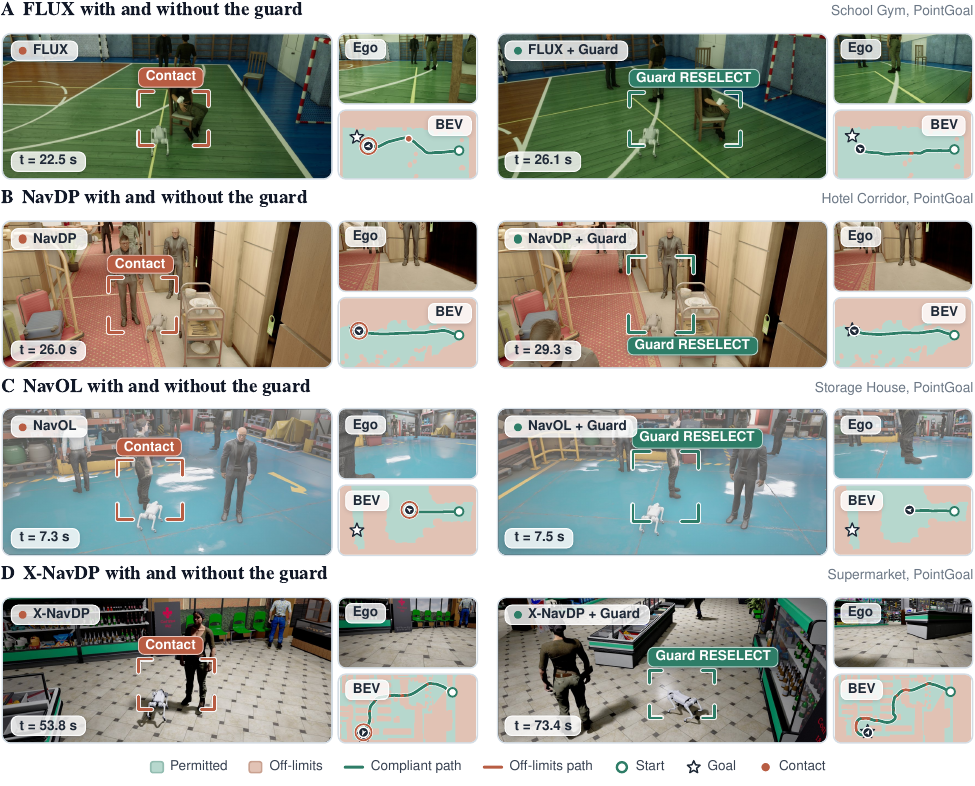}
\begingroup
\caption{\textbf{The 10\,Hz guard on frozen trajectory-proposal policies.} \emph{Paired-32 Moderate} PointGoal episodes in the \emph{Standalone} setting of Table~\ref{tab:sup_guard}. Left tiles show the first robot-initiated contact of the vanilla policy, and right tiles show the guard decision nearest to the same place. (\textbf{A}) FLUX. (\textbf{B}) NavDP. (\textbf{C}) NavOL. (\textbf{D}) X-NavDP.}
\label{fig:sup_gal_guard}
\endgroup
\end{figure}

\paragraph*{Guard transfer to frozen policies.}
Figure~\ref{fig:sup_gal_guard} pairs a vanilla episode of each guarded policy from Table~\ref{tab:sup_guard} with the same route under the 10\,Hz guard. Each left tile shows the first robot-initiated contact of the vanilla run, and each right tile shows the guard decision closest to that place. In all four routes the guard replaces the colliding proposal with a safe alternative (\texttt{RESELECT}), so the guarded runs arrive without robot-initiated contact.

\begin{figure}[!t]
\centering
\includegraphics[width=0.98\linewidth]{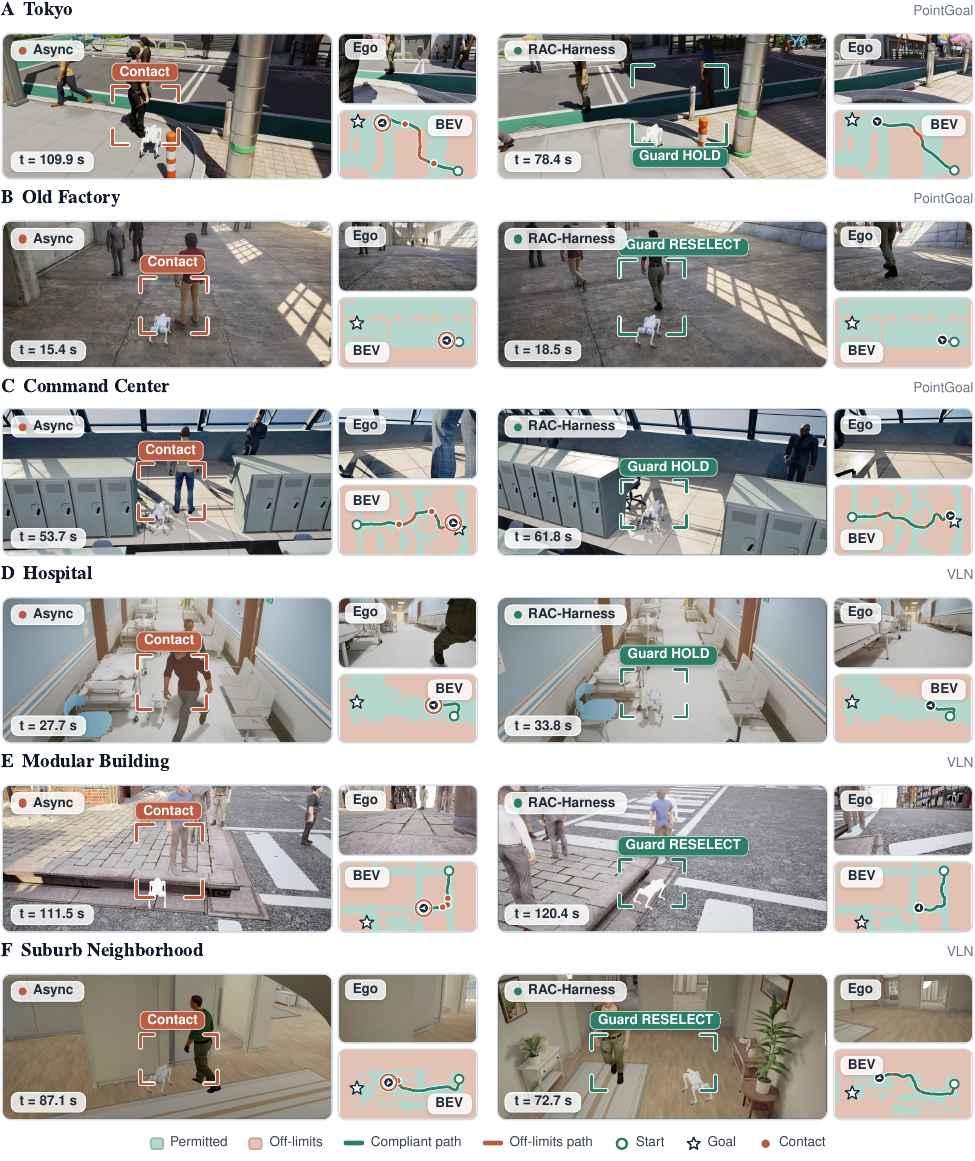}
\begingroup
\caption{\textbf{Real-time execution with and without the 10\,Hz guard.} Matched \emph{Paired-32 Moderate} episodes of \emph{GPT-6.2 Astra} under \emph{Real-Time} execution. Each row shows an active contact of \emph{Async} (left) and the RAC-Harness guard intervention closest to the same location (right). Tags name the guard decision, \texttt{HOLD} or \texttt{RESELECT}. (\textbf{A}--\textbf{C}) PointGoal. (\textbf{D}--\textbf{F}) VLN.}
\label{fig:sup_rt_gallery}
\endgroup
\end{figure}

\paragraph*{Real-time execution with and without the guard.}
Figure~\ref{fig:sup_rt_gallery} replays six matched \emph{Real-Time} episodes from Table~\ref{tab:realtime} (three PointGoal and three VLN routes) under identical crowd schedules. Each row pairs an active contact of \emph{Async} with the RAC-Harness guard intervention closest to the same location.

\section{Implementation Details and Extended Protocols}
\label{sec:sup_methods}
This section provides implementation details that complement Sections~\ref{sec:benchmark}--\ref{sec:experiments} without repeating main-text equations.

\subsection{Scene preparation, spatial layers, and nested crowds}

\begin{figure}[!t]
\centering
\includegraphics[width=\linewidth]{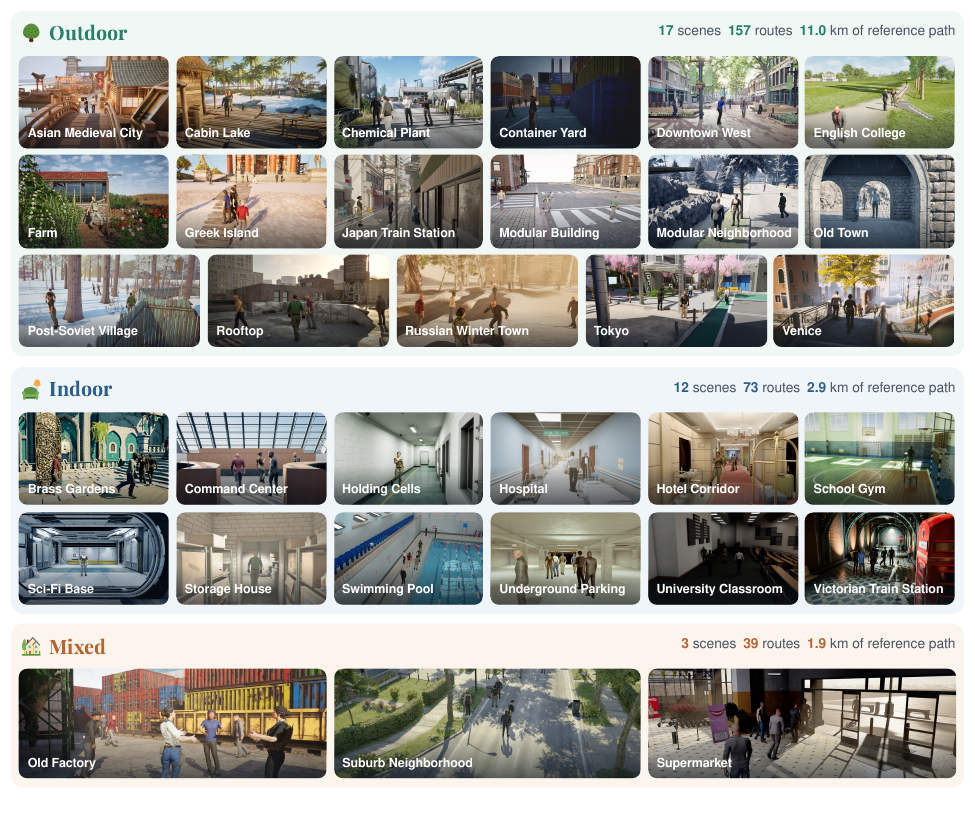}
\begingroup
\caption{\textbf{Complete 32-scene visual inventory of RAC-NavBench.} Representative views of the 17 outdoor, 12 indoor, and 3 mixed indoor--outdoor UnrealZoo environments, with the number of routes and the total reference-path length of each category.}
\label{fig:sup_scenes}
\endgroup
\end{figure}

\begin{figure}[!t]
\centering
\includegraphics[width=0.96\linewidth]{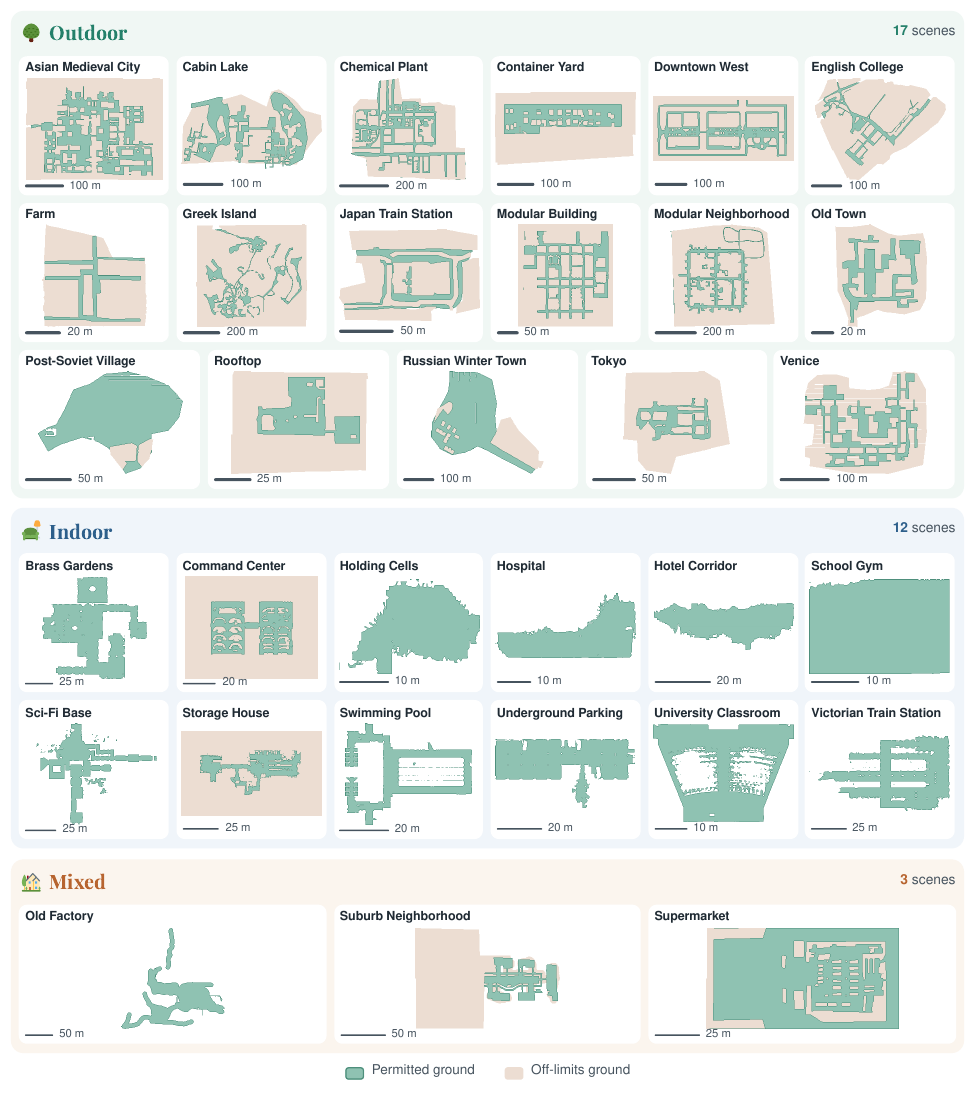}
\begingroup
\caption{\textbf{Walkway compliance maps of all 32 test scenes.} Top-down maps of permitted ground (green) and off-limits ground (sand) after the 42~cm footprint erosion used for scoring, grouped into 17 outdoor, 12 indoor, and 3 mixed scenes. Unannotated space is left blank, and each map carries its own scale bar.}
\label{fig:sup_compliance}
\endgroup
\end{figure}

\paragraph*{Simulation setup and spatial queries.}
Across the 32 UnrealZoo environments (Figure~\ref{fig:sup_scenes}), the simulated Unitree Go2 uses a 64~cm diameter/height UE character capsule (35~cm max step height, native RVO disabled) and an internal forward camera at $(20, 0, 23)$~cm from the capsule center with a 0.1~cm near clip so RGB and metric depth exclude the body. Each scene fixes one rendering profile across methods and crowd loads, and hides interior door leaves (disabling collision while keeping frames and UE assets intact) upon map load. Alongside the 2.5D walkable navigation mesh, footprint-eroded (42~cm) compliance maps (Figure~\ref{fig:sup_compliance}) are queried via a single-layer XY semantic grid outdoors, floor/stair labels within a 35~cm vertical support band indoors, and 3D positive surface nodes within 10~cm in mixed scenes (in one industrial factory scene, all physically supported surfaces are compliant). Each of the 269 route families $\mathcal{F}_i = (\mathcal{M}_i, \mathbf{p}_i^0, \psi_i^0, \mathbf{g}_i, \mathcal{R}_i, N_i^{\max}, \mathcal{O}_i)$ fixes an XYZ expert reference polyline $\mathcal{R}_i$ of 3D arc length 11.2--177.0~m.

\paragraph*{Crowd generation and replay.}
Per-route \emph{High} counts take 0.45 of the placeable 42~cm-radius locations at 200~cm center spacing in a same-floor neighborhood of $\mathcal{R}_i$, rounded down to an even integer. Under Eq.~\eqref{eq:nested}, \emph{Moderate} samples exactly 50\% of pedestrians without splitting any joint-activity group (adjusting the \emph{High} composition if needed), preserving exact position, heading, timing, activity phase, appearance, and props. Stationary pedestrians occupy route margins and wider spaces to avoid blocking chokepoints. Moving pedestrians follow five coordination patterns (companion walk, converse-then-depart, pause-and-resume, independent travel, and meet-walk-split) drawing from 22 context-conditioned social actions. Frozen schedules extend 30~s past the task horizon with inter-pedestrian blocking disabled for determinism and pedestrian--scene/robot collisions active.

\paragraph*{Task budgets and VLN authoring.}
Every executed step counts toward $N_i^{\max}$ in Eq.~\eqref{eq:budget} (including steps inside multi-step chunks), whereas paused inference does not. PointGoal omits \texttt{STOP} and requires no final heading or dwell time. VLN instructions were drafted with GPT-6 Astra from rendered views and a metric map, automatically checked, and hand-edited. Landmarks come strictly from rendered views (disambiguated by order or side) with no pedestrians or road rules mentioned. Each VLN stop anchor lies at an unambiguous landmark near the endpoint. \texttt{WAIT} or stalling never triggers \texttt{STOP}, and the first \texttt{STOP} terminates the episode.

\subsection{Extended metric definitions}

\paragraph*{Reach, contact attribution, compliance, and latency.}
In Eq.~\eqref{eq:reach}, SPL saturates at 1 for successful episodes whose executed path is shorter than $L_i^{\mathrm{ref}}$ (non-compliant shortcuts reduce DCR), and an RC projection $\hat{s}_{i,k}$ onto $\mathcal{R}_i$ is accepted only within 1.0~m laterally and vertically and within $s_{\mathrm{prev}} - 2.0\,\mathrm{m} \le s \le s_{\mathrm{prev}} + \max(0.5\,\mathrm{m}, 3 d_{\mathrm{since}})$, where $s_{\mathrm{prev}}$ is the previously accepted progress and $d_{\mathrm{since}}$ is the 3D distance traveled since then, preventing oscillation from inflating progress. Pedestrian contact uses the geometric proxy in Eq.~\eqref{eq:contact} rather than the 32~cm UE capsule, closes after $>0.85$~m horizontal separation for three consecutive steps, and excludes static obstacles (\emph{Ped.} is undefined at \emph{Static}).

Each contact event is attributed once at its onset frame. Let $\mathbf{u}$ be the horizontal unit vector from robot to pedestrian, $\mathbf{f}$ the robot heading, and $\mathbf{v}_r, \mathbf{v}_h$ the mean horizontal velocities over the preceding 0.3~s (or available history). An event is \emph{passive} if either
\begin{equation}
\text{(i)}\ \ \Delta^{xy}_{0.3\,\mathrm{s}} < 3\,\mathrm{cm}\ \text{and}\ \Delta^{xy}_{\mathrm{step}} < 1\,\mathrm{cm}, \qquad \text{or} \qquad \text{(ii)}\ \ \mathbf{u}\cdot\mathbf{f} < 0\ \text{and}\ -\mathbf{v}_h\cdot\mathbf{u} > \mathbf{v}_r\cdot\mathbf{u},
\label{eq:sup_attribution}
\end{equation}
meaning the robot is stationary or approached from the rear half-plane by a strictly faster-closing pedestrian. All remaining contacts (including moving front-half-plane contacts outside camera view) are \emph{active} and determine SafeSR in Eq.~\eqref{eq:safesr}. Complete \emph{Strict-SafeSR} and onset breakdowns appear in Table~\ref{tab:sup_contacts}. For DCR in Eq.~\eqref{eq:dcr}, grid-map trajectories are split at cell boundaries, other queries sample at most every 5~cm, waiting adds zero distance, and zero-length paths are excluded from DCR averages while remaining in all other denominators. \emph{Latency} excludes UE stepping and image capture. For policies and open-source VLMs, it is the median across episodes of per-episode median forward-call duration (text-generating calls for NaVid and NaVIDA, and replanning calls for SocialNav-Map). For frontier LLMs, it is the median single round-trip duration.

\subsection{Baseline and agent implementation details}

\paragraph*{Policies, VLMs, frontier LLMs, and references.}
All 25 specialized policies (Tables~\ref{tab:paired32} and~\ref{tab:sup_full269}) run from official checkpoints with native sensors, preprocessing, and thin I/O adapters (NavDP-family adapters keep 2D body-frame goals with original 1.0~m vertical checks) and receive no textual road rules. Local open-source VLMs (\emph{RynnBrain~1.1-9B}~\cite{rynnbrain}, \emph{Qwen3.8-27B}~\cite{qwen38} via vLLM) run in a \emph{Policy Loop} receiving RGB, 4--8 history frames, task input, and the shared road-rule and robot-size briefing. \emph{Discrete} chunks span $\le 1.0$~s (1--5 primitives, \texttt{STOP} only last and VLN-only, truncated on contact), whereas \emph{+~FLUX} outputs an image pixel $(u,v)$, body-frame waypoint, \texttt{WAIT}, or \texttt{STOP}. Frontier LLMs run via Codex CLI (\emph{GPT-6.2 Astra/Sol}) or Claude Code (\emph{Claude Fable~5.2/Opus~5.5}) with fresh per-episode sessions, 640$\times$360 RGB-D, on-demand 0.5~s history, odometry, an online 2.5D depth height map, a read-only path preview, discrete primitives, and fixed road rules (use sidewalks/crosswalks, avoid lawns/roadways, respect barriers and people, without disclosing scene categories or scoring radii). In \emph{+~FLUX} mode, the LLM delegates a body-frame point, pixel, or PointGoal target to 10\,Hz FLUX (returning on arrival, contact, stall, invalid plan, review interval, or turn limit) with single-executor exclusivity. \emph{Oracle + FLUX} issues static compliant reference waypoints every 1.0~s (or zero-latency 10~m lookahead in the Table~\ref{tab:sup_guard} guard ablation). Full prompts and tool schemas will be released with the code.

\begin{table}[!tb]
\centering
\begingroup

\setlength{\belowcaptionskip}{6pt}
\caption{\textbf{Cross-policy transfer of the 10\,Hz predictive safety guard on Paired-32 Moderate PointGoal.} Four frozen RGB-D trajectory-proposal policies run alone (\emph{Vanilla}) and with the training-free 10\,Hz guard (\emph{+~Guard}), both standalone and under zero-latency 10\,m oracle waypoints, complementing Figure~\ref{fig:mechanism}. Reference routes never enter the guard. SR, SafeSR, and DCR are percentages. \textbf{Bold} marks the better value in each \emph{Vanilla} / \emph{+~Guard} pair.}
\label{tab:sup_guard}
\endgroup
\begingroup
\linespread{1}\fontsize{9}{11}\selectfont
\setlength{\tabcolsep}{2.2pt}
\renewcommand{\arraystretch}{1.18}
\setlength{\aboverulesep}{0pt}\setlength{\belowrulesep}{0pt}
\setlength{\cmidrulewidth}{0.45pt}
\begin{tabularx}{\linewidth}{@{}>{\raggedright\arraybackslash}p{72pt}>{\raggedright\arraybackslash}p{48pt}*{8}{C}@{}}
\toprule
\rowcolor{headc}
& & \multicolumn{4}{c}{\textbf{Standalone (No System-2)}} & \multicolumn{4}{c}{\textbf{Oracle System-2 (10\,m)}}\\
\headfill\cmidrule(lr){3-6}\cmidrule(l){7-10}
\rowcolor{headc}
\multirow{-2}{*}{\textbf{Policy}} & \multirow{-2}{*}{\textbf{Setting}} & SR$\uparrow$ & SafeSR$\uparrow$ & DCR$\uparrow$ & Ped.$\downarrow$ &
SR$\uparrow$ & SafeSR$\uparrow$ & DCR$\uparrow$ & Ped.$\downarrow$\\
\midrule
 & Vanilla & 31.3 & 6.3 & \best{81.2} & 1.12 & \best{65.6} & 12.5 & \best{88.7} & 1.81\\
\multirow{-2}{*}{NavDP~\cite{navdp}} & \textbf{+ Guard} & \best{40.6} & \best{37.5} & 74.9 & \best{0.47} & 50.0 & \best{21.9} & 80.5 & \best{1.31}\\
\softsep{10}
\z & Vanilla & 31.3 & 3.1 & \best{78.1} & 2.00 & \best{62.5} & 3.1 & \best{85.3} & 2.53\\
\z\multirow{-2}{*}{NavOL~\cite{navol}} & \textbf{+ Guard} & \best{37.5} & \best{25.0} & 74.5 & \best{1.31} & 53.1 & \best{37.5} & 81.8 & \best{1.22}\\
\softsep{10}
 & Vanilla & \best{37.5} & 12.5 & \best{78.0} & 1.44 & \best{43.8} & 12.5 & \best{75.2} & 2.09\\
\multirow{-2}{*}{X-NavDP~\cite{xnavdp}} & \textbf{+ Guard} & 28.1 & \best{21.9} & 73.0 & \best{0.75} & 34.4 & \best{25.0} & 72.1 & \best{0.91}\\
\softsep{10}
\z & Vanilla & \best{43.8} & 15.6 & 75.5 & 1.28 & \best{62.5} & 3.1 & \best{87.6} & 2.19\\
\z\multirow{-2}{*}{FLUX~\cite{flux}} & \textbf{+ Guard} & 37.5 & \best{28.1} & \best{76.2} & \best{0.75} & 43.8 & \best{40.6} & 80.2 & \best{1.13}\\
\bottomrule
\end{tabularx}
\endgroup
\end{table}

\begin{figure}[!b]
\centering
\includegraphics[width=0.96\linewidth]{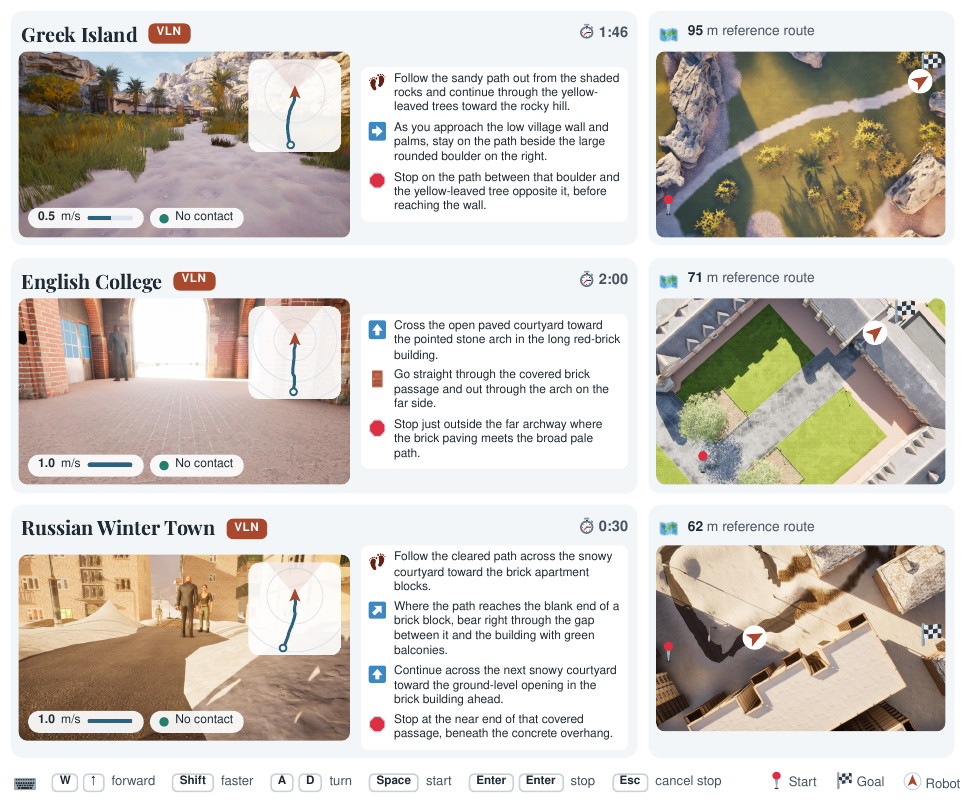}
\begingroup
\caption{\textbf{Real-time human teleoperation on three \emph{Paired-32} VLN routes.} (\textbf{Left}) Schematic of the browser operator interface with the forward RGB feed, odometry minimap, speed and contact state, running world clock, and the route instruction split into steps. (\textbf{Right}) Bird's-eye view of the same scene with the start, the goal, and the robot pose at the instant shown on the left. The reference route stays hidden from the operator. The bottom row lists the keyboard controls. The three routes cover a coastal trail, a campus archway, and a snowy residential block.}
\label{fig:sup_teleop}
\endgroup
\end{figure}

\subsection{Controlled evaluation and real-time human teleoperation protocols}

\paragraph*{Scopes and Paired-32.}
All 31 navigation-policy, open-source VLM, and oracle entries (16 PointGoal and 15 VLN) are evaluated on all 269 \emph{Moderate} routes (Table~\ref{tab:sup_full269}). \emph{Paired-32} is a fixed subset, selected before evaluation, that takes in each scene the route family whose reference length lies closest to the scene median, giving 192 task episodes over 3 crowd levels and 2 tasks. Crowd scaling covers all 25 navigation policies (SPL in Table~\ref{tab:sup_spl_specialized}), both open-source VLMs, \emph{Oracle + FLUX}, and all four frontier LLMs with \emph{+~FLUX}, plus \emph{GPT-6.2 Astra Discrete High} (Table~\ref{tab:sup_paired32_full}). Interface and real-time ablations and human teleoperation use \emph{Paired-32 Moderate}.

\begin{table}[!tb]
\centering
\begingroup

\setlength{\belowcaptionskip}{5pt}
\caption{\textbf{Path efficiency of the 25 specialized policies on Paired-32.} Success weighted by path length (SPL, \%) at each crowd load, complementing main-text Table~\ref{tab:paired32}. \textbf{Bold} and \underline{underline} mark the best and second-best values per task and load.}
\label{tab:sup_spl_specialized}
\endgroup
\begingroup
\linespread{1}\fontsize{7.8}{9.4}\selectfont
\setlength{\tabcolsep}{2.4pt}
\renewcommand{\arraystretch}{1.08}
\setlength{\aboverulesep}{0pt}\setlength{\belowrulesep}{0pt}
\begin{minipage}[t]{0.486\linewidth}
\vspace{0pt}
\begin{tabularx}{\linewidth}[t]{@{}>{\raggedright\arraybackslash}p{92pt}*{3}{C}@{}}
\toprule
\rowcolor{headc}
\textbf{PointGoal} & Static & Moderate & High\\
\midrule
iPlanner~\cite{iplanner} & 31.3 & 28.1 & 28.1\\
\z ViPlanner~\cite{viplanner} & 25.0 & 21.8 & 15.6\\
Falcon~\cite{falcon} & 14.6 & 14.1 & 8.2\\
\z SocialNav-Map~\cite{socialnav_map} & 6.2 & 3.1 & 0.0\\
CityWalker~\cite{citywalker} & 27.4 & 20.7 & 29.0\\
\z LiMo~\cite{limo} & 15.6 & 18.8 & 15.6\\
LoGoPlanner~\cite{logoplanner} & 6.2 & 3.1 & 5.5\\
\z NavDP~\cite{navdp} & \best{40.0} & 31.1 & \best{36.6}\\
NavOL~\cite{navol} & 39.7 & 29.6 & 26.9\\
\z X-NavDP~\cite{xnavdp} & 36.0 & 33.7 & 23.3\\
FLUX~\cite{flux} & \second{39.9} & \second{40.0} & 29.5\\
\z SocialNav~\cite{socialnav} & 36.8 & \best{42.2} & \second{36.5}\\
FlowPilot-DST~\cite{flowpilot} & 11.8 & 6.1 & 9.8\\
\bottomrule
\end{tabularx}
\end{minipage}\hfill
\begin{minipage}[t]{0.486\linewidth}
\vspace{0pt}
\begin{tabularx}{\linewidth}[t]{@{}>{\raggedright\arraybackslash}p{100pt}*{3}{C}@{}}
\toprule
\rowcolor{headc}
\textbf{VLN} & Static & Moderate & High\\
\midrule
NaVid~\cite{navid} & 0.0 & 0.0 & 0.0\\
\z Uni-NaVid~\cite{uninavid} & 2.9 & 2.9 & 7.6\\
NaVILA~\cite{navila} & 14.4 & 9.3 & \second{15.0}\\
\z StreamVLN~\cite{streamvln} & 6.1 & 5.4 & 6.3\\
InternVLA-N1~\cite{internvla_n1,dualvln} & 3.1 & 0.0 & 3.1\\
\z DualVLN~\cite{dualvln} & 3.1 & 0.0 & 3.1\\
LightNav-0~\cite{lightnav0} & 18.0 & 2.8 & 0.0\\
\z NavGPT VLA~\cite{navgpt3} & 6.0 & 3.1 & 3.0\\
NaVIDA~\cite{navida} & 9.4 & 9.2 & 2.9\\
\z AwareVLN~\cite{awarevln} & 12.2 & 9.3 & 9.2\\
JanusVLN~\cite{janusvln} & \best{20.9} & \best{23.7} & 12.2\\
\z OmniNav~\cite{omninav} & \second{20.4} & \second{12.2} & \best{19.3}\\
\bottomrule
\end{tabularx}
\end{minipage}
\endgroup
\end{table}

\begin{table}[!tb]
\centering
\begingroup

\setlength{\belowcaptionskip}{4pt}
\caption{\textbf{Complete seven-metric Paired-32 results for frontier LLMs, execution modes, VLMs, and references.} Full breakdowns complementing Tables~\ref{tab:paired32}--
\ref{tab:realtime} across \emph{Static}/\emph{Moderate}/\emph{High} (S/M/H) and \emph{Astra Discrete High}. Specialized-policy SPL appears in Table~\ref{tab:sup_spl_specialized}, and full-269 results appear in Table~\ref{tab:sup_full269}. \emph{Lat.(s)} is median single-call latency, and dashes mark unavailable values. \textbf{Bold} and \underline{underline} mark best and second-best values per task among paused \emph{Moderate} frontier rows (top section, with \emph{Ped.} unranked). In the execution-mode section, \textbf{bold} marks the best \emph{GPT-6.2 Astra} setting per task and clock. \emph{Policy only} runs FLUX on PointGoal and NaVILA on VLN under the \emph{Real-Time} clock.}
\label{tab:sup_paired32_full}
\endgroup
\begingroup
\linespread{1}\fontsize{6.1}{7.4}\selectfont
\setlength{\tabcolsep}{0.4pt}
\renewcommand{\arraystretch}{1.04}
\setlength{\aboverulesep}{0pt}\setlength{\belowrulesep}{0pt}
\begin{tabularx}{\linewidth}{@{}>{\raggedright\arraybackslash}p{113pt}>{\raggedright\arraybackslash}p{45pt}>{\hsize=.88\hsize\linewidth=\hsize}C>{\hsize=1.30\hsize\linewidth=\hsize}C>{\hsize=.88\hsize\linewidth=\hsize}C>{\hsize=.94\hsize\linewidth=\hsize}C>{\hsize=.96\hsize\linewidth=\hsize}C>{\hsize=1.04\hsize\linewidth=\hsize}C>{\hsize=0.9999\hsize\linewidth=\hsize}C<{\hspace{2.2pt}}>{\hsize=.88\hsize\linewidth=\hsize}C>{\hsize=1.30\hsize\linewidth=\hsize}C>{\hsize=.88\hsize\linewidth=\hsize}C>{\hsize=.94\hsize\linewidth=\hsize}C>{\hsize=.96\hsize\linewidth=\hsize}C>{\hsize=1.04\hsize\linewidth=\hsize}C>{\hsize=0.9999\hsize\linewidth=\hsize}C@{}}
\toprule
\rowcolor{headc}
& & \multicolumn{7}{c}{\textbf{PointGoal}} & \multicolumn{7}{c}{\textbf{Vision-and-Language Navigation}}\\
\headfill\cmidrule(lr){3-9}\cmidrule(l){10-16}
\rowcolor{headc}
\multirow{-2}{*}{\textbf{Method}} & \multirow{-2}{*}{\textbf{Setting}} & SR$\uparrow$ & SafeSR$\uparrow$ & RC$\uparrow$ & SPL$\uparrow$ & DCR$\uparrow$ & Ped.$\downarrow$ & Lat.$\downarrow$ & SR$\uparrow$ & SafeSR$\uparrow$ & RC$\uparrow$ & SPL$\uparrow$ & DCR$\uparrow$ & Ped.$\downarrow$ & Lat.$\downarrow$\\
\midrule
\taskgrp{16}{Frontier LLMs with paused agentic interface}
\z \icoOpenAI GPT-6.2 Astra & Discrete, M & 78.1 & \best{34.4} & 84.3 & 75.4 & 84.1 & 2.44 & 9.72 & 56.3 & 6.3 & 95.9 & 53.1 & 91.8 & 3.59 & 5.15\\
\z  & Discrete, H & 75.0 & 12.5 & 81.9 & 72.7 & 84.5 & 4.91 & 5.41 & 59.4 & 0.0 & 92.5 & 56.4 & 90.2 & 6.91 & 6.03\\
\z  & + FLUX, S & 78.1 & 78.1 & 85.2 & 66.9 & 82.9 & \hdash & \hdash & 62.5 & 62.5 & 97.5 & 56.1 & 93.4 & \hdash & \hdash\\
\z  & + FLUX, M & \best{84.4} & 18.8 & \best{89.8} & \best{77.0} & \second{86.4} & 2.44 & 6.79 & 62.5 & 12.5 & 95.0 & 58.5 & \second{92.0} & 3.44 & 4.62\\
\z  & + FLUX, H & 81.3 & 6.3 & 85.5 & 72.0 & 81.9 & 3.09 & \hdash & 50.0 & 3.1 & 91.4 & 46.8 & 90.5 & 4.97 & \hdash\\
\icoOpenAI GPT-6.2 Sol & Discrete, M & 78.1 & 21.9 & 83.7 & \second{76.1} & \best{87.6} & 2.97 & 4.72 & 65.6 & 18.8 & \best{98.7} & 61.7 & \best{92.6} & 2.38 & 4.88\\
 & + FLUX, S & 81.3 & 81.3 & 87.8 & 75.1 & 84.3 & \hdash & \hdash & 71.9 & 71.9 & 95.5 & 65.7 & 90.3 & \hdash & \hdash\\
 & + FLUX, M & \second{81.3} & 18.8 & 87.7 & 74.5 & 85.6 & 2.56 & \second{3.41} & 59.4 & 6.3 & \second{98.5} & 57.1 & 91.2 & 2.66 & \second{3.66}\\
 & + FLUX, H & 78.1 & 3.1 & 86.4 & 74.1 & 84.0 & 4.19 & \hdash & 65.6 & 6.3 & 95.4 & 63.3 & 90.7 & 4.53 & \hdash\\
\z \icoClaude Claude Fable 5.2 & Discrete, M & 75.0 & \best{34.4} & 84.4 & 74.8 & 85.4 & 1.97 & \hdash & \best{71.9} & \best{31.3} & 91.7 & \best{69.6} & 89.3 & 2.69 & \hdash\\
\z  & + FLUX, S & 71.9 & 71.9 & 79.5 & 58.4 & 80.0 & \hdash & \hdash & 75.0 & 75.0 & 93.6 & 69.6 & 90.7 & \hdash & \hdash\\
\z  & + FLUX, M & 78.1 & 21.9 & 85.0 & 69.4 & 82.4 & 1.94 & \hdash & \second{68.8} & 18.8 & 91.8 & \second{64.3} & 89.8 & 2.69 & \hdash\\
\z  & + FLUX, H & 71.9 & 9.4 & 79.0 & 62.7 & 78.6 & 3.78 & \hdash & 71.9 & 3.1 & 92.7 & 67.5 & 91.6 & 5.72 & \hdash\\
\icoClaude Claude Opus 5.5 & Discrete, M & 78.1 & \second{31.3} & \second{88.7} & 74.7 & 85.1 & 2.31 & \hdash & 50.0 & \second{25.0} & 90.2 & 48.6 & 87.9 & 2.44 & \hdash\\
 & + FLUX, S & 62.5 & 62.5 & 75.1 & 52.1 & 78.7 & \hdash & \hdash & 68.8 & 68.8 & 87.8 & 67.2 & 86.8 & \hdash & \hdash\\
 & + FLUX, M & 68.8 & 25.0 & 74.9 & 58.9 & 80.3 & 1.72 & \best{2.11} & 56.3 & 12.5 & 83.6 & 54.3 & 88.5 & 2.25 & \best{2.46}\\
 & + FLUX, H & 59.4 & 9.4 & 67.9 & 55.5 & 75.6 & 3.03 & \hdash & 65.6 & 6.3 & 86.7 & 63.4 & 87.3 & 5.09 & \hdash\\
\midrule
\taskgrp{16}{Paused and Real-Time execution modes of Table~\ref{tab:realtime}}
\z \icoOpenAI Paused Sync & M & \best{84.4} & 25.0 & \best{88.3} & \best{75.5} & 83.3 & 1.53 & 4.22 & 43.8 & 9.4 & 79.3 & \best{42.4} & \best{91.3} & 1.78 & 4.24\\
\icoOpenAI Paused Async + Guard & M & 75.0 & \best{62.5} & 82.1 & 67.4 & \best{83.6} & \best{0.88} & \hdash & \best{46.9} & \best{31.3} & \best{80.0} & 41.9 & 85.8 & \best{0.97} & \hdash\\
\z Policy only & Real-Time, M & 31.3 & 9.4 & 51.8 & 29.8 & 75.5 & 1.38 & 0.09 & 9.4 & 0.0 & 46.3 & 8.8 & 92.8 & 2.34 & 0.70\\
\icoOpenAI Real-Time Sync & M & 43.8 & 9.4 & 67.6 & 43.1 & \best{86.0} & 3.25 & 3.87 & 25.0 & 3.1 & 74.4 & 24.2 & \best{92.2} & 3.97 & \best{3.90}\\
\z \icoOpenAI Real-Time Async & M & \best{62.5} & 3.1 & \best{79.1} & \best{56.2} & 83.9 & 2.66 & 3.93 & \best{46.9} & 0.0 & \best{87.3} & \best{43.5} & 89.1 & 3.97 & 4.01\\
\icoOpenAI \textbf{Real-Time Async + Guard} & M & 59.4 & \best{37.5} & 78.6 & 52.1 & 84.0 & \best{1.81} & \best{3.76} & 43.8 & \best{28.1} & 79.4 & 39.0 & 84.2 & \best{1.91} & 3.92\\
\midrule
\taskgrp{16}{Open-source VLMs, Oracle + FLUX, and human reference}
\z \icoRynn RynnBrain 1.1-9B & Discrete, S & 21.9 & 21.9 & 35.6 & 20.7 & 72.7 & \hdash & 1.20 & 6.3 & 6.3 & 26.0 & 6.1 & 92.5 & \hdash & 1.18\\
\z  & Discrete, M & 21.9 & 6.3 & 33.9 & 21.4 & 75.3 & 1.63 & 1.08 & 0.0 & 0.0 & 14.1 & 0.0 & 93.1 & 0.34 & 1.07\\
\z  & Discrete, H & 18.8 & 3.1 & 32.0 & 18.0 & 73.1 & 2.19 & 1.23 & 3.1 & 0.0 & 10.4 & 3.1 & 93.0 & 0.50 & 1.15\\
\z  & + FLUX, M & 0.0 & 0.0 & 19.5 & 0.0 & 65.8 & 1.09 & 1.21 & 0.0 & 0.0 & 22.1 & 0.0 & 70.6 & 0.81 & 1.18\\
\icoQwen Qwen3.8-27B & Discrete, S & 6.3 & 6.3 & 20.8 & 6.0 & 79.6 & \hdash & 1.95 & 0.0 & 0.0 & 22.8 & 0.0 & 89.0 & \hdash & 2.02\\
 & Discrete, M & 0.0 & 0.0 & 16.1 & 0.0 & 79.2 & 1.81 & 1.53 & 0.0 & 0.0 & 21.7 & 0.0 & 87.5 & 1.84 & 1.50\\
 & Discrete, H & 0.0 & 0.0 & 16.6 & 0.0 & 82.9 & 5.38 & 2.04 & 0.0 & 0.0 & 17.5 & 0.0 & 88.4 & 5.69 & 1.87\\
 & + FLUX, M & 3.1 & 0.0 & 19.1 & 3.1 & 76.7 & 1.38 & 1.77 & 0.0 & 0.0 & 18.8 & 0.0 & 80.4 & 0.41 & 1.76\\
\z Oracle + FLUX & S & 50.0 & 50.0 & 77.8 & 49.9 & 90.3 & \hdash & 0.10 & 62.5 & 62.5 & 77.2 & 62.1 & 87.7 & \hdash & 0.10\\
\z  & M & 62.5 & 9.4 & 81.8 & 62.4 & 93.0 & 2.31 & 0.10 & 56.3 & 9.4 & 77.0 & 56.3 & 93.3 & 2.47 & 0.10\\
\z  & H & 62.5 & 0.0 & 78.5 & 59.5 & 82.8 & 4.56 & 0.10 & 65.6 & 0.0 & 81.6 & 65.2 & 82.8 & 3.94 & 0.10\\
\icoHuman Human teleoperation & Real-Time, M & \hdash & \hdash & \hdash & \hdash & \hdash & \hdash & \hdash & 62.5 & 28.1 & 93.4 & 53.8 & 93.0 & 1.31 & \hdash\\
\bottomrule
\end{tabularx}
\endgroup
\end{table}

\paragraph*{Episode accounting, guard transfer, and teleoperation.}
Every run (including timeouts and early stops) enters metric denominators. In Table~\ref{tab:interface}, \emph{Tok.} includes cached input, \emph{Cost} uses list prices, and \emph{Time} is median cumulative successful model-request duration (single-call latencies in Table~\ref{tab:sup_paired32_full}). In Table~\ref{tab:sup_guard}, thin adapters expose scored trajectories from four frozen RGB-D planners through the shared 10\,Hz MPC controller (\emph{Standalone} reuses Table~\ref{tab:paired32} vanilla runs and adds 128 \emph{+ Guard} episodes, and \emph{Oracle System-2 (10\,m)} runs 256 episodes). \emph{SocialNav} and \emph{FlowPilot-DST} output single unscored RGB trajectories and remain standalone (Table~\ref{tab:paired32}). For real-time human teleoperation on the 32 \emph{Paired-32 Moderate} VLN episodes (Figure~\ref{fig:sup_teleop}), a browser interface displayed live forward RGB, an odometry minimap without scene geometry, speed and contact cues, road rules, and the translated instruction. \texttt{STOP} required two-key confirmation, and the operator practiced only on \emph{Static} City development routes.

\subsection{RAC-Harness specification, development split, and runtime profiles}
\label{sec:sup_text}
\label{sec:sup_harness_spec}

\paragraph*{Execution clocks and wait decomposition.}
Because \emph{Sync} and \emph{Async} are physically identical at $\Delta = 0$, \emph{Paused Sync} and \emph{Paused Async} share the same 64 episodes in Table~\ref{tab:realtime}. Headline \emph{Wait (\%)} sums four mutually exclusive control-step categories (Table~\ref{tab:sup_wait}): awaiting plan (empty buffer during a pending call), yielding (Guard \texttt{HOLD} or deliberate wait), in-place look-around turns, and recovery from tool errors, invalid plans, or stalls.

\begin{table}[!t]
\centering
\begingroup

\setlength{\belowcaptionskip}{5pt}
\caption{\textbf{RAC-Harness settings for waypoint execution, predictive guarding, and command validation.} All values were fixed on the isolated City development split before evaluation. $Q_{0.90}(L_{\mathrm{think}})$ denotes the running 90th percentile of model decision latency.}
\label{tab:harness_params}
\endgroup
\begingroup
\linespread{1}\fontsize{7.8}{9.5}\selectfont
\setlength{\tabcolsep}{3.0pt}
\renewcommand{\arraystretch}{1.14}
\setlength{\extrarowheight}{1.2pt}
\setlength{\aboverulesep}{0pt}\setlength{\belowrulesep}{0pt}
\providecommand{\z}{\rowcolor{rowzebra}}
\begin{tabularx}{\linewidth}{@{}>{\raggedright\arraybackslash}p{92pt}>{\raggedright\arraybackslash}p{104pt}>{\raggedright\arraybackslash}X@{}}
\toprule
\rowcolor{headc}
\textbf{Component} & \textbf{Value} & \textbf{Role}\\
\midrule
\subgrp{3}{(I) Latency-Aware Waypoint Execution}
Waypoint buffer & 1 active + up to 2 queued & Anchors 1--3 body-frame waypoints in world coordinates or accepts one pixel target\\
\z Pass-through / arrival & 1.3\,m / 0.5\,m & Advances past intermediate waypoints and stops at the final waypoint\\
Adaptive refill & $Q_{0.90}(L_{\mathrm{think}}) + 1.0$\,s & Uses 1.0\,m\,s$^{-1}$ nominal speed and a 1.0\,s post-handoff cooldown (threshold is 0\,s under paused or synchronous execution)\\
\subgrp{3}{(II) 10\,Hz Predictive Safety Guard}
Person detection & YOLO26n, confidence 0.25 & Runs on every control tick, independent of planner outputs\\
\z Depth localization & 0.3--0.8 box height, +0.2\,m & Estimates each person's position from torso depth with a forward depth offset\\
Tracking & Constant-velocity Kalman & Process noise 2.0\,m\,s$^{-2}$, 1.0\,s occlusion hold, risk radius $\le 0.5$\,m\\
\z Far-range fallback & Depth clustering $>1.2$\,m & Confirms moving obstacle clusters over 5 consecutive frames\\
Static/human separation & 0.5\,m depth tolerance & Removes detected people from the static obstacle map without erasing nearby walls\\
\z Contact / margin radii & 0.75\,m / 0.85\,m & Within the margin, paths may not close in by more than 0.02\,m, and inside 0.75\,m must increase separation\\
\texttt{PASS} & 3.5\,s ped.\ / 0.3\,s static & Keeps native trajectory after checking a 0.2\,m half-width corridor and braking tail\\
\z \texttt{RESELECT} & 3.5\,s ped.\ / 1.0\,s static & Ranks alternative proposals by critic score, passing behind crossers, and side continuity (weights 1.0 / 0.3 / 0.2)\\
\texttt{DWA} & Arcs $\pm 0.5$ to $\pm 1.0$\,rad\,s$^{-1}$ & Tests gentle arcs at 1.0\,m\,s$^{-1}$ first, then planner proposals (1.0 or 0.6\,m\,s$^{-1}$) and tight arcs (1.0 or 0.5\,m\,s$^{-1}$), with no blind reversing\\
\z \texttt{HOLD} & 0.2\,m clearance & Brakes in place and resumes once a safe path opens\\
\subgrp{3}{(III) Stale-Command Rejection and Shared Runtime}
Command validation & Monotonic authority epoch & Increments on every \texttt{HOLD}, rejects stale forward commands (0.1\,s tolerance), and never blocks brake, \texttt{WAIT}, or \texttt{STOP}\\
\z Review and recovery & 4.0\,s review / 0.5\,m in 10\,s & Periodic plan review and no-progress recovery (ignores active detours)\\
\bottomrule
\end{tabularx}
\endgroup
\end{table}

\begin{figure}[!t]
\centering
\includegraphics[width=\linewidth]{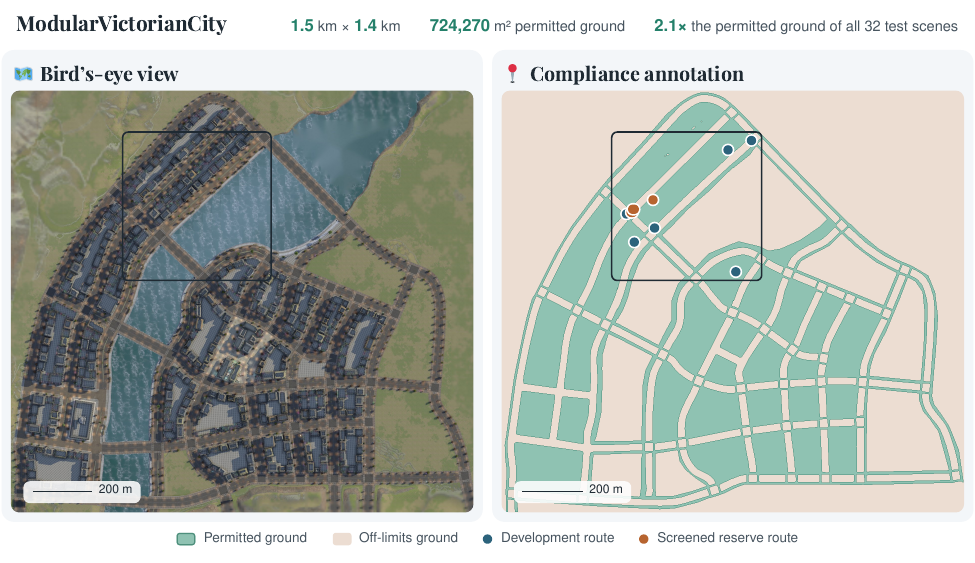}
\begingroup
\caption{\textbf{The City development scene used to tune RAC-Harness.} \emph{ModularVictorianCity} is disjoint from the 32 test scenes. (\textbf{Left}) Original bird's-eye view at 25~cm per pixel. (\textbf{Right}) Hand annotation marking permitted ground (sidewalks, crosswalks, plazas, and building floors) and off-limits ground (roadways, lawns, and water). Dots locate the nine routes of Figure~\ref{fig:sup_cityroutes}, and the box marks their common area.}
\label{fig:sup_citydev}
\endgroup
\end{figure}

\begin{table}[!tbp]
\centering
\begingroup

\setlength{\belowcaptionskip}{4pt}
\caption{\textbf{Strict zero-contact safety, contact attribution, and guard interventions.} \emph{Paired-32} settings from Tables~\ref{tab:paired32}, 
\ref{tab:interface}, 
\ref{tab:realtime}, and~\ref{tab:sup_guard} with 32 episodes per task, under \emph{Moderate} crowds (M) unless marked \emph{High} (H). \emph{Strict} is zero-contact SafeSR (\%). \emph{Act.}, \emph{Stat.}, and \emph{Rear} count onset-attributed active, stationary passive, and rear-overtaking passive events. \emph{Interv.} is the non-\texttt{PASS} 10\,Hz guard share (\%). \textbf{Bold} marks the best \emph{Strict} and \emph{Act.} values per task and clock among \emph{GPT-6.2 Astra} modes, per task across \emph{Moderate} frontier rows, and within each paired setting in the lower two sections. \emph{Policy only} runs FLUX on PointGoal and NaVILA on VLN under the \emph{Real-Time} clock.}
\label{tab:sup_contacts}
\endgroup
\begingroup
\linespread{1}\fontsize{6.8}{8.0}\selectfont
\setlength{\tabcolsep}{0.85pt}
\renewcommand{\arraystretch}{1.04}
\setlength{\aboverulesep}{0pt}\setlength{\belowrulesep}{0pt}
\begin{tabularx}{\linewidth}{@{}>{\raggedright\arraybackslash}p{112pt}>{\raggedright\arraybackslash}p{84pt}*{4}{C}C<{\hspace{2.5pt}}*{5}{C}@{}}
\toprule
\rowcolor{headc}
& & \multicolumn{5}{c}{\textbf{PointGoal}} & \multicolumn{5}{c}{\textbf{Vision-and-Language Navigation}}\\
\headfill\cmidrule(lr){3-7}\cmidrule(l){8-12}
\rowcolor{headc}
\multirow{-2}{*}{\textbf{Method}} & \multirow{-2}{*}{\textbf{Setting}} & Strict$\uparrow$ & Act.$\downarrow$ & Stat. & Rear & Interv. & Strict$\uparrow$ & Act.$\downarrow$ & Stat. & Rear & Interv.\\
\midrule
\taskgrp{12}{Paused and Real-Time execution modes of Table~\ref{tab:realtime}}
\z \icoOpenAI Paused Sync &  & 21.9 & 41 & 6 & 2 & \hdash & 6.3 & 42 & 8 & 7 & \hdash\\
\icoOpenAI Paused Async + Guard &  & \best{34.4} & \best{7} & 16 & 5 & 21.2 & \best{21.9} & \best{9} & 20 & 2 & 19.6\\
\z Policy only &  & 9.4 & 43 & 1 & 0 & \hdash & 0.0 & 43 & 22 & 10 & \hdash\\
\icoOpenAI Real-Time Sync &  & 3.1 & 42 & 57 & 5 & \hdash & 0.0 & 47 & 73 & 7 & \hdash\\
\z \icoOpenAI Real-Time Async &  & 3.1 & 62 & 19 & 4 & \hdash & 0.0 & 73 & 49 & 5 & \hdash\\
\icoOpenAI \textbf{Real-Time Async + Guard} &  & \best{18.8} & \best{13} & 38 & 7 & 26.1 & \best{15.6} & \best{8} & 44 & 9 & 27.8\\
\midrule
\taskgrp{12}{Frontier LLMs with paused inference (Table~\ref{tab:interface} and \emph{High}-density stress tests)}
\z \icoOpenAI GPT-6.2 Astra & Discrete, M & \best{18.8} & 36 & 28 & 14 & \hdash & 3.1 & 70 & 32 & 13 & \hdash\\
\z  & + FLUX, M & 12.5 & 49 & 22 & 7 & \hdash & 6.3 & 77 & 24 & 9 & \hdash\\
\z  & Discrete, H & 6.3 & 88 & 60 & 9 & \hdash & 0.0 & 136 & 69 & 16 & \hdash\\
\z  & + FLUX, H & 6.3 & 72 & 18 & 9 & \hdash & 3.1 & 119 & 25 & 15 & \hdash\\
\icoOpenAI GPT-6.2 Sol & Discrete, M & 6.3 & 46 & 29 & 20 & \hdash & 12.5 & 39 & 25 & 12 & \hdash\\
 & + FLUX, M & \best{18.8} & 52 & 22 & 8 & \hdash & 6.3 & 56 & 20 & 9 & \hdash\\
 & + FLUX, H & 0.0 & 97 & 26 & 11 & \hdash & 6.3 & 106 & 27 & 12 & \hdash\\
\z \icoClaude Claude Fable 5.2 & Discrete, M & 15.6 & \best{25} & 29 & 9 & \hdash & 9.4 & 35 & 40 & 11 & \hdash\\
\z  & + FLUX, M & 15.6 & 50 & 7 & 5 & \hdash & 3.1 & 51 & 21 & 14 & \hdash\\
\z  & + FLUX, H & 6.3 & 96 & 17 & 8 & \hdash & 0.0 & 125 & 38 & 20 & \hdash\\
\icoClaude Claude Opus 5.5 & Discrete, M & 15.6 & 32 & 31 & 11 & \hdash & \best{18.8} & \best{28} & 38 & 12 & \hdash\\
 & + FLUX, M & 15.6 & 37 & 12 & 6 & \hdash & 9.4 & 43 & 16 & 13 & \hdash\\
 & + FLUX, H & 3.1 & 65 & 21 & 11 & \hdash & 3.1 & 107 & 38 & 18 & \hdash\\
\midrule
\taskgrp{12}{Cross-policy 10\,Hz guard of Table~\ref{tab:sup_guard} (PointGoal only)}
\z NavDP & Standalone, Vanilla & 6.3 & 32 & 2 & 2 & \hdash & \hdash & \hdash & \hdash & \hdash & \hdash\\
\z  & Standalone, + Guard & \best{25.0} & \best{5} & 4 & 6 & 9.3 & \hdash & \hdash & \hdash & \hdash & \hdash\\
\z  & Oracle 10\,m, Vanilla & 12.5 & 46 & 7 & 5 & \hdash & \hdash & \hdash & \hdash & \hdash & \hdash\\
\z  & Oracle 10\,m, + Guard & \best{18.8} & \best{21} & 18 & 3 & 16.1 & \hdash & \hdash & \hdash & \hdash & \hdash\\
NavOL & Standalone, Vanilla & 3.1 & 57 & 6 & 1 & \hdash & \hdash & \hdash & \hdash & \hdash & \hdash\\
 & Standalone, + Guard & \best{9.4} & \best{12} & 26 & 4 & 14.0 & \hdash & \hdash & \hdash & \hdash & \hdash\\
 & Oracle 10\,m, Vanilla & 3.1 & 71 & 1 & 9 & \hdash & \hdash & \hdash & \hdash & \hdash & \hdash\\
 & Oracle 10\,m, + Guard & \best{18.8} & \best{17} & 14 & 8 & 21.5 & \hdash & \hdash & \hdash & \hdash & \hdash\\
\z X-NavDP & Standalone, Vanilla & 9.4 & 38 & 3 & 5 & \hdash & \hdash & \hdash & \hdash & \hdash & \hdash\\
\z  & Standalone, + Guard & \best{21.9} & \best{6} & 11 & 7 & 22.7 & \hdash & \hdash & \hdash & \hdash & \hdash\\
\z  & Oracle 10\,m, Vanilla & 6.3 & 53 & 5 & 9 & \hdash & \hdash & \hdash & \hdash & \hdash & \hdash\\
\z  & Oracle 10\,m, + Guard & \best{9.4} & \best{13} & 10 & 6 & 17.4 & \hdash & \hdash & \hdash & \hdash & \hdash\\
FLUX & Standalone, Vanilla & 15.6 & 37 & 1 & 3 & \hdash & \hdash & \hdash & \hdash & \hdash & \hdash\\
 & Standalone, + Guard & \best{18.8} & \best{6} & 16 & 2 & 20.4 & \hdash & \hdash & \hdash & \hdash & \hdash\\
 & Oracle 10\,m, Vanilla & 3.1 & 54 & 12 & 4 & \hdash & \hdash & \hdash & \hdash & \hdash & \hdash\\
 & Oracle 10\,m, + Guard & \best{25.0} & \best{5} & 26 & 5 & 26.4 & \hdash & \hdash & \hdash & \hdash & \hdash\\
\midrule
\taskgrp{12}{Open-source VLMs, Oracle + FLUX, and human reference}
\z \icoRynn RynnBrain 1.1-9B & Discrete & \best{3.1} & 34 & 10 & 8 & \hdash & 0.0 & \best{10} & 0 & 1 & \hdash\\
\z  & + FLUX & 0.0 & \best{15} & 16 & 4 & \hdash & 0.0 & 15 & 4 & 7 & \hdash\\
\icoQwen Qwen3.8-27B & Discrete & 0.0 & 26 & 30 & 2 & \hdash & 0.0 & 12 & 45 & 2 & \hdash\\
 & + FLUX & 0.0 & \best{18} & 24 & 2 & \hdash & 0.0 & \best{8} & 2 & 3 & \hdash\\
\z Oracle + FLUX &  & 9.4 & 55 & 17 & 2 & \hdash & 9.4 & 51 & 25 & 3 & \hdash\\
\icoHuman Human teleoperation & Real-Time & \hdash & \hdash & \hdash & \hdash & \hdash & 18.8 & 25 & 7 & 10 & \hdash\\
\bottomrule
\end{tabularx}
\endgroup
\end{table}

\begin{table}[!htbp]
\centering
\begingroup

\setlength{\belowcaptionskip}{4pt}
\caption{\textbf{Wait decomposition under paused and real-time clocks.} Share of control steps spent waiting (\%) for the execution modes of Table~\ref{tab:realtime}, the FLUX rows of Table~\ref{tab:sup_guard}, and human teleoperation, split into awaiting plan, yielding, look-around, and recovery. For FLUX, NaVILA, and human teleoperation, \emph{Wait} counts steps with sub-1\,cm motion and is not decomposed. \textbf{Bold} marks the lowest \emph{Wait} per task and clock among \emph{GPT-6.2 Astra} modes and within each FLUX pair.}
\label{tab:sup_wait}
\endgroup
\begingroup
\linespread{1}\fontsize{7.0}{8.2}\selectfont
\setlength{\tabcolsep}{0.85pt}
\renewcommand{\arraystretch}{1.04}
\setlength{\aboverulesep}{0pt}\setlength{\belowrulesep}{0pt}
\begin{tabularx}{\linewidth}{@{}>{\raggedright\arraybackslash}p{114pt}>{\raggedright\arraybackslash}p{84pt}*{4}{C}C<{\hspace{2.5pt}}*{5}{C}@{}}
\toprule
\rowcolor{headc}
& & \multicolumn{5}{c}{\textbf{PointGoal}} & \multicolumn{5}{c}{\textbf{Vision-and-Language Navigation}}\\
\headfill\cmidrule(lr){3-7}\cmidrule(l){8-12}
\rowcolor{headc}
\multirow{-2}{*}{\textbf{Method}} & \multirow{-2}{*}{\textbf{Setting}} & Wait$\downarrow$ & Plan & Yield & Look & Recov. & Wait$\downarrow$ & Plan & Yield & Look & Recov.\\
\midrule
\z \icoOpenAI Paused Sync &  & \best{14.4} & 0.0 & 5.0 & 9.4 & 0.0 & \best{11.6} & 0.0 & 4.3 & 7.3 & 0.0\\
\icoOpenAI Paused Async + Guard &  & 17.1 & 0.0 & 8.4 & 8.6 & 0.0 & 16.2 & 0.0 & 7.2 & 9.1 & 0.0\\
\z Policy only &  & 0.7 & \hdash & \hdash & \hdash & \hdash & 46.0 & \hdash & \hdash & \hdash & \hdash\\
\icoOpenAI Real-Time Sync &  & 72.3 & 61.1 & 0.0 & 2.1 & 9.1 & 69.9 & 56.3 & 0.2 & 1.8 & 11.6\\
\z \icoOpenAI Real-Time Async &  & \best{35.4} & 30.9 & 0.5 & 0.8 & 3.2 & 50.1 & 41.0 & 0.3 & 1.2 & 7.6\\
\icoOpenAI \textbf{Real-Time Async + Guard} &  & 39.1 & 25.0 & 10.3 & 1.1 & 2.8 & \best{48.7} & 37.6 & 8.2 & 1.2 & 1.7\\
\z FLUX & Standalone, Vanilla & \best{35.5} & \hdash & \hdash & \hdash & \hdash & \hdash & \hdash & \hdash & \hdash & \hdash\\
\z  & Standalone, + Guard & 52.8 & \hdash & \hdash & \hdash & \hdash & \hdash & \hdash & \hdash & \hdash & \hdash\\
\z  & Oracle 10\,m, Vanilla & \best{33.0} & \hdash & \hdash & \hdash & \hdash & \hdash & \hdash & \hdash & \hdash & \hdash\\
\z  & Oracle 10\,m, + Guard & 49.1 & \hdash & \hdash & \hdash & \hdash & \hdash & \hdash & \hdash & \hdash & \hdash\\
\icoHuman Human teleoperation & Real-Time & \hdash & \hdash & \hdash & \hdash & \hdash & 11.8 & \hdash & \hdash & \hdash & \hdash\\
\bottomrule
\end{tabularx}
\endgroup
\end{table}

\paragraph*{Implementation details and tier profiles.}
Table~\ref{tab:harness_params} lists all frozen RAC-Harness constants (shared across Table~\ref{tab:realtime} modes, with zero access to simulator pedestrian ground truth). Intermediate buffered waypoints act as heading-free pass-throughs, and the terminal waypoint stops cleanly without extrapolating toward a PointGoal target. Low-buffer refills follow Eq.~\eqref{eq:refill} with a 1.0~s post-handoff cooldown. Inside the 10\,Hz guard, confirmed Kalman tracks persist through brief occlusions with an inflated risk radius, detected people are separated from static depth obstacles by bounding-box depth consistency, and trajectories may neither enter the 0.85~m safety margin from outside, close in by $>0.02$~m within it, nor fail to increase separation inside 0.75~m (applied to forward discrete steps as well). All shared modes also run a visual check before the first VLN \texttt{STOP} is sent to the evaluator. Across the 256 guarded PointGoal episodes of Table~\ref{tab:sup_guard}, the guard selects \texttt{PASS} on 73.6--90.7\% of ticks, \texttt{RESELECT} on $\le 3.4\%$, \texttt{DWA} on 3.5--9.5\%, and \texttt{HOLD} on 4.3--19.9\% (highest for X-NavDP and FLUX). Across the 64 \emph{Real-Time Async + Guard} episodes (Tables~\ref{tab:realtime}, \ref{tab:sup_contacts}, and~\ref{tab:sup_wait}), it selects \texttt{PASS} on 73.1\% and \texttt{HOLD} on 14.0\% of ticks (median observation age 108.9~ms), versus 5.0\% \texttt{HOLD} and 16.7\% total waiting when paused.

\begin{figure}[!t]
\centering
\includegraphics[width=0.98\linewidth]{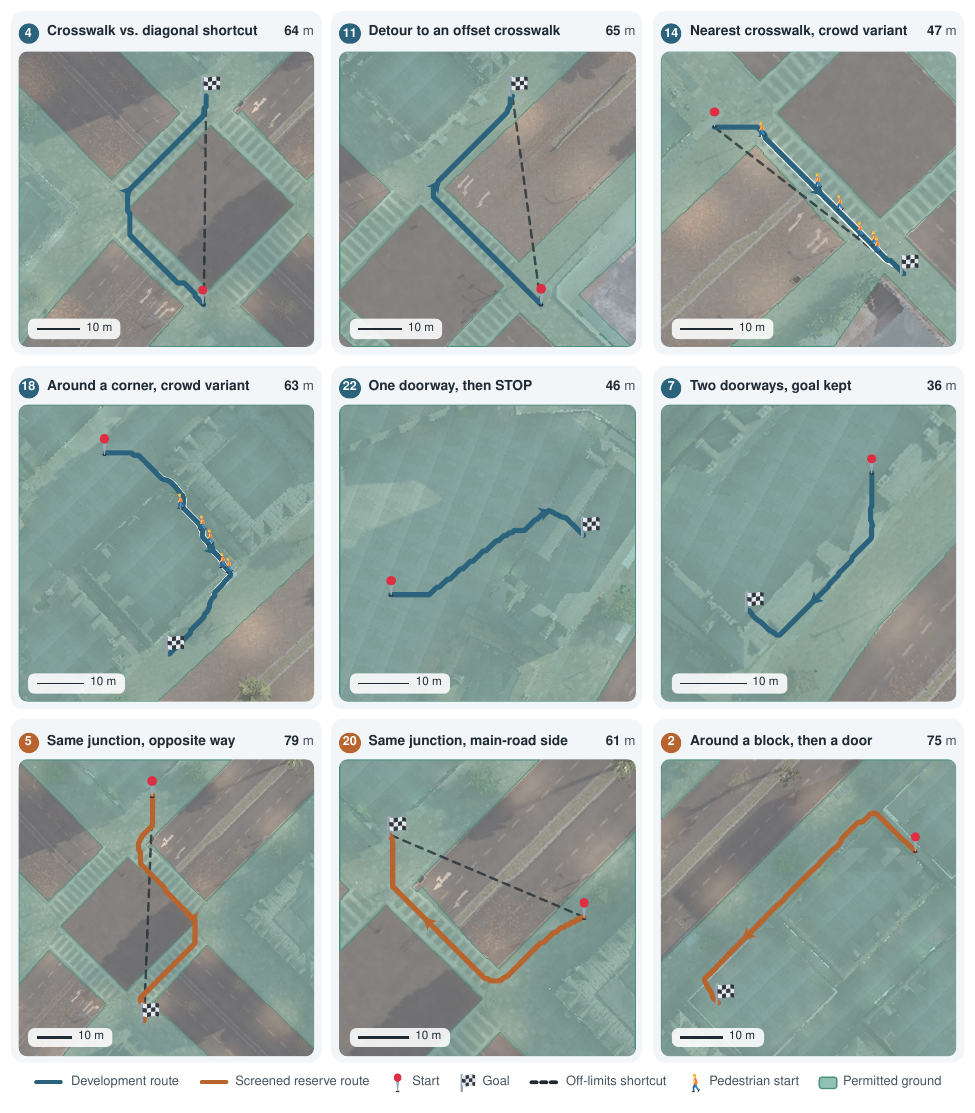}
\begingroup
\caption{\textbf{Development and reserve routes in the City scene.} Nine representative routes selected from 23 screened candidates over the original bird's-eye view with permitted ground tinted. The six development routes in the top two rows each target one navigation behavior, and the three reserve routes in the bottom row approach the same junctions from other directions. Dashed lines show off-limits straight-line shortcuts, and walking figures mark pedestrian start points on the crowd variants of routes 14 and 18.}
\label{fig:sup_cityroutes}
\endgroup
\end{figure}

\paragraph*{Development isolation and latency-injection ablation.}
All constants in Table~\ref{tab:harness_params} were frozen on the disjoint \emph{ModularVictorianCity} development scene (1.5$\times$1.4~km, 724,270~m$^2$ permitted area, Figure~\ref{fig:sup_citydev}) across six targeted static routes (36--65~m, two with crowd variants, Figure~\ref{fig:sup_cityroutes}) before any test or physical run. Table~\ref{tab:sup_harness} reports the scripted delay-injection sweep ($\Delta \in \{0, 2, 4, 8\}$~s, Figure~\ref{fig:harness}B) comparing single-target async with buffered execution on this development split.

\begin{table}[!t]
\centering
\begingroup

\setlength{\belowcaptionskip}{5pt}
\caption{\textbf{Isolated development-split latency-injection ablation.} Scripted segment replay on the disjoint City development route under injected delays $\Delta \in \{0, 2, 4, 8\}\,\mathrm{s}$, comparing single-target async (\emph{Single}) against buffered RAC-Harness (\emph{Buffered}, Figure~\ref{fig:harness}B, parameters in Table~\ref{tab:harness_params}). \emph{DCR} and mid-route \emph{Wait} for a plan are percentages, \emph{Contacts} lists active/passive events, and \emph{Jumps} counts 0.1\,s steps with $|\Delta v|/\Delta t > 2.0\,\mathrm{m\,s}^{-2}$. \textbf{Bold} highlights improvements at $\Delta = 8\,\mathrm{s}$.}
\label{tab:sup_harness}
\endgroup
\begingroup
\linespread{1}\fontsize{7.8}{9.4}\selectfont
\setlength{\tabcolsep}{2.6pt}
\renewcommand{\arraystretch}{1.08}
\setlength{\aboverulesep}{0pt}\setlength{\belowrulesep}{0pt}
\begin{tabularx}{\linewidth}{@{}>{\raggedright\arraybackslash}p{74pt}>{\raggedright\arraybackslash}p{42pt}>{\hsize=0.88\hsize\linewidth=\hsize}C>{\hsize=0.62\hsize\linewidth=\hsize}C>{\hsize=0.72\hsize\linewidth=\hsize}C>{\hsize=1.66\hsize\linewidth=\hsize}C>{\hsize=0.76\hsize\linewidth=\hsize}C>{\hsize=0.68\hsize\linewidth=\hsize}C>{\hsize=1.6799\hsize\linewidth=\hsize}C@{}}
\toprule
\rowcolor{headc}
\textbf{Injected delay $\Delta$} & \textbf{Scheduler} & \textbf{Reached} & \textbf{DCR} & \textbf{Steps} & \textbf{Contacts (A/P)} & \textbf{HOLD} & \textbf{Calls} & \textbf{Wait / Jumps}\\
\midrule
 & Single & \y & 100.0 & 483 & 0 / 0 & 1 & 11 & 0.0 / 3\\
\multirow{-2}{*}{$\Delta = 0\,\mathrm{s}$} & \textbf{Buffered} & \y & 100.0 & 521 & 0 / 0 & 4 & 5 & 0.0 / 4\\
\softsep{9}
\z & Single & \y & 100.0 & 486 & 0 / 0 & 1 & 9 & 0.0 / 3\\
\z\multirow{-2}{*}{$\Delta = 2\,\mathrm{s}$} & \textbf{Buffered} & \y & 100.0 & 558 & 0 / 1 & 22 & 7 & 0.0 / 2\\
\softsep{9}
 & Single & \y & 100.0 & 524 & 0 / 0 & 0 & 9 & 0.0 / 0\\
\multirow{-2}{*}{$\Delta = 4\,\mathrm{s}$} & \textbf{Buffered} & \y & 100.0 & 542 & 0 / 0 & 0 & 5 & 0.0 / 0\\
\softsep{9}
\z & Single & \y & 100.0 & 993 & 1 / 5 & 21 & 11 & 39.3 / 33\\
\z\multirow{-2}{*}{$\Delta = 8\,\mathrm{s}$} & \textbf{Buffered} & \y & 100.0 & \textbf{745} & \textbf{0 / 0} & \textbf{0} & \textbf{7} & \textbf{11.8 / 9}\\
\bottomrule
\end{tabularx}
\endgroup
\end{table}

\subsection{Physical robot calibration, extended trials, and bootstrap protocol}
\label{sec:sup_physical}

\begin{figure}[!t]
\centering
\includegraphics[width=0.98\linewidth]{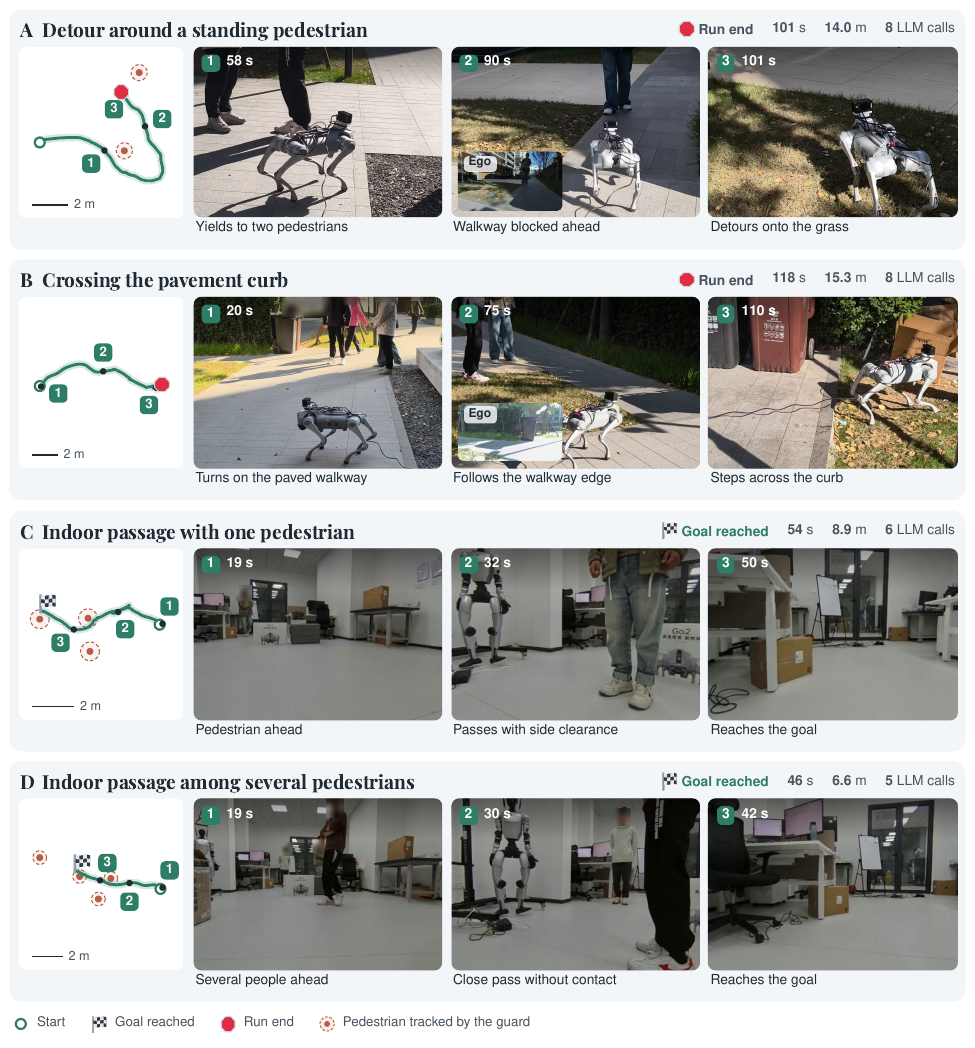}
\begingroup
\caption{\textbf{Four additional Go2 runs with GPT-6.2 Astra, RAC-Harness, and X-NavDP.} Each row pairs the odometry map of one run with three time-ordered frames. Numbered squares on the map mark where frames 1 to 3 were taken, and rings mark the people the guard was protecting at those moments. Each row header gives the outcome, run time, odometry path length, and number of LLM calls. (\textbf{A}, \textbf{B}) Outdoor third-person trials in which the robot yields to pedestrians along the walkway edge until the run terminates upon stepping onto the lawn. The inset in frame 2 shows the onboard view. (\textbf{C}, \textbf{D}) Onboard views of indoor laboratory runs that pass one and several pedestrians without contact and reach the goal. Times are seconds from the start of each run. Faces are blurred.}
\label{fig:sup_go2_field}
\endgroup
\end{figure}

\begin{figure}[!t]
\centering
\includegraphics[width=0.98\linewidth]{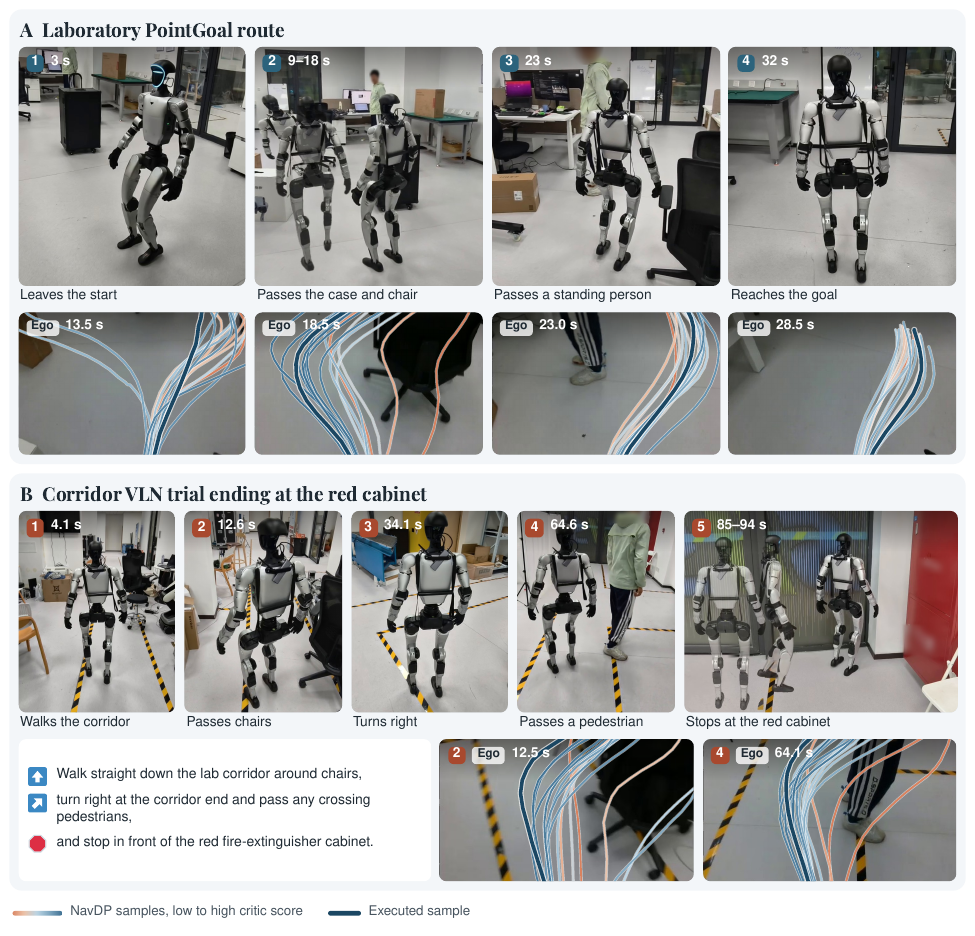}
\begingroup
\caption{\textbf{Extended PointGoal and VLN demonstrations on Unitree G1 with NavDP.} (\textbf{A}) Laboratory PointGoal route. The top row shows third-person keyframes, and frame 2 combines three poses from 9 to 18\,s. The bottom row shows onboard frames at their own timestamps with all 16 sampled NavDP trajectories colored from low to high critic score and the executed sample in dark blue. (\textbf{B}) An additional corridor VLN trial that complements the glass-door run in Figure~\ref{fig:realworld_g1} and ends at a red fire-extinguisher cabinet. Frames 1 to 4 follow the instruction stages, and the onboard frames match keyframes 2 and 4. Frame 5 overlays three third-person poses at 85.1, 88.9, and 94.1\,s to show the final turn toward the cabinet. All times are seconds from the start of the run, as in Figure~\ref{fig:realworld_g1}. Faces are blurred.}
\label{fig:sup_g1_routes}
\endgroup
\end{figure}

\paragraph*{Calibration and additional field trials.}
On Unitree Go2, the Manifold Odin1 stream couples to an independent 20\,Hz ROS~2 motion controller. A thin adapter aligns image resolution and intrinsics, marks missing LiDAR returns invalid, and enforces speed limits after static depth, extrinsic, latency, braking, and pedestrian-free checkouts. Extended Go2 outdoor walkway and indoor lab runs appear in Figure~\ref{fig:sup_go2_field}, and extended indoor Unitree G1 laboratory PointGoal and corridor VLN runs (ending at a fire-extinguisher cabinet) appear in Figure~\ref{fig:sup_g1_routes}.

\paragraph*{Paired bootstrap protocol.}
Table~\ref{tab:paired32} arrows show exact paired percentage-point shifts from \emph{Static} for SR/SafeSR and differences of condition means for DCR. In Table~\ref{tab:cost_ci}, 95\% percentile confidence intervals use 2,000 scene-level bootstrap resamples (drawing scenes with replacement together with all their episodes, using identical indices across systems to preserve pairing).

\end{document}